\documentclass{article}
\usepackage{microtype,graphicx,booktabs,tabularx}
\usepackage[hyperfootnotes=false]{hyperref}
\usepackage{xurl}

\usepackage[preprint]{icml2027}
\usepackage{amsmath,amssymb}
\usepackage[T1]{fontenc}
\usepackage{flushend,etoolbox}
\providecommand{\doi}[1]{doi: \href{https://doi.org/#1}{\nolinkurl{#1}}}
\definecolor{RefBlue}{HTML}{285993}
\hypersetup{linkcolor=RefBlue,citecolor=RefBlue,urlcolor=RefBlue}
\icmltitlerunning{What Heuristic Learning Leaves Behind}
\makeatletter
\ifdefined\ispreprint
\patchcmd{\printAffiliationsAndNotice}
  {{\bf AUTHORERR: Missing \textbackslash{}icmlcorrespondingauthor.}}
  {}{}{\PackageError{paper}{Unexpected ICML notice format}{Check the preprint style.}}
\apptocmd{\ICML@preprint}{\quad \href{https://github.com/koriyoshi2041/heuristic-learning-experiments}{Code and experimental data}}{}{\PackageError{paper}{Missing preprint notice}{}}
\fi
\makeatother
\hypersetup{pdfsubject={Preprint}}
\begin{document}
\twocolumn[
\icmltitle{What Heuristic Learning Leaves Behind}
\begin{icmlauthorlist}
  \icmlauthor{Shuaizhi Cheng}{hit}
  \icmlauthor{Huawei Zhang}{warwick}
  \icmlauthor{Jiayi Du}{stanfordohs}
  \icmlauthor{Siyuan Li}{hitsz}
\end{icmlauthorlist}
\icmlaffiliation{hit}{Harbin Institute of Technology\newline}
\icmlaffiliation{warwick}{University of Warwick\newline}
\icmlaffiliation{stanfordohs}{Stanford Online High School\newline}
\icmlaffiliation{hitsz}{Harbin Institute of Technology, Shenzhen}
\icmlkeywords{Heuristic learning, program revision, motor control, learning to learn}
\vskip 0.3in
\par\noindent\begin{minipage}{\textwidth}
\centering
\includegraphics[width=.92\linewidth]{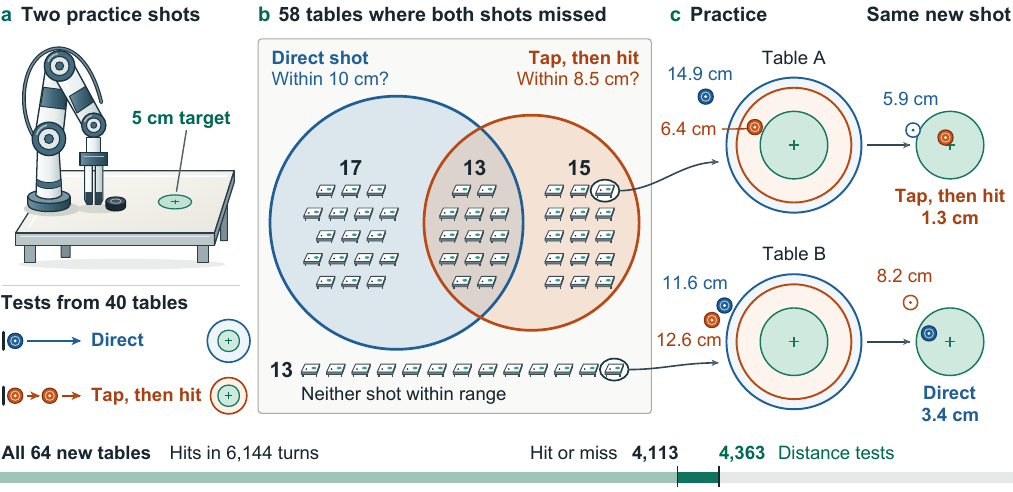}
\par\vspace{1pt}
\begingroup
\captionsetup{type=figure}
\caption{\textbf{Two misses can tell a robot which stroke to use next.} A simulated robot gets one yes-or-no answer per practice shot. On 58 tables, asking whether the puck stopped inside the 5 cm target gives the answer “no” twice. We chose the two larger radii on 40 earlier tables to maximize hits after practice. The robot finds earlier tables with matching answers and favors the stroke that worked better on similar shots. Open circles show the alternative in separate replays. The totals include both unscored practice turns.}
\label{fig:opening}
\endgroup
\end{minipage}\par\vspace{0.11in}

]
\printAffiliationsAndNotice{\hangindent=12pt\relax}

\begin{abstract}
A rule can be cheap to execute and costly to discover. Coding agents can now run a program, investigate its failures and revise its rules in light of what they find. We study what this process of \emph{heuristic learning} leaves behind. A long investigation can end in a simple reflex. It can also give a program a new way to tell situations apart, detect a mistake or learn from its next attempt. Across experiments in robotic control, planning, games and online decision making, we isolate these abilities by changing what programs retain from the past and what they observe as they act. We find that a program can use an obsolete rule to learn a new one. The old rule tells it which situations once called for the same response. When these situations still change together, a few trials can guide many decisions. The rule a program uses to learn can in turn shape the evidence it encounters next. These findings connect two accounts of generalization. Earlier experience can supply an answer to a new problem. It can also make the work of finding an answer so quick that the program can do it in the course of acting.

\end{abstract}

\begin{figure*}[t]
\centering
\includegraphics[width=\linewidth]{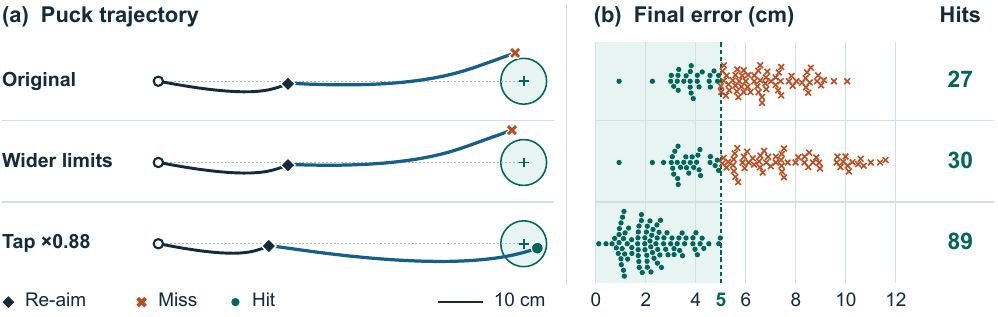}
\caption{A lighter first tap left the robot more room to steer. (a) Three versions replay the same shot. Diamonds mark the puck when the robot aims again. (b) Each row shows final errors for the same 89 long, oblique shots from development. The shaded region marks hits.}
\label{fig:tappaths}
\end{figure*}

\section{Heuristic Learning}

A program can put a discovery to use long after its author has forgotten how hard it was to make. A few lines of code may embody weeks of work. Each time the situation recurs, the machine can act on that experience at very little cost. The expense returns when the rule meets a case its author failed to anticipate.

A programmer tracing a failure must reconstruct what happened, identify the assumption that led to the mistake and find the cases in which the same assumption still serves the program well. As rules accumulate, checking the consequences of a revision can take longer than finding the revision itself. A practical limit on the use of explicit rules has been the amount of intelligent labor available to maintain them \citep{wengmay}.

Coding agents can now carry out much of this investigation. An agent can watch a replay of a lost game, locate a decision worth reconsidering, edit the strategy and play again \citep{yang2026aaarena}. It can write a controller that responds to a changing flow \citep{garnier2026flow}. It can also write a test, so that a failure it took some ingenuity to understand will be easy to recognize the next time.

\citet{wengmay} calls this practice of running a program, studying the results and revising its code \emph{heuristic learning}. A heuristic embodies a judgment about how to proceed. In a board game, a move that once looked unpromising may repeatedly prove its worth after a long search. A program can use its record of play to change how it scores that move in similar positions. Next time the move is among the first it considers. In the words of \citet{wengdec}, “a reflex might just be a cache for intelligence.”

What, exactly, can intelligence leave behind? The game already suggests a subtlety in the metaphor. What survived the search was a reason to consider a move earlier. The program still has to play out the consequences in a new position. An earlier exercise of intelligence has changed the way the program will think next time.

Our concern is with the part of a discovery that survives in a program. We study it by reconstructing the experience behind a revision and changing one part of it at a time. In some experiments we vary what a coding agent sees as it revises a program. In others we take the finished program apart. We can give a robot back a movement it once used, change what it records after a miss (Figure~\ref{fig:opening}), or let it repeat a job from the same starting state with the benefit of a different past. Our robots operate in simulation, where we can replay the alternatives that a real movement would have ruled out.

Heuristic Bench evaluates executable policies separately from the agents that write them \citep{tian2026bench}. We follow the passage from one to the other. A person or a coding agent may learn a great deal while revising a program. The program inherits only what the author manages to put into it. In the first case we study, much of the discovery fits into a single number.

\begin{figure*}[t]
\centering
\includegraphics[width=\linewidth]{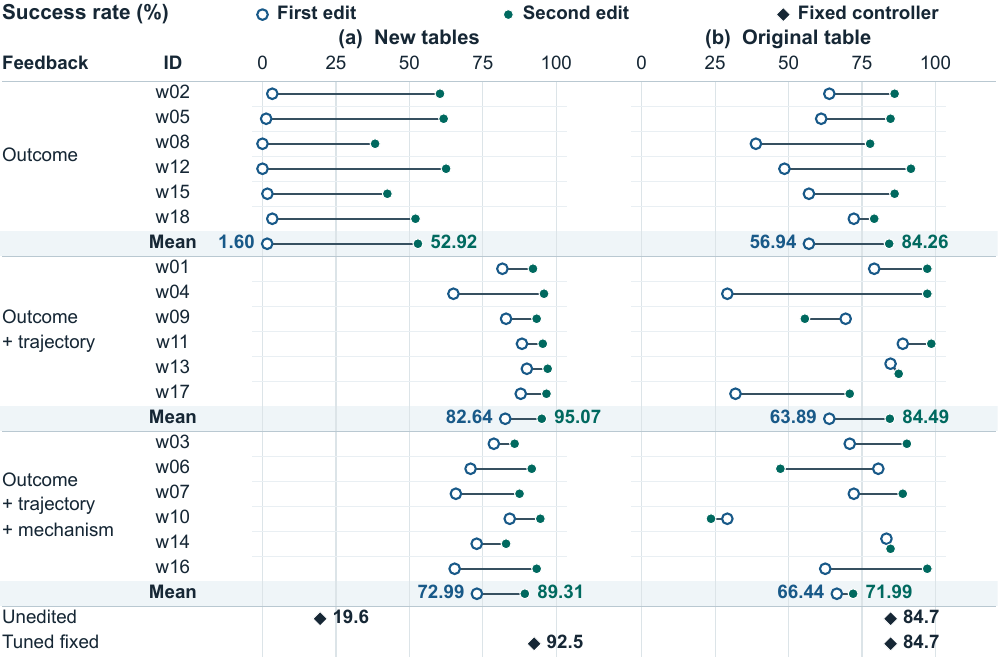}
\caption{On new tables, the weakest first edit in the middle group beat the best second edit in the top group. The middle group could see how the puck moved. Lines connect two edits from one session. Each version played 240 shots across ten new tables (a) and 72 on the original table (b).}
\label{fig:authors}
\end{figure*}

\section{From Intelligence to Reflex}\label{sec:author}

A failure rarely announces which decision caused it. In our first experiments a robot kept missing a target even as it tried to make the largest correction its program would allow. The evident remedy was to let it make a larger correction. By the time we understood the failure, we were editing an earlier movement that had appeared to go perfectly well.

The task in FetchSlide \citep{fetch,mujoco} is to send a puck sliding across a table so that it comes to rest near a target. Our robot could strike the puck directly or tap it first and then strike it again. We introduced a lag in the arm and varied the friction of the table. On many long shots both strokes now missed from the same starting position. Even perfect advice about which stroke to use would have left most of those targets out of reach. We set out to improve the stroke itself.

The attraction of the two-part stroke was that the robot could see the puck move before it had to commit to the final strike. If the puck had traveled less far than expected, or drifted to one side, the arm could adjust. We fitted a model of how changes in the last strike would affect the landing point and used it to compute the correction. Several versions of the controller then failed on precisely the same shots. The targets were far away and off to one side. Each time, the arm reached its limit as it tried to turn.

The original program gave the first tap extra force on long shots. It made good progress toward a distant target, at the expense of the distance over which a later change of direction could take effect. A lighter tap would leave the puck \emph{farther} from the target when the arm took aim again. On these shots that might be an advantage.

Figure~\ref{fig:tappaths} compares the two repairs on the difficult shots we used during development. Widening the limits rescued a few. Easing the tap brought every one of them within the scoring circle, even with the old limits. Several lighter taps worked. The particular multiplier we kept, $0.88$, was less important than the discovery of where in the stroke to intervene (Appendix~\ref{app:author}).

Two kinds of work survived in the controller. The programmer could settle in advance when to ease the tap. A test of distance and direction followed by a multiplication was enough. The adjustment to the final strike depended on the motion of \emph{this} puck. For that decision the programmer left the robot a model and time to use it. The same revision that made one response automatic gave the robot greater freedom in another.

\subsection{What the author could see}

It is easy to give a clean account of an edit after finding one that works. To study the work of finding it, we went back to the original controller and invited a coding agent to repair it independently. We varied a condition that had mattered in our own investigation. A score tells the author that a shot missed. The path of the puck can tell the author in which direction to change the stroke. In related work on online text classification, \citet{lee2026harness} varied how much an agent saw of the execution of its code.

We gave the agent the code and the results of twelve long shots. It could edit the controller twice, with a replay of its first edit in between. In one group of independent sessions the agent saw the starting positions and the successes and failures. A second group also saw trajectories, commands and signed errors. A third had in addition a description of the actuator lag. Each finished controller started every test shot afresh. The agent's experience could reach the robot only through the code.

All eleven misses in the original set had fallen short. We paused the original controller just before the final strike and applied each new function to the same states. Every first edit made from scores alone weakened the horizontal command on every shot. Every first edit made with the motion records strengthened it. On new tables even the weakest first revision in the second group outperformed the best second revision in the first (Figure~\ref{fig:authors}).

Yet it was in the revisions made from the poorer evidence that we found an especially interesting idea. On the second attempt, the agent put a check into the controller in all six sessions in that condition. The arm already measured the distance left to the target in order to aim. From the decrease in this distance the new code estimated how far the puck had advanced, compared it with the expected progress and adjusted the strike. The authors who could not see for themselves how far the puck had gone gave the robot a way of checking.

We identified this check on reading the submissions afterwards. The experiment compares whole revisions, with six sessions per condition. Appendix~\ref{app:author} gives the paired comparisons and the tests on the original table. The distinction that interests us survives the particular ranking of these submissions. There are two opportunities to put an observation to work. An author can use it to correct a rule, or arrange for the program to make the observation again each time it acts.

\subsection{What is worth settling in advance}

\begin{figure*}[t]
\centering
\includegraphics[width=\linewidth]{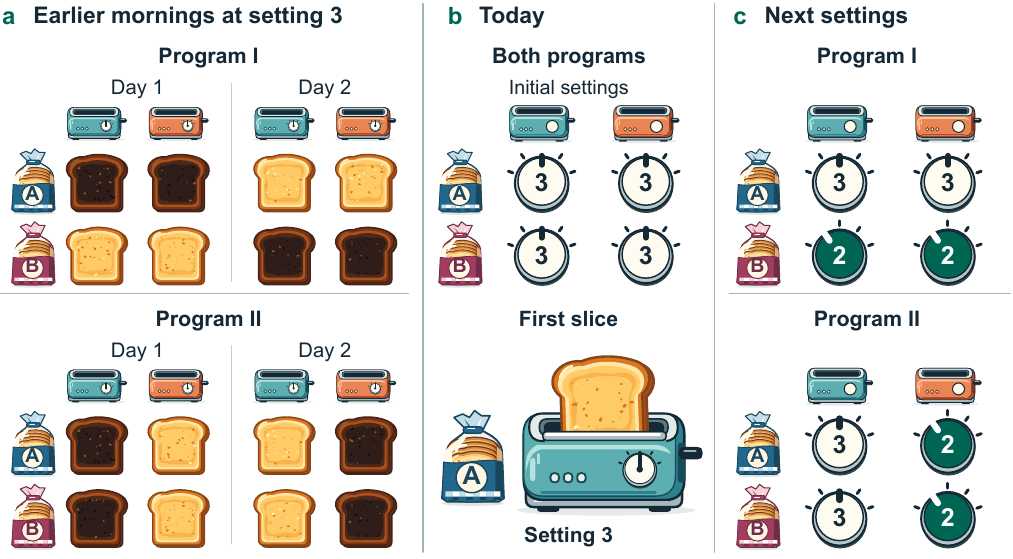}
\caption{In this thought experiment, today's golden slice matches Day 2 in both records. Both programs expect that morning to repeat and lower the heat wherever bread burnt. For Program I this means every slice from bag B. For Program II it means every slice in the right toaster.}
\label{fig:toast}
\end{figure*}

The division of labor takes many forms. A quadruped that had learned to get up after a fall sometimes fell straight back down on resuming its full stride. We could prescribe a gradual return to full steps. When to take the first step was better left to a check of the body's tilt and angular velocity. In packing, we could establish in advance that certain instances required every bin to contain a triple of items. Which item was about to lose its last possible partners had to be worked out anew as the bins filled (Appendix~\ref{app:edits}).

A reflex saves the work of reaching a judgment again. Even the simplest reflex, however, presupposes a judgment about repetition. The new shot must count as another long oblique shot, the next unsteady step as another occasion for caution. Once experience has given a program a way of telling which occasions belong together, that distinction can have a life of its own.

\section{What Experience Leaves Behind}\label{sec:cue}

In his reading of Hume, \citet[pp.~70--73]{deleuze1994} considers a familiar sequence. Again and again, $A$ is followed by $B$. There is a change in the observer for whom the appearance of $A$ now brings an expectation of $B$. Deleuze calls the contraction of successive cases into a present expectation a passive synthesis. It precedes the deliberate recollection of particular occasions.

There is a small difficulty in writing the sequence down. To write the second $A$ we have already decided in what respect the second occasion repeats the first. A person building a program that learns from repetition has to give this decision some form. Which differences between two occasions should the program disregard? The answer can determine what the program will learn from a single new event.

\begin{figure*}[t]
\centering
\includegraphics[width=\linewidth]{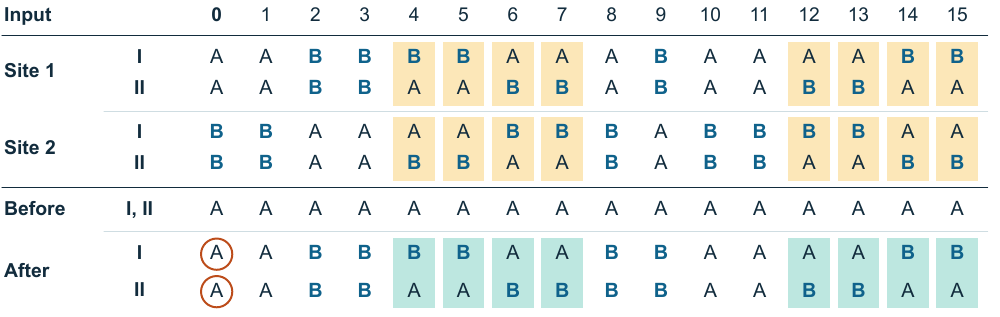}
\caption{Both programs see cache policy A win on input 0 (circles). They then disagree on eight other inputs (green). Above, swapping the gold cells between paired sites turns history I into history II. Each column keeps exactly the same records.}
\label{fig:thread}
\end{figure*}

In the thought experiment in Figure~\ref{fig:toast}, toast has been burning some mornings. The record of each bag of bread in each toaster is the same in the two histories. What differs is which slices burnt \emph{together}. In one history the trouble follows the bag across machines. In the other it follows the machine across bags. The first good slice this morning can therefore be evidence about the rest of a bag or about the next use of a machine.

\subsection{Learning which events belong together}

We wanted to separate these two contributions of experience experimentally. One is a record of how well an action has worked in a particular situation. The other is a relation between situations. To change one while keeping the other exact, we built a small computer system in which we could rearrange the past.

A web cache keeps pages so that it can serve a second request without fetching the page again. Space is limited. Admitting every page as soon as it arrives (policy A) is useful when a new set of pages is coming into demand. Waiting for a second request before admitting a page (policy B) protects popular pages from being displaced by passing traffic. The cost of a poor choice is a cache miss each time a needed page has to be fetched again.

Our service must choose a policy for each batch of requests before it sees the requests. Four binary features identify sixteen types of traffic. At a given site, some types tend to favor A and the others B. At the next site the winners can reverse. The one thing a program can learn across sites is which types tend to change sides together.

In an exploratory study we commissioned six programs. We told three of their authors which feature had once predicted the winner, leaving them to work out how to use that clue. The resulting programs gave it very different weight (Appendix~\ref{app:cachedata}). We then held the code fixed and let the program find a grouping in the records themselves.

Each column of our archive contains the request batches for one type of traffic and the miss counts of both policies on each batch. A row collects the results from one site. We exchanged entire batches, scores included, between rows within a column. This gave us two histories with exactly the same evidence about the performance of either policy on any one type of traffic. The types that tended to favor the same policy at the same site had changed (Figure~\ref{fig:thread}).

Each copy of the program chose the grouping that best explained its history from a list of fifteen possibilities. At a new site, either group was equally likely to favor A. A mistake with B was more costly, so both programs began by choosing A everywhere. We let both policies serve one batch and showed both programs that A had won.

\begin{figure*}[t]
\centering
\includegraphics[width=\linewidth]{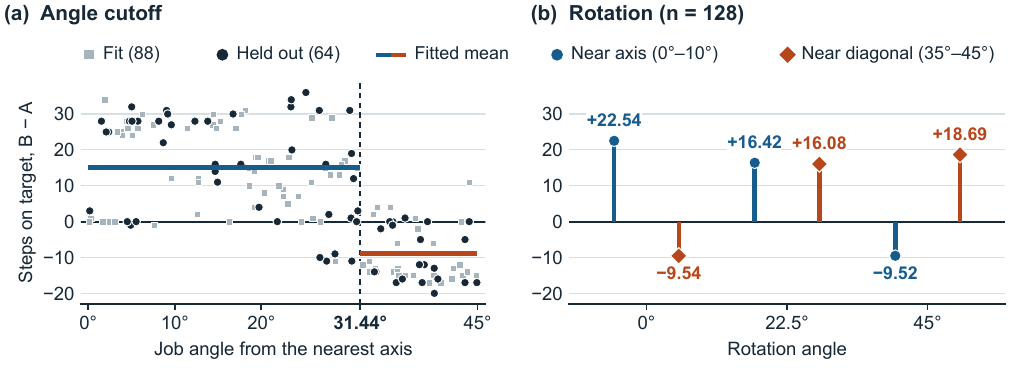}
\caption{Rotating the start and goal by $45^\circ$ reversed which push worked better in each group. (a) Positive values mean the block spent more of its 50 steps on target when pushed one axis at a time (B) than directly (A). (b) Each point averages jobs grouped by their original direction.}
\label{fig:formation}
\end{figure*}

The programs kept A for the traffic they had just seen. Each now chose B for the group it expected to behave in the opposite way. They disagreed on half of all traffic types. The extent of the disagreement follows from the construction. What we could test on fresh requests was its consequence. At sites that preserved the first grouping, the first program fetched fewer pages. At sites that preserved the second, the advantage changed hands (Appendix~\ref{app:cross}).

One observation can already put a grouping to profitable use. It takes at least two to begin to test it. Every proposed grouping gave A exactly the same chance of winning the first trial. Only with a second type of traffic can the program see whether the two tend to favor the same policy. A habit can shape the interpretation of an event before the event offers any reason to trust the habit.

The list of possible groupings made the intervention precise. We also let a predictor estimate directly how the advantages of the two policies varied together across sites, a way to learn structure across tasks \citep{kemp2010causal,lin2026empirical,kim2017scorespace,wang2018metabo}. Preserving the rows helped when the old relations held and hurt when they broke. Predicting a winner from another result requires a judgment about which features support generalization \citep{kemp2007over} and which circumstances can be inferred from a reward \citep{hong2020latent}. In this experiment we could locate a source of that judgment in the arrangement of the records.

\subsection{A distinction can outlive an answer}

The cache program had a separate place to store a grouping. Many useful programs appear to keep only the answer. In Soar, for instance, a rule acquired in solving a subgoal allows a later search to be skipped when its conditions recur \citep{laird1986soar}. What becomes of the conditions when the answer wears out?

In FetchPush \citep{fetch,mujoco}, a robot earns credit for the time a block stays near a goal. It can push straight toward the goal or move the block along one axis at a time. Changing axes takes time because the gripper must come around to a different face. A coding agent proposed several ways of describing the geometry of a push. On old jobs a particularly good predictor of the better movement was the angle to the nearest axis. For a nearly horizontal or vertical job the program split the push into two legs. Near a diagonal it pushed straight (Figure~\ref{fig:formation}).

We rotated the physical starts and goals together by $45^\circ$ while leaving the job descriptions unchanged. For jobs concentrated near eight directions, the old rule now favored the worse movement on average in \emph{both} groups. We nevertheless gave that rule to a new program. Its sole use was to sort jobs by the answer it would once have given. The new program tried both movements on four jobs and kept a separate account of their scores for each group.

This program kept the block on target longer than one that pooled the very same scores. It made exactly the choices it would have made had we handed it the angle test. The old controller could pass on a distinction to a successor that knew nothing about angles. In this geometry simply reversing the old answers worked even better. At half the rotation both groups favored the same movement, and the value of keeping them apart largely disappeared (Appendix~\ref{app:stationdata}).

A striking antecedent comes from \citet{vaughan1988sets}. When the photographs rewarded in an experiment with pigeons repeatedly switched between two sets, early trials came to guide responses to pictures yet to appear. The useful continuity lay in which pictures changed together. Work on reusable state abstractions \citep{abel2018lifelong}, successor features \citep{barreto2017successor} and combinations of skills \citep{barreto2019keyboard} likewise asks what remains useful under change. The pushing experiment suggests a particularly economical place to look for a distinction. It may still be recoverable from the pattern of obsolete answers.

In pushing, the old controller determined which jobs would share a correction. In shogi, the programmer could change which positions shared a correction simply by choosing where to edit the code. A compact shogi evaluator \citep{hellohazime2026shogicode} expands a short string into a table of weights using a trick borrowed from a digit classifier \citep{cranmer2026mnist}. We corrected the score of one opening move by editing the string or by editing the expanded table. Both edits achieved the correction. The string edit changed several weights at once, so the programs now disagreed about seven other opening moves. Compression had made some scores easier to change together than separately (Appendix~\ref{app:shogi}).

The programs we have considered could already distinguish one traffic type, direction or board position from another. In a physical skill, acquiring the very ability to make a distinction can be much of the work of learning.

\begin{figure*}[t]
\centering
\includegraphics[width=\linewidth]{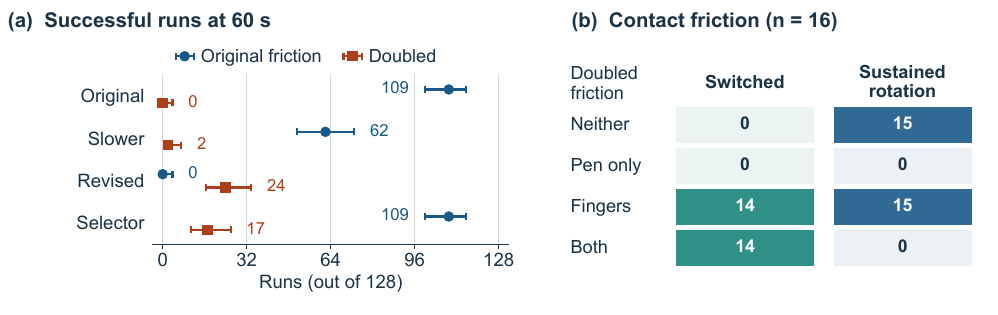}
\caption{Friction between fingers triggered the switch. Friction against the pen stopped the spin. (a) We doubled friction across the hand on 128 paired releases. Bars show marginal 95\% Wilson intervals. (b) We varied the contacts separately on 16 development starts, counting switches at 180 ms and sustained spins with the original routine.}
\label{fig:penplot}
\end{figure*}

\section{Learning to Perceive}\label{sec:sense}

A pupil can imitate a swimming instructor on dry land. In the account given by \citet[pp.~22--23, 164--165]{deleuze1994}, the difficulty begins in the water. What remains to be learned is how the movements of the body meet those of a wave. A wave can lift a swimmer or break over a swimmer's head. What matters to the swimmer becomes perceptible in the course of an encounter.

There is a practical implication for a programmer trying to improve a movement. It may take a particular contact to reveal a difference that matters. The program has to bring about that contact, register its consequences and still have time to respond. Our first attempt to teach a hand to feel the friction of a pen seemed to dispense with the contact altogether.

\subsection{The hand feels itself}

The hand catches a falling pen and must keep it spinning for a minute. A grip that works well on one surface can stop the pen turning on another. Following the friction experiments of \citet{wang2026pen}, we doubled sliding friction on the hand in the simulation released by \citet{weng2026pen}. A program reading the finger joint angles could distinguish the two settings just 180 ms after release. On inspecting the replay, we found that the pen was still in the air.

The fingers had touched one another. Changing friction on the hand had changed two kinds of contact at once. We separated them. When we changed only the contact with the pen, the program kept the old routine on every development start and the pen lost its spin every time. Changing only the contact between fingers prompted a switch on nearly every start, although the original routine almost always worked (Figure~\ref{fig:penplot}).

\begin{figure*}[t]
\centering
\includegraphics[width=\linewidth]{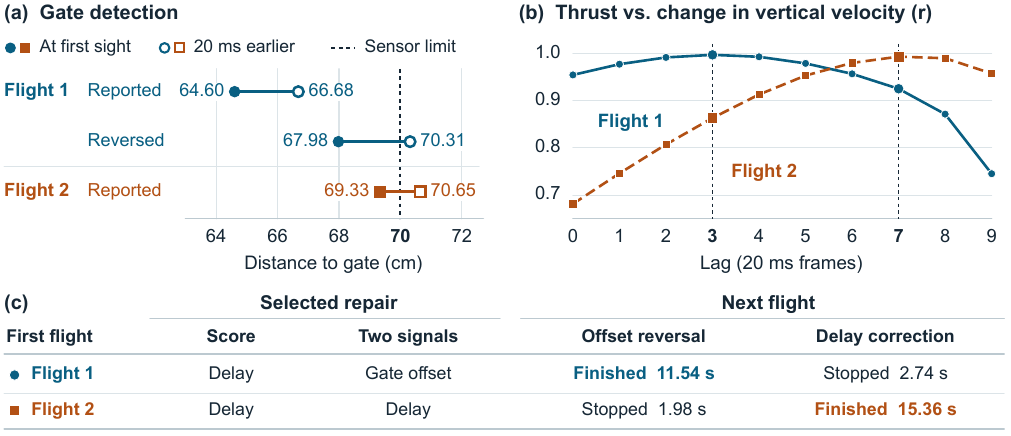}
\caption{Both flights ended after two seconds without passing a gate. (a) In flight 1 the reported position put the gate in range one frame too early. (b) In flight 2 the drone responded late to thrust. (c) Each flight revealed which repair would let the drone finish from a new start.}
\label{fig:flight}
\end{figure*}

We now held friction between the fingers fixed and let the hand continue its usual motion until 560 ms after release. By then it had caught the pen. We subtracted the joint motion of an empty hand to isolate the contribution of the catch. A classifier trained on labeled releases used this difference to choose how to continue. On fresh releases the hand retained almost all its old successes at ordinary friction and recovered some spins at high friction. Most high-friction releases still defeated both routines (Appendix~\ref{app:pen}).

A reading can be an excellent guide to which setting an experimenter selected and a poor guide to which movement a hand should make. The earlier the reading, the more attractive it is for control. The fact that it arrived \emph{too} early was precisely what gave away our mistake.

\subsection{Making a difference observable}

The hand had a useful contact coming if it waited. Sometimes the only way to learn is to seek one out. In a two-arm manipulation task, the robot must pick up a puzzle cube, turn a layer and set the cube down. Its joint angles reveal an error in the reported position of its gripper. If the cube's reported position shares the error, the robot should correct both positions. Otherwise it should trust the report about the cube.

We arranged pairs of scenes that gave the robot identical observations up to the approach. The fingers descended near an edge where the cube would arrest them in only one of the two scenes. With this brief test the robot completed the turn in both scenes of every pair. A fixed choice of either position or their midpoint, made after exactly the same movement, rarely succeeded on both (Appendix~\ref{app:cube}). Part of learning where to grasp had been to find a place where it was useful to touch.

\begin{figure*}[t]
\centering
\includegraphics[width=\linewidth]{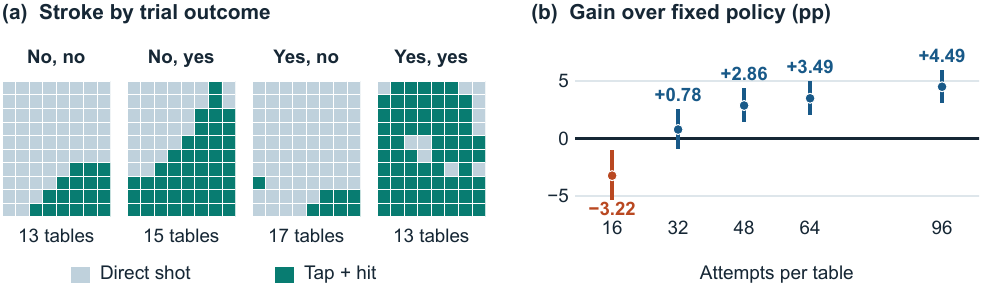}
\caption{Both shots missed the 5 cm target on 58 tables. Larger circles separated them into four groups. (a) Labels record whether the direct shot came within 10 cm and the two-hit shot within 8.5 cm. Shot length increases rightward and the lateral component upward. (b) Gains include two unscored trials per table. Bars show paired 95\% intervals across all 64 tables.}
\label{fig:questions}
\end{figure*}

A flight through a course of gates provides many observations for free. The difficulty is to recognize which ones will help after a crash. The two flights in Figure~\ref{fig:flight} ended at the same time without clearing a single gate. In one, the sensor gave the displacement of the gate from its mapped position with the wrong sign. In the other, commands took too long to reach the motors. We kept each fault in place across launches so that a diagnosis could guide the next flight.

The drone could exploit two regularities. A gate first comes into view at a known range. The drone could check which sign of the displacement put the gate at that range. A change in thrust takes time to show up in vertical speed. The drone could measure whether the response came late. From the same flight record, keeping these two measurements in place of the time and gate count led to more completed flights on both the original and a modified course. Keeping seven more measurements changed none of the choices of repair (Appendix~\ref{app:flying}).

\subsection{A score and an observation}

The two flights earned the same score and called for different repairs. The flight records helped because they preserved a distinction the score had erased. In the sliding task we could ask how much of such a distinction a robot could recover with just one bit of feedback per shot.

This time the strokes were fixed. The robot had two practice shots from a common start on a new table, one direct and one with a tap. It had to decide which stroke to use for later targets at different distances and angles. The sensor could send back just one bit per practice shot. A natural message was whether the shot had scored, that is, whether the puck had stopped within 5 cm of the target.

We used 40 earlier tables to choose the two radii in Figure~\ref{fig:opening}. We judged each pair by how often the robot scored \emph{after} practice. The search settled on 10 cm for the direct shot and 8.5 cm for the two-part stroke. Given the two answers on a new table, the robot looked up old tables with the same answers and favored the stroke that had worked better there on similar shots. The scoring circle stayed at 5 cm throughout.

On 58 of 64 fresh tables both practice shots missed. The larger circles separated those tables into four groups (Figure~\ref{fig:questions}). On these tables the robot outscored even the best single assignment of strokes to distances and angles that we could construct in hindsight on the same grid. Across all tables the gain over recording hits was 4.07 percentage points. A second way to make the observation informative was to change where the robot practiced. Once we chose a start at which the shots sometimes went in, the advantage of the larger circles shrank considerably (Appendix~\ref{app:endpoint}).

The choice of a movement and the choice of what to notice are intimately related. A different movement can make an old sensor useful. A different reading can make a failed movement instructive.

\begin{figure}[t]
\centering
\includegraphics[width=\linewidth]{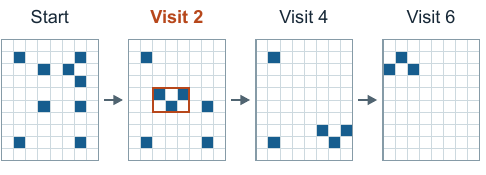}
\caption{The arrow visits two dots between pictures. This timing lets the program check where the arrow should appear after the second visit (red box). First demonstration of ARC-AGI-2 puzzle \texttt{5545f144}, redrawn in blue and white.}
\label{fig:arrow}
\end{figure}

\begin{figure*}[t]
\centering
\includegraphics[width=\linewidth]{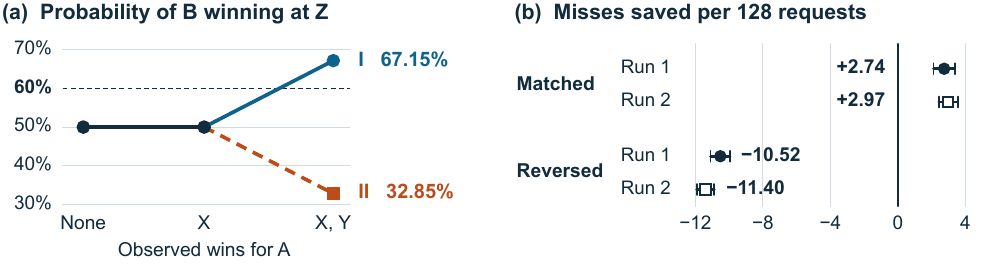}
\caption{Only the second observation separates the forecasts. (a) The dashed line marks the threshold for choosing B. (b) Savings over keeping all pairwise counts when the old relation holds or reverses. Each run covers 6,144 sites. Bars show paired 95\% bootstrap intervals over 128 blocks.}
\label{fig:secondlesson}
\end{figure*}

There is a quieter form of this discovery that can occur even after a problem has been solved. We worked through public ARC puzzles individually \citep{chollet2019,chollet2025arc}. In one, a coding agent had already found the route an arrow took among dots and produced the right final grid. A human collaborator noticed a rhythm in the intermediate pictures. In one demonstration a picture appeared every two visits to a dot, in another every visit, in a third every five.

The agent wrote a check that reconstructed the picture whenever one was due (Figure~\ref{fig:arrow}). The route stayed the same. We then turned the arrow around in the second picture. The old program still returned the original answer. The new one reported that no route fit the evidence. Learning when to expect a picture had turned it into a way of discovering an error.

An expectation now had consequences for the program. It could make the program reject a solution it would once have accepted. The next step is to let experience revise the expectation itself.

\section{When Learning Becomes a Reflex}\label{sec:hidden}

The robot that learned to make use of two missed shots arrived at each new table with a considerable education. Its authors had chosen where to try the strokes. Experience on earlier tables had determined what to measure. The code specified how to use the two results. With all this work behind it, the robot could learn something about a table it had never encountered in the time it took to play two shots.

There are two episodes of learning here, one of which produces the other. A way of learning that takes considerable intelligence to discover can itself become a routine. The history of this idea runs through Harlow's learning sets \citep{harlow1949sets}, studies of preparation for future learning \citep{bransford1999rethinking,schwartz2004inventing} and experiments on how people acquire the structure of a family of movements \citep{braun2009structural}. One attraction of studying it in code is that we can interrupt a routine, remove just one of its experiences and let it continue.

\subsection{What the first observation does to the second}

The cache in Section~\ref{sec:cue} can use one result to predict another. We built a second version in which the useful evidence consists in the \emph{agreement} of two results. The service must now choose a policy for traffic of type $Z$ after trying both policies on types $X$ and $Y$. In one archive, whenever the same policy won on $X$ and $Y$, policy B won on $Z$. In another, agreement went with a win for A. In both archives, knowing either winner alone leaves the contest at $Z$ evenly balanced.

\begin{figure*}[t]
\centering
\includegraphics[width=\linewidth]{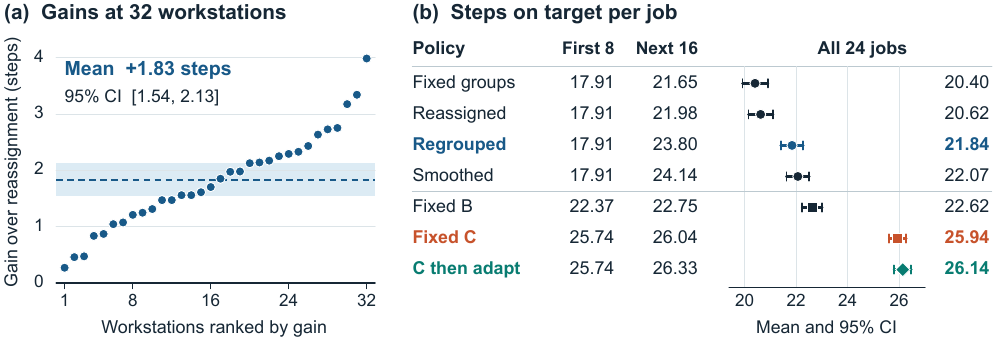}
\caption{At every station, the robot beat a control that made just as many direct pushes. (a) The control assigned them at random within matched groups. (b) Each job lasts 50 steps. We used actual scores for the first eight jobs and held-out starts to estimate the next 16. The band and bars show 95\% intervals over 32 stations.}
\label{fig:pushplot}
\end{figure*}

A win for A on $X$ leaves the forecast for $Z$ unchanged. If A also wins on $Y$, a program that remembers the first result can now recognize an agreement. In one archive that agreement favors B on $Z$. In the other it favors A. Erasing the first result leaves the program with a single win on $Y$, which tells it nothing about $Z$. Even with noise the two forecasts after an agreement are far enough apart to change the decision (Figure~\ref{fig:secondlesson}). Retaining every pairwise frequency loses this relation (Table~\ref{tab:xyz}).

We looked for the same effect in pushing. At a new workstation the orientation of the job may have changed by an arbitrary angle. Our program keeps several possible rotations in play. A good score gives weight to rotations under which the movement just made would have been a good choice. The weights can shift considerably while the balance still favors the same movement everywhere.

We stopped the robot after one push. Whenever it still preferred the same movement in every direction, we made a copy and erased the score. We gave both copies the result of the same second push. Their later choices sometimes diverged. On average the extra score was worth very little in time on target (Appendix~\ref{app:stationdata}). Our intervention had detected a memory. A different comparison was needed to find out whether the robot was putting what it learned to good use.

\begin{figure*}[t]
\centering
\includegraphics[width=\linewidth]{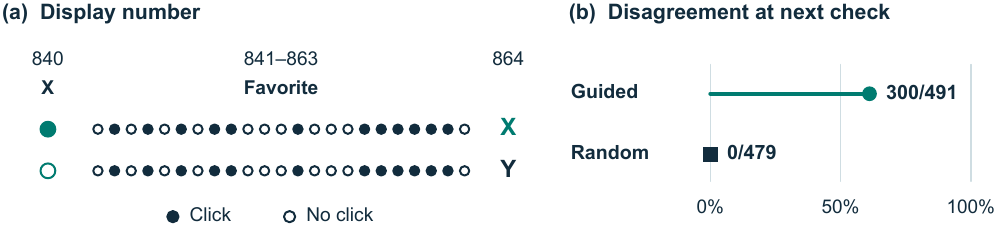}
\caption{A click changed which option the program checked next. (a) Only the upper replay registered a click on X. It returned to X while the other tried Y. (b) We selected pairs that first differed at a scheduled check and matched on all 23 intervening displays and outcomes.}
\label{fig:nextcheck}
\end{figure*}

Each possible rotation links the fate of a push in one direction to the prospects of a push in another. When we scrambled these links, the robot performed worse after eight jobs. It also pushed directly less often. Perhaps the advantage of keeping the links came simply from using one good movement more often. We gave another controller exactly as many direct pushes within each group of comparable jobs and assigned them at random. We could calculate the average over all these assignments because we had tried both movements from each starting state. At every one of 32 new stations the robot did better choosing the jobs for itself (Figure~\ref{fig:pushplot}). Part of what it had acquired was a sense of \emph{where} to depart from its usual movement.

\subsection{How a habit shapes its own evidence}

So far we have been able to hand two programs the same observations. A learner acting on its own helps decide what it will see. A particularly difficult case arises when the action it takes every day goes on working exactly as expected. An alternative can quietly become better. Nothing in the familiar experience calls for a change.

In a simulated recommendation service a program earns clicks by displaying one of three options. It sees the response only to the one it displays. We made an unpopular option overtake the favorite at an unknown time, leaving the favorite's click rate unchanged. This is a problem of detecting a local change in a bandit \citep{alami2023change}. It lets us examine a second effect of experience. A result can change what the program seeks to learn next.

On 23 out of every 24 displays the program chose its current favorite. On the remaining display it checked an alternative. One rule picked an alternative at random. The other estimated how many clicks the service might be forgoing by sticking to its favorite and checked the option with the greater expected gain. Both updated their estimates in the same way.

We replayed pairs of histories that first differed by one click at a check. We selected those in which the next 23 displays and all their outcomes were identical. Under the rule that considered potential gains, the two copies often parted ways at the next check. The one that received a click returned to the option it had just tried. The other checked its remaining alternative (Figure~\ref{fig:nextcheck}). With random checks, the two copies always stayed together. The first visible consequence of the click was a difference in what the program tried to find out.

\begin{figure*}[t]
\centering
\includegraphics[width=\linewidth]{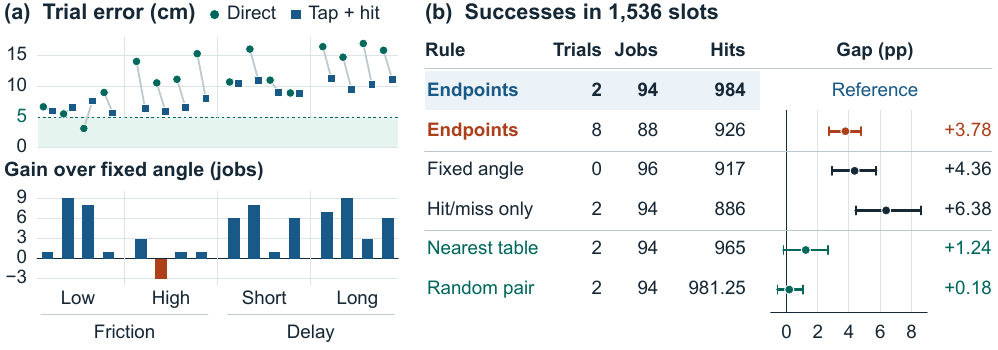}
\caption{Even when both practice shots missed, their landing points helped on 14 of 15 tables. (a) Each pair of dots and the bar below it describe one table. (b) Practice uses part of the 96 shots per table and earns no credit. Gaps favoring the first row are positive. Bars show paired 95\% intervals across 16 tables.}
\label{fig:endpoint}
\end{figure*}

Over all streams with a hidden improvement, random checks encountered the new winner sooner on average. The guided checks took longer to find it but brought it into regular use sooner (Appendix~\ref{app:checks}). Finding an alternative and gathering enough evidence to rely on it made different demands on the same small allowance for inquiry.

Habit has now entered the account twice. It is something experience has made, and it takes part in making the experience still to come. In particular, a habit can determine how soon a learner encounters a reason to change. This delay matters as soon as we begin to count on learning to help us in unfamiliar surroundings.

\section{Generalization in a World That Can Be Learned}\label{sec:travel}

\citet{wengonline} suggests that a coding agent able to rewrite a program in seconds could solve problems of generalization by learning online. The proposal changes what we might hope to get right in advance. A robot sent to play on many kinds of tables could arrive with a stroke for every surface. It might get just as far with one good opening movement and a reliable way of learning from it.

It is worth taking the idea to its limit. Suppose a revision took no time at all. The hand would still have to wait for the pen to reach it. A service that always showed the favorite could wait indefinitely for a sign that another option had improved. The time it takes to learn includes the time it takes the world to supply a useful difference. Part of the ingenuity of a heuristic goes into shortening that wait.

Our experiments let us measure this part of the problem. We write the means of adapting into a program before its first encounter with a new setting, then charge it for the occasions it uses to learn. The cost of authoring the program, including any time a coding agent would spend on a fresh rewrite, is a separate quantity. What we can measure here is how much work remains for a discovery to improve.

\subsection{The time a discovery has to pay for itself}

In an early experiment on sliding, a new stroke rescued many shots the old one missed and spoiled many the old one made. Eight practice shots gave the robot a good idea of when to keep the old stroke. Given a full session of work in addition to the practice, it comfortably beat a fixed rule. Given the same total time as the fixed rule, it finished almost level (Appendix~\ref{app:edittest}). The high price of an apparently good diagnosis prompted a change in the experiment.

We cut practice down to one shot with each stroke. The robot measured how far each shot traveled relative to a reference table and used the difference to adjust its predictions for later shots. On sixteen new tables this was enough to improve on a rule that chose the stroke by direction, even after paying for practice. At fifteen tables both practice shots missed (Figure~\ref{fig:endpoint}). The work on one-bit observations in the preceding sections grew out of this result. How much of the information in a landing point had made these misses useful?

The length of the visit matters as much as the number of trials. Over $H$ shots, a fixed rule with success rate $q$ expects $Hq$ hits. With $k$ unscored trials and a subsequent success rate $p$, the expected gain is
\[
(H-k)p-Hq = H(p-q)-kp .
\]
The gain from playing better accumulates with every shot. The cost is due at the beginning. This familiar concern in evaluating adaptation \citep{zintgraf2020varibad} can reverse the comparison without a change to either program.

On the 64 tables of Figure~\ref{fig:questions} we compared the robot using two learned radii with the best fixed map chosen in development. With sixteen opportunities on each table, the fixed map won. At 32 the two were close. By 96 the robot was ahead by 4.49 percentage points. This comparison gives practice its full price. The earlier comparison with two hit signals gave both programs exactly the same time to practice. One comparison tells us whether it pays to practice. The other tells us what it pays to notice.

\begin{figure*}[t]
\centering
\includegraphics[width=\linewidth]{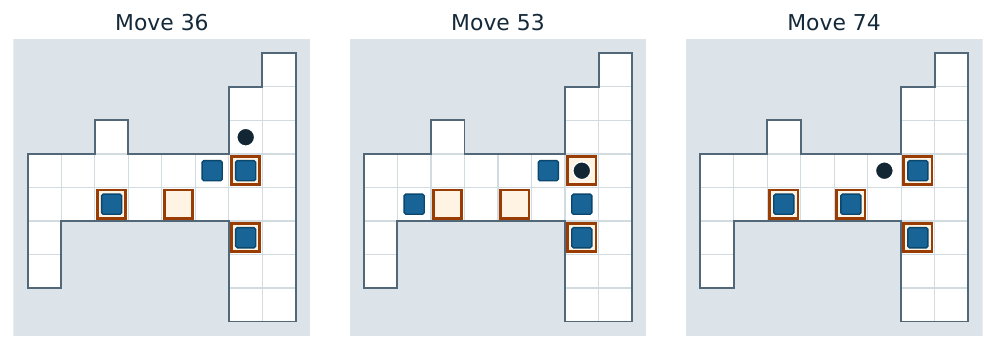}
\caption{At move 36, three boxes are already on target. To solve this puzzle the player must move at least two of them off their targets, as at move 53. Blue squares are boxes, orange outlines are targets and the dot is the player. Boxoban Hard \citep{guez2018levels}.}
\label{fig:boxroute}
\end{figure*}

\subsection{Learning in the course of action}

A useful test can be part of the work itself. In dual control, an action both changes a system and reveals something about it \citep{klenske2016dual}. Much as in choosing informative tests under noise \citep{golovin2010noisy}, its value depends on the distinctions it makes possible. The first tap in Section~\ref{sec:author} reveals how far the puck has traveled under the combined effects of friction and delay. It advances the puck on a shot that can still score.

We tested the complete controllers from Section~\ref{sec:author} on a separate set of tables with substantial lag and long shots. Adjusting the final strike to the motion of the puck brought 1,502 of 1,536 shots home, against 1,409 for a fixed correction tuned in development. Two additional practice shots per table improved the subsequent success rate slightly. Charging for them left the robot with fewer hits than it had obtained just by watching the puck in motion (Appendix~\ref{app:endpoint}).

In pushing, the robot could diagnose delay from the height its hand reached immediately after the first command. A weak lift meant a command was still in the queue. The controller then aimed for where the hand would be when the command took effect. Reversing which response triggered the correction preserved the number of corrections and destroyed most successful handoffs. It mattered that the right movement was also a good test (Appendix~\ref{app:delay}).

How much can be left to learning also depends on what the program is free to change. On the long shots above we tried both original strokes from every start. Both missed on 848 starts. The revised controller with two calibration shots recovered 837 of these misses, at the cost of ten old successes. Table~\ref{tab:options} gives the same accounting for the other tables and the spinning pen. In each, most remaining failures called for a larger repertoire of actions than the choice rule had been given.

Fast learning can take over a part of generalization by moving a decision closer to the moment when the evidence for it becomes available. The capacity to do so has an earlier history. The robot arrived with a stroke it could vary, a way of reading the result and some knowledge of how one shot bears on another. What can a new learner inherit of the work that made this possible?

\section{The Inheritance of Intelligence}\label{sec:inherit}

A programmer opening an old project may find a working controller, a directory of failed runs and a small test written in the course of a difficult repair. At first the controller is likely to be the most useful of the three. Years later, on a different machine, the test may be the only part of the project still in use. Its author noticed a way for things to go wrong that the new machine shares with the old one.

Programs give an unusually literal sense to the inheritance of a skill. A later learner can run the very code an earlier one wrote. Systems that search for better programs \citep{romera2024funsearch,liu2024eoh} can also retain a library of skills \citep{wang2024voyager}, advice distilled from comparisons \citep{ye2024reevo} or the reasoning behind particular changes and their outcomes \citep{yu2026sim}. The unit of revision can be as large as a robotics policy repository \citep{elmaaroufi2026rho}. Each form of preservation leaves a different amount of work for the recipient.

The old pushing controller offered a way of sorting new jobs to a learner that could execute it. The failed shots offered material for designing a better observation to a learner that could analyze them. A harder case arises when even the objects and actions have changed. We encountered it in a series of problems about planning.

\subsection{The life of a problem}

An agent carrying a key comes to a locked door with a ball in the way. It can carry only one object, so it puts the key down. Our first controller had a good reason to mark the discarded key as used. Otherwise the agent could pick it straight back up and repeat the same sequence forever. The mark worked so well that once the ball was out of the way the agent left the key behind.

Part of the repair concerned the time at which a decision should be reconsidered. The controller could look again for a key once it could reach a matching lock. Another part concerned the place to put the key down. Before releasing it, the controller checked that it would still be able to reach a square beside it (Appendix~\ref{app:edits}). A decision made to get past one obstruction could create the next.

The issue appeared again in Boxoban \citep{guez2018levels}. A player pushes boxes onto targets. To push a box to the right, the player must be able to stand on its left. A box may be one step from home and the player a long way from being able to take that step. Accounting for which side the player could reach improved the solver under a fixed limit on search expansions. Getting a box home could itself cost access. In the position in Figure~\ref{fig:boxroute}, every solution requires at least two boxes already on target to leave their targets again.

By the time we turned to routing vehicles, we had written down a question to carry over from these problems. \emph{Whose route will disappear if the others finish first?} Each vehicle stays parked at its destination. We temporarily turned destinations into walls and checked which vehicles could still get near their own destinations. We then restored the map and planned first for the vehicles at risk of being cut off.

On 96 new routing problems, planning in this order solved 89 on the first attempt, compared with 76 for shortest routes first. After retries most of the difference disappeared. The new order saved the planner much of the work of discovering an obstruction by running into it (Appendix~\ref{app:planning}). What passed between tasks was a question the programmers had learned to ask. Its answer in the new setting required a new computation.

Even the question can need revision. In a train puzzle in ARC-AGI-3 \citep{arc2026third}, we repeatedly asked a planner to get a green passenger to the front at a station. The two cars ahead could serve as a bridge for the passenger. The intermediate goal we had given the planner ruled out the very arrangement that made the destination accessible.

\citet[pp.~162--165]{deleuze1994} distinguishes possessing a rule for obtaining solutions from learning one's way into a problem. There is a difference in their lifetimes. A problem can survive a succession of good solutions. It can also come into better focus after a solution has been found. The person who noticed the rhythm of the arrow in Section~\ref{sec:sense} could explain something about the puzzle that a correct answer had left quite obscure. The explanation in turn made it possible to detect a new kind of mistake.

\subsection{What a successor should be able to test}

The more often a program changes hands, the harder it becomes to tell which parts still serve a purpose. A maintainer may reasonably try removing code that makes no difference on the entire test suite. We measured how much this test of redundancy can miss.

We wrote four corrections for a robot arm subject to delay, rotation, changes in gain and drift. On 93 ordinary starts every combination of keeping and deleting the corrections produced exactly the same sequence of commands. We replayed these starts under five combinations of disturbances. With all four corrections present the block finished on target in 387 of 465 trials. With all four gone it did so in 123 (Appendix~\ref{app:delay}). On an ordinary day all that code could disappear without leaving a trace in the robot's behavior.

A good test can preserve the circumstances under which a line of code has a reason to exist. SCALPEL checks a repaired action against the requirements of the next action and selected past successes \citep{scalpel}. Concerns about regressions on unfamiliar inputs and about changes to the evaluator itself \citep{anand2026refactoring,kim2026drift} give us reason to keep the scoring rule independent of the code being revised. For a program that learns, a useful test can span several decisions. It can specify the experience that should cause a change and the other cases to which that change should extend.

The number $0.88$ suffices to reproduce a tap. A successor hoping to understand why it works would also benefit from the trajectory of a miss and the result of allowing a larger turn. Together they preserve a choice between explanations. A later author can reopen it when a new table makes the old answer doubtful.

\section{Discussion}

Two intuitions about heuristic learning seem to point in opposite directions. If a reflex is a cache for intelligence \citep{wengdec}, then a success of learning consists in settling a matter so well that it need never be thought through again. If sufficiently rapid learning can solve a problem of generalization \citep{wengonline}, then there is an advantage to leaving the matter open until the circumstances are known.

The two intuitions meet in a peculiar feature of a learned skill. What becomes automatic can be the very means by which a question is kept open. The first movement of a skilled hand can be settled in considerable detail precisely so that a later movement can answer to the object it touches. The more dependable the first movement, the easier it may be to recognize what the object contributed to the encounter.

\subsection{Where intelligence is exercised}

The economy of a reflex is local. To execute a rule a million times can be cheap even if finding it, establishing its range and recognizing the occasion to retire it are expensive. Coding agents change who can do this work. They also give us an opportunity to study its distribution. In the stroke experiment, we could vary what an author saw, read what it wrote, and discover what the robot subsequently checked for itself. These are three distinct places at which a system can improve.

Our interventions make the contributions of the designers especially clear. In the cache we built a world with recurring groups. In pushing, a coding agent proposed features and the scores selected among them. In sliding, we specified a family of circles within which the program could learn a useful measurement. The hand learned from labeled releases. The experiments tell us what particular discoveries made possible. The cost of making those discoveries and the chances of making them again are harder to estimate. A comparison of discovery processes would have to give the authors comparable access to failures, a budget for investigating them and a common test of what their revisions preserve.

The same distinction matters when a demonstration travels. In a hardware report, \citet{sharp2026arm} describes an arm moving a bar between slots for thirty unattended round trips. The author tested code written by Claude in simulation and revised it on the arm. An especially valuable record to accompany such a result would be the first observation on hardware that called for a revision. It would tell a second laboratory something to watch for when the code met a different arm.

\subsection{What a program makes visible}

The possibility of inheriting a way to learn is familiar from meta-learning. Earlier experience can shape the initial parameters of a network \citep{finn2017maml}, the representation it infers for a new task \citep{rakelly2019pearl} and the weight it gives to examples \citep{vinyals2016matching}. The update itself can be learned \citep{oh2020discovering} or discovered by searching over programs \citep{real2020automl}. A network may supply the distinctions that a programmer would find hardest to express. In the systems studied here a network can also be the author of an explicit rule.

One way to bring these lines of work into contact is to follow an update beyond the example that prompted it. The neural tangent kernel describes how training couples predictions across inputs \citep{jacot2018ntk}. In reinforcement learning, related work studies changes across states \citep{lyle2022dynamics}, gradient alignment \citep{bengio2020interference} and interference measured through prediction error \citep{liu2023interference}. In a particularly close experimental comparison, \citet{scott2024beyond} trained on one member of a previously matched pair and tested the effect on the other.

An explicit program lets us intervene on the relation itself. We can move two records apart while preserving every score, change which positions share a weight or erase a single observation between two decisions. We can then follow the effect until a choice changes and replay the action it displaced. In pushing, erasing the first score changed how the robot responded to the second, with little effect on average performance. A separate experiment showed where the robot gained after eight jobs. Given the same number of direct pushes, it kept the block on target longer by choosing which jobs received them. Appendix~\ref{app:audit} describes how to separate these questions when the decisions can be enumerated.

\subsection{The limits of a habit}

The hardest failure for a learning system to discover may be a failure of its own way of observing. A hand that reads the friction of its fingers can keep making excellent predictions as long as the experimenter changes both contacts together. A recommender can make accurate predictions about the one option it continues to show. More experience of the same kind can give both systems greater confidence.

In these cases the crucial step was to imagine two circumstances that the familiar observation would treat alike and find an action that could separate them. Much of that work still fell to us. A useful next experiment would give a coding agent a successful controller and let it design the test that would give a successor reason to doubt the controller. The successor could face a different hand, with the two sources of friction varied independently. The test would earn its value if it led the successor to revise the right movement sooner.

An account of how a habit forms might end when a response becomes effortless. For heuristic learning that moment is also a beginning. A movement the robot can now rely on gives it a way to feel an unfamiliar surface. A distinction it no longer has to discover lets one new event speak for many others. A check it performs without deliberation can bring a settled answer back into doubt.

What intelligence leaves behind can become the ground on which it begins again.

\section*{Impact Statement}

One mistaken observation can affect many users or physical tasks. We suggest logging which decisions each update changes and checking both average performance and success at handoff. Our robots operate in simulation. Before deployment, test limits on exploration and handoff losses under the actual timing and sensing conditions.

\section*{AI Disclosure Statement}

Generative models were used to develop research questions, propose and implement heuristics, build simulations and analysis code, inspect results, prepare figures and draft, translate and revise the manuscript. GPT coding agents wrote experimental programs, including the cache learners described above. Claude contributed to the organization, drafting and revision of the text. Claude and Gemini provided critiques of the argument and presentation. We distinguish interventions on a single generated program from comparisons across independently written programs. Checks included held-out simulation starts, replay of logged decisions and separate implementations of selected numerical analyses. The analysis of what an agent learned is based on its executable outputs and recorded decisions.

\bibliographystyle{icml2027}
\bibliography{sources}

\begin{thebibliography}{78}
\providecommand{\natexlab}[1]{#1}
\providecommand{\url}[1]{\texttt{#1}}
\expandafter\ifx\csname urlstyle\endcsname\relax
  \providecommand{\doi}[1]{doi: #1}\else
  \providecommand{\doi}{doi: \begingroup \urlstyle{rm}\Url}\fi

\bibitem[Abel et~al.(2018)Abel, Arumugam, Lehnert, and Littman]{abel2018lifelong}
Abel, D., Arumugam, D., Lehnert, L., and Littman, M.
\newblock State abstractions for lifelong reinforcement learning.
\newblock In \emph{Proceedings of the 35th International Conference on Machine Learning}, volume~80 of \emph{Proceedings of Machine Learning Research}, pp.\  10--19. PMLR, 2018.
\newblock URL \url{https://proceedings.mlr.press/v80/abel18a.html}.

\bibitem[Alami(2023)]{alami2023change}
Alami, R.
\newblock Bayesian change-point detection for bandit feedback in non-stationary environments.
\newblock In \emph{Proceedings of the 14th Asian Conference on Machine Learning}, volume 189, pp.\  17--31. PMLR, 2023.
\newblock URL \url{https://proceedings.mlr.press/v189/alami23a.html}.

\bibitem[Anand(2026)]{anand2026refactoring}
Anand, R.
\newblock {[Detecting forgetting on unseen inputs after refactoring]}.
\newblock {X} reply by \texttt{@Cooper\_Pair\_}, December 27, 2026.
\newblock URL \url{https://x.com/Cooper_Pair_/status/2137306592441987330}.

\bibitem[{ARC Prize Foundation}(2026)]{arc2026third}
{ARC Prize Foundation}.
\newblock {ARC-AGI-3}: A new challenge for frontier agentic intelligence.
\newblock \emph{arXiv preprint arXiv:2603.24621}, 2026.
\newblock URL \url{https://arxiv.org/abs/2603.24621}.

\bibitem[Barreto et~al.(2017)Barreto, Dabney, Munos, Hunt, Schaul, van Hasselt, and Silver]{barreto2017successor}
Barreto, A., Dabney, W., Munos, R., Hunt, J.~J., Schaul, T., van Hasselt, H.~P., and Silver, D.
\newblock Successor features for transfer in reinforcement learning.
\newblock In \emph{Advances in Neural Information Processing Systems}, volume~30, 2017.
\newblock URL \url{https://proceedings.neurips.cc/paper_files/paper/2017/hash/350db081a661525235354dd3e19b8c05-Abstract.html}.

\bibitem[Barreto et~al.(2019)Barreto, Borsa, Hou, Comanici, Ayg{\"u}n, Hamel, Toyama, Hunt, Mourad, Silver, and Precup]{barreto2019keyboard}
Barreto, A., Borsa, D., Hou, S., Comanici, G., Ayg{\"u}n, E., Hamel, P., Toyama, D., Hunt, J., Mourad, S., Silver, D., and Precup, D.
\newblock The option keyboard: Combining skills in reinforcement learning.
\newblock In \emph{Advances in Neural Information Processing Systems}, volume~32, 2019.
\newblock URL \url{https://proceedings.neurips.cc/paper/2019/hash/251c5ffd6b62cc21c446c963c76cf214-Abstract.html}.

\bibitem[Bengio et~al.(2020)Bengio, Pineau, and Precup]{bengio2020interference}
Bengio, E., Pineau, J., and Precup, D.
\newblock Interference and generalization in temporal difference learning.
\newblock In \emph{Proceedings of the 37th International Conference on Machine Learning}, volume 119 of \emph{Proceedings of Machine Learning Research}, pp.\  767--777. PMLR, 2020.
\newblock URL \url{https://proceedings.mlr.press/v119/bengio20a.html}.

\bibitem[Bransford \& Schwartz(1999)Bransford and Schwartz]{bransford1999rethinking}
Bransford, J.~D. and Schwartz, D.~L.
\newblock Chapter 3: Rethinking transfer: A simple proposal with multiple implications.
\newblock \emph{Review of Research in Education}, 24\penalty0 (1):\penalty0 61--100, 1999.
\newblock \doi{10.3102/0091732X024001061}.

\bibitem[Braun et~al.(2009)Braun, Aertsen, Wolpert, and Mehring]{braun2009structural}
Braun, D.~A., Aertsen, A., Wolpert, D.~M., and Mehring, C.
\newblock Motor task variation induces structural learning.
\newblock \emph{Current Biology}, 19\penalty0 (4):\penalty0 352--357, 2009.
\newblock \doi{10.1016/j.cub.2009.01.036}.

\bibitem[Chevalier-Boisvert et~al.(2019)Chevalier-Boisvert, Bahdanau, Lahlou, Willems, Saharia, Nguyen, and Bengio]{chevalier2019babyai}
Chevalier-Boisvert, M., Bahdanau, D., Lahlou, S., Willems, L., Saharia, C., Nguyen, T.~H., and Bengio, Y.
\newblock {BabyAI}: A platform to study the sample efficiency of grounded language learning.
\newblock In \emph{International Conference on Learning Representations}, 2019.
\newblock URL \url{https://arxiv.org/abs/1810.08272}.

\bibitem[Chevalier-Boisvert et~al.(2023)Chevalier-Boisvert, Dai, Towers, Perez-Vicente, Willems, Lahlou, Pal, Castro, and Terry]{chevalier2023minigrid}
Chevalier-Boisvert, M., Dai, B., Towers, M., Perez-Vicente, R., Willems, L., Lahlou, S., Pal, S., Castro, P.~S., and Terry, J.
\newblock {Minigrid} {\&} {Miniworld}: Modular {\&} customizable reinforcement learning environments for goal-oriented tasks.
\newblock In \emph{Advances in Neural Information Processing Systems}, volume~36, pp.\  73383--73394, 2023.
\newblock URL \url{https://proceedings.neurips.cc/paper_files/paper/2023/hash/e8916198466e8ef218a2185a491b49fa-Abstract.html}.

\bibitem[Chollet(2019)]{chollet2019}
Chollet, F.
\newblock On the measure of intelligence.
\newblock \emph{arXiv preprint arXiv:1911.01547}, 2019.
\newblock URL \url{https://arxiv.org/abs/1911.01547}.

\bibitem[Chollet et~al.(2025)Chollet, Knoop, Kamradt, Landers, and Pinkard]{chollet2025arc}
Chollet, F., Knoop, M., Kamradt, G., Landers, B., and Pinkard, H.
\newblock {ARC-AGI-2}: A new challenge for frontier {AI} reasoning systems.
\newblock \emph{arXiv preprint arXiv:2505.11831}, 2025.
\newblock URL \url{https://arxiv.org/abs/2505.11831}.

\bibitem[Cranmer(2026)]{cranmer2026mnist}
Cranmer, M.
\newblock {[A 154-byte MNIST classifier including weights]}.
\newblock {X} post by \texttt{@MilesCranmer}, December 27, 2026.
\newblock URL \url{https://x.com/MilesCranmer/status/2137236204248764563}.

\bibitem[Cully et~al.(2015)Cully, Clune, Tarapore, and Mouret]{cully2015robots}
Cully, A., Clune, J., Tarapore, D., and Mouret, J.-B.
\newblock Robots that can adapt like animals.
\newblock \emph{Nature}, 521\penalty0 (7553):\penalty0 503--507, 2015.
\newblock \doi{10.1038/nature14422}.

\bibitem[Deleuze(1994)]{deleuze1994}
Deleuze, G.
\newblock \emph{Difference and Repetition}.
\newblock Columbia University Press, New York, 1994.
\newblock URL \url{https://cup.columbia.edu/book/difference-and-repetition/9780231081580/}.
\newblock Translated by Paul Patton. Originally published in French in 1968.

\bibitem[Elmaaroufi et~al.(2026)Elmaaroufi, Svegliato, Kalade, Schelle, Seshia, and Zaharia]{elmaaroufi2026rho}
Elmaaroufi, K., Svegliato, J., Kalade, S., Schelle, G., Seshia, S.~A., and Zaharia, M.
\newblock {RHO}: Your coding agent is secretly a roboticist.
\newblock \emph{arXiv preprint arXiv:2606.16458}, 2026.
\newblock URL \url{https://arxiv.org/abs/2606.16458}.

\bibitem[{Fairy-Stockfish contributors}(2026)]{fairy2026engine}
{Fairy-Stockfish contributors}.
\newblock {Fairy-Stockfish}.
\newblock Engine source, commit 372688b, 2026.
\newblock URL \url{https://github.com/fairy-stockfish/Fairy-Stockfish/tree/372688b552ff3c0597e695ca95b54e90579ecccd}.

\bibitem[Falkenauer(1996)]{falkenauer1996packing}
Falkenauer, E.
\newblock A hybrid grouping genetic algorithm for bin packing.
\newblock \emph{Journal of Heuristics}, 2:\penalty0 5--30, 1996.
\newblock \doi{10.1007/BF00226291}.
\newblock URL \url{https://link.springer.com/article/10.1007/BF00226291}.

\bibitem[Finn et~al.(2017)Finn, Abbeel, and Levine]{finn2017maml}
Finn, C., Abbeel, P., and Levine, S.
\newblock Model-agnostic meta-learning for fast adaptation of deep networks.
\newblock In \emph{Proceedings of the 34th International Conference on Machine Learning}, volume~70 of \emph{Proceedings of Machine Learning Research}, pp.\  1126--1135. PMLR, 2017.
\newblock URL \url{https://proceedings.mlr.press/v70/finn17a.html}.

\bibitem[Garnier et~al.(2026)Garnier, Viquerat, and Hachem]{garnier2026flow}
Garnier, P., Viquerat, J., and Hachem, E.
\newblock Heuristic learning for active flow control using coding agents.
\newblock \emph{arXiv preprint arXiv:2607.11565}, 2026.
\newblock URL \url{https://arxiv.org/abs/2607.11565}.

\bibitem[Golovin et~al.(2010)Golovin, Krause, and Ray]{golovin2010noisy}
Golovin, D., Krause, A., and Ray, D.
\newblock Near-optimal {Bayesian} active learning with noisy observations.
\newblock In \emph{Advances in Neural Information Processing Systems}, volume~23, 2010.
\newblock URL \url{https://proceedings.neurips.cc/paper_files/paper/2010/hash/1e6e0a04d20f50967c64dac2d639a577-Abstract.html}.

\bibitem[Guez et~al.(2018)Guez, Mirza, Gregor, Kabra, Racaniere, Weber, Raposo, Santoro, Orseau, Eccles, Wayne, Silver, Lillicrap, and Valdes]{guez2018levels}
Guez, A., Mirza, M., Gregor, K., Kabra, R., Racaniere, S., Weber, T., Raposo, D., Santoro, A., Orseau, L., Eccles, T., Wayne, G., Silver, D., Lillicrap, T., and Valdes, V.
\newblock An investigation of model-free planning: {Boxoban} levels.
\newblock DeepMind puzzle dataset, 2018.
\newblock URL \url{https://github.com/google-deepmind/boxoban-levels}.

\bibitem[Harlow(1949)]{harlow1949sets}
Harlow, H.~F.
\newblock The formation of learning sets.
\newblock \emph{Psychological Review}, 56\penalty0 (1):\penalty0 51--65, 1949.
\newblock \doi{10.1037/h0062474}.

\bibitem[{hellohazime}(2026)]{hellohazime2026shogicode}
{hellohazime}.
\newblock A 618-byte shogi position evaluator.
\newblock Source code and technical notes, version 56cbf55, 2026.
\newblock URL \url{https://github.com/01554/overflow618byte_shougi_ev/tree/56cbf55278c87685d663953535facd83d054e9cb}.

\bibitem[Hong et~al.(2020)Hong, Kveton, Zaheer, Chow, Ahmed, and Boutilier]{hong2020latent}
Hong, J., Kveton, B., Zaheer, M., Chow, Y., Ahmed, A., and Boutilier, C.
\newblock Latent bandits revisited.
\newblock In \emph{Advances in Neural Information Processing Systems}, volume~33, pp.\  13423--13433, 2020.
\newblock URL \url{https://proceedings.neurips.cc/paper/2020/hash/9b7c8d13e4b2f08895fb7bcead930b46-Abstract.html}.

\bibitem[Hu et~al.(2026)Hu, Martin-Martin, Stone, Duan, Jiang, and Shi]{hu2026simex}
Hu, J., Martin-Martin, R., Stone, P., Duan, R., Jiang, Z., and Shi, G.
\newblock {SimEX}: Simulation-integrated robotics {AutoResearch}.
\newblock \emph{arXiv preprint arXiv:2609.38982}, 2026.
\newblock URL \url{https://arxiv.org/abs/2609.38982}.

\bibitem[Jacot et~al.(2018)Jacot, Gabriel, and Hongler]{jacot2018ntk}
Jacot, A., Gabriel, F., and Hongler, C.
\newblock Neural tangent kernel: Convergence and generalization in neural networks.
\newblock In \emph{Advances in Neural Information Processing Systems}, volume~31, 2018.
\newblock URL \url{https://proceedings.neurips.cc/paper/2018/hash/5a4be1fa34e62bb8a6ec6b91d2462f5a-Abstract.html}.

\bibitem[Javdani et~al.(2014)Javdani, Chen, Karbasi, Krause, Bagnell, and Srinivasa]{javdani2014decision}
Javdani, S., Chen, Y., Karbasi, A., Krause, A., Bagnell, J.~A., and Srinivasa, S.
\newblock Near optimal {Bayesian} active learning for decision making.
\newblock In \emph{AISTATS}, volume~33 of \emph{Proceedings of Machine Learning Research}, pp.\  430--438, 2014.
\newblock URL \url{https://proceedings.mlr.press/v33/javdani14.html}.

\bibitem[Kemp et~al.(2007)Kemp, Perfors, and Tenenbaum]{kemp2007over}
Kemp, C., Perfors, A., and Tenenbaum, J.~B.
\newblock Learning overhypotheses with hierarchical {Bayesian} models.
\newblock \emph{Developmental Science}, 10\penalty0 (3):\penalty0 307--321, 2007.
\newblock \doi{10.1111/j.1467-7687.2007.00585.x}.

\bibitem[Kemp et~al.(2010)Kemp, Goodman, and Tenenbaum]{kemp2010causal}
Kemp, C., Goodman, N.~D., and Tenenbaum, J.~B.
\newblock Learning to learn causal models.
\newblock \emph{Cognitive Science}, 34\penalty0 (7):\penalty0 1185--1243, 2010.
\newblock \doi{10.1111/j.1551-6709.2010.01128.x}.

\bibitem[Kim et~al.(2017)Kim, Kaelbling, and Lozano-P{\'e}rez]{kim2017scorespace}
Kim, B., Kaelbling, L.~P., and Lozano-P{\'e}rez, T.
\newblock Learning to guide task and motion planning using score-space representation.
\newblock In \emph{2017 IEEE International Conference on Robotics and Automation (ICRA)}, pp.\  2810--2817. IEEE, 2017.
\newblock \doi{10.1109/ICRA.2017.7989327}.

\bibitem[Kim(2026)]{kim2026drift}
Kim, J.
\newblock {[Specification drift when a system revises its code and tests together]}.
\newblock {X} reply by \texttt{@junkim\_100}, December 27, 2026.
\newblock URL \url{https://x.com/junkim_100/status/2137332092912730530}.

\bibitem[Klenske \& Hennig(2016)Klenske and Hennig]{klenske2016dual}
Klenske, E.~D. and Hennig, P.
\newblock Dual control for approximate {Bayesian} reinforcement learning.
\newblock \emph{Journal of Machine Learning Research}, 17\penalty0 (127):\penalty0 1--30, 2016.
\newblock URL \url{https://www.jmlr.org/papers/v17/15-162.html}.

\bibitem[Laird et~al.(1986)Laird, Rosenbloom, and Newell]{laird1986soar}
Laird, J.~E., Rosenbloom, P.~S., and Newell, A.
\newblock Chunking in {Soar}: The anatomy of a general learning mechanism.
\newblock \emph{Machine Learning}, 1:\penalty0 11--46, 1986.
\newblock URL \url{https://link.springer.com/content/pdf/10.1023/A%3A1022639103969.pdf}.

\bibitem[Laroche et~al.(2019)Laroche, Trichelair, and Combes]{laroche2019baseline}
Laroche, R., Trichelair, P., and Combes, R. T.~D.
\newblock Safe policy improvement with baseline bootstrapping.
\newblock In \emph{Proceedings of the 36th International Conference on Machine Learning}, volume~97 of \emph{Proceedings of Machine Learning Research}, pp.\  3652--3661, 2019.
\newblock URL \url{https://proceedings.mlr.press/v97/laroche19a.html}.

\bibitem[{LearnSysLab}(2026)]{lsydrone}
{LearnSysLab}.
\newblock {LSY} drone racing, 2026.
\newblock URL \url{https://github.com/learnsyslab/lsy_drone_racing/tree/b68b703351f7c964197a1bf8e2d871dc7079674e}.
\newblock Software snapshot used in December 2026, revision b68b703.

\bibitem[Lee et~al.(2026)Lee, Nair, Zhang, Lee, Khattab, and Finn]{lee2026harness}
Lee, Y., Nair, R., Zhang, Q., Lee, K., Khattab, O., and Finn, C.
\newblock {Meta-Harness}: End-to-end optimization of model harnesses.
\newblock \emph{arXiv preprint arXiv:2603.28052}, 2026.
\newblock URL \url{https://arxiv.org/abs/2603.28052}.

\bibitem[Lin et~al.(2026)Lin, Ament, Tiao, Eriksson, Balandat, and Bakshy]{lin2026empirical}
Lin, J.~A., Ament, S., Tiao, L.~C., Eriksson, D., Balandat, M., and Bakshy, E.
\newblock Empirical {Gaussian} processes.
\newblock In \emph{Proceedings of the 43rd International Conference on Machine Learning}, volume 306 of \emph{Proceedings of Machine Learning Research}, pp.\  74089--74106. PMLR, 2026.
\newblock URL \url{https://proceedings.mlr.press/v306/lin26b.html}.

\bibitem[Liu et~al.(2024)Liu, Tong, Yuan, Lin, Luo, Wang, Lu, and Zhang]{liu2024eoh}
Liu, F., Tong, X., Yuan, M., Lin, X., Luo, F., Wang, Z., Lu, Z., and Zhang, Q.
\newblock Evolution of heuristics: Towards efficient automatic algorithm design using large language model.
\newblock In \emph{ICML}, volume 235 of \emph{Proceedings of Machine Learning Research}, pp.\  32201--32223, 2024.
\newblock URL \url{https://proceedings.mlr.press/v235/liu24bs.html}.

\bibitem[Liu et~al.(2023)Liu, Wang, Tao, Javed, White, and White]{liu2023interference}
Liu, V., Wang, H., Tao, R.~Y., Javed, K., White, A., and White, M.
\newblock Measuring and mitigating interference in reinforcement learning.
\newblock In \emph{Proceedings of the 2nd Conference on Lifelong Learning Agents}, volume 232 of \emph{Proceedings of Machine Learning Research}, pp.\  781--795. PMLR, 2023.
\newblock URL \url{https://proceedings.mlr.press/v232/liu23a.html}.

\bibitem[Lyle et~al.(2022)Lyle, Rowland, Dabney, Kwiatkowska, and Gal]{lyle2022dynamics}
Lyle, C., Rowland, M., Dabney, W., Kwiatkowska, M., and Gal, Y.
\newblock Learning dynamics and generalization in deep reinforcement learning.
\newblock In \emph{Proceedings of the 39th International Conference on Machine Learning}, volume 162, pp.\  14560--14581. PMLR, 2022.
\newblock URL \url{https://proceedings.mlr.press/v162/lyle22a.html}.

\bibitem[{Moving AI Lab}(2021)]{movingai2021}
{Moving AI Lab}.
\newblock Multi-agent path-finding ({MAPF}) benchmarks, 2021.
\newblock URL \url{https://www.movingai.com/benchmarks/mapf/index.html}.

\bibitem[Murali et~al.(2021)Murali, Gentner, and Kaboli]{murali2021touch}
Murali, P.~K., Gentner, M., and Kaboli, M.
\newblock Active visuo-tactile point cloud registration for accurate pose estimation of objects in an unknown workspace.
\newblock In \emph{IEEE/RSJ International Conference on Intelligent Robots and Systems}, pp.\  2838--2844, 2021.
\newblock \doi{10.1109/IROS51168.2021.9636877}.
\newblock URL \url{https://arxiv.org/abs/2108.04015}.

\bibitem[Oh et~al.(2020)Oh, Hessel, Czarnecki, Xu, van Hasselt, Singh, and Silver]{oh2020discovering}
Oh, J., Hessel, M., Czarnecki, W.~M., Xu, Z., van Hasselt, H., Singh, S., and Silver, D.
\newblock Discovering reinforcement learning algorithms.
\newblock In \emph{Advances in Neural Information Processing Systems}, volume~33, pp.\  1060--1070, 2020.
\newblock URL \url{https://proceedings.neurips.cc/paper_files/paper/2020/hash/0b96d81f0494fde5428c7aea243c9157-Abstract.html}.

\bibitem[Owen et~al.(1991)Owen, Roberts, Polkey, Sahakian, and Robbins]{owen1991shifting}
Owen, A.~M., Roberts, A.~C., Polkey, C.~E., Sahakian, B.~J., and Robbins, T.~W.
\newblock Extra-dimensional versus intra-dimensional set shifting performance following frontal lobe excisions, temporal lobe excisions or amygdalo-hippocampectomy in man.
\newblock \emph{Neuropsychologia}, 29\penalty0 (10):\penalty0 993--1006, 1991.
\newblock \doi{10.1016/0028-3932(91)90063-E}.

\bibitem[Plappert et~al.(2018)Plappert, Andrychowicz, Ray, McGrew, Baker, Powell, Schneider, Tobin, Chociej, Welinder, Kumar, and Zaremba]{fetch}
Plappert, M., Andrychowicz, M., Ray, A., McGrew, B., Baker, B., Powell, G., Schneider, J., Tobin, J., Chociej, M., Welinder, P., Kumar, V., and Zaremba, W.
\newblock Multi-goal reinforcement learning: Challenging robotics environments and request for research.
\newblock \emph{arXiv preprint arXiv:1802.09464}, 2018.
\newblock URL \url{https://arxiv.org/abs/1802.09464}.

\bibitem[Rakelly et~al.(2019)Rakelly, Zhou, Finn, Levine, and Quillen]{rakelly2019pearl}
Rakelly, K., Zhou, A., Finn, C., Levine, S., and Quillen, D.
\newblock Efficient off-policy meta-reinforcement learning via probabilistic context variables.
\newblock In \emph{Proceedings of the 36th International Conference on Machine Learning}, volume~97 of \emph{Proceedings of Machine Learning Research}, pp.\  5331--5340. PMLR, 2019.
\newblock URL \url{https://proceedings.mlr.press/v97/rakelly19a.html}.

\bibitem[Real et~al.(2020)Real, Liang, So, and Le]{real2020automl}
Real, E., Liang, C., So, D.~R., and Le, Q.~V.
\newblock {AutoML-Zero}: Evolving machine learning algorithms from scratch.
\newblock In \emph{Proceedings of the 37th International Conference on Machine Learning}, volume 119 of \emph{Proceedings of Machine Learning Research}, pp.\  8007--8019. PMLR, 2020.
\newblock URL \url{https://proceedings.mlr.press/v119/real20a.html}.

\bibitem[Ren et~al.(2026)Ren, Yu, Tan, Zhang, Yang, and Sun]{scalpel}
Ren, Y., Yu, Z., Tan, J., Zhang, Y., Yang, J., and Sun, L.
\newblock {SCALPEL}: a {SCoped} action-level patching and evaluation loop for robot code policies.
\newblock \emph{arXiv preprint arXiv:2612.23648}, 2026.
\newblock URL \url{https://arxiv.org/abs/2612.23648}.

\bibitem[Romera-Paredes et~al.(2024)Romera-Paredes, Barekatain, Novikov, Balog, Kumar, Dupont, Ruiz, Ellenberg, Wang, Fawzi, Kohli, and Fawzi]{romera2024funsearch}
Romera-Paredes, B., Barekatain, M., Novikov, A., Balog, M., Kumar, M.~P., Dupont, E., Ruiz, F. J.~R., Ellenberg, J.~S., Wang, P., Fawzi, O., Kohli, P., and Fawzi, A.
\newblock Mathematical discoveries from program search with large language models.
\newblock \emph{Nature}, 625\penalty0 (7995):\penalty0 468--475, 2024.
\newblock \doi{10.1038/s41586-023-06924-6}.

\bibitem[Ryzhov et~al.(2012)Ryzhov, Powell, and Frazier]{ryzhov2012kg}
Ryzhov, I.~O., Powell, W.~B., and Frazier, P.~I.
\newblock The knowledge gradient algorithm for a general class of online learning problems.
\newblock \emph{Operations Research}, 60\penalty0 (1):\penalty0 180--195, 2012.
\newblock \doi{10.1287/opre.1110.0999}.

\bibitem[Schwartz \& Martin(2004)Schwartz and Martin]{schwartz2004inventing}
Schwartz, D.~L. and Martin, T.
\newblock Inventing to prepare for future learning: The hidden efficiency of encouraging original student production in statistics instruction.
\newblock \emph{Cognition and Instruction}, 22\penalty0 (2):\penalty0 129--184, 2004.
\newblock \doi{10.1207/s1532690xci2202_1}.

\bibitem[Scott \& Frank(2024)Scott and Frank]{scott2024beyond}
Scott, D.~N. and Frank, M.~J.
\newblock Beyond gradients: Factorized, geometric control of interference and generalization.
\newblock {eLife} Reviewed Preprint 103701, version 1, 2024.
\newblock URL \url{https://elifesciences.org/reviewed-preprints/103701v1}.

\bibitem[{sharp richard}(2026)]{sharp2026arm}
{sharp richard}.
\newblock {[Moving a thin bar between slots with an SO-101 arm]}.
\newblock {X} thread with video by \texttt{@sharpricha65871}, December 29, 2026.
\newblock URL \url{https://x.com/sharpricha65871/status/2137955092813005272}.
\newblock \href{https://x.com/sharpricha65871/status/2137955909754331355}{Task and hardware details in the follow-up}.

\bibitem[Stern et~al.(2019)Stern, Sturtevant, Felner, Koenig, Ma, Walker, Li, Atzmon, Cohen, Kumar, Boyarski, and Bart{\'a}k]{stern2019mapf}
Stern, R., Sturtevant, N.~R., Felner, A., Koenig, S., Ma, H., Walker, T.~T., Li, J., Atzmon, D., Cohen, L., Kumar, T. K.~S., Boyarski, E., and Bart{\'a}k, R.
\newblock Multi-agent pathfinding: Definitions, variants, and benchmarks.
\newblock In \emph{Proceedings of the Twelfth International Symposium on Combinatorial Search}, pp.\  151--158, 2019.
\newblock \doi{10.1609/socs.v10i1.18510}.

\bibitem[Tassa et~al.(2020)Tassa, Tunyasuvunakool, Muldal, Doron, Trochim, Liu, Bohez, Merel, Erez, Lillicrap, and Heess]{tassa2020control}
Tassa, Y., Tunyasuvunakool, S., Muldal, A., Doron, Y., Trochim, P., Liu, S., Bohez, S., Merel, J., Erez, T., Lillicrap, T., and Heess, N.
\newblock {dm\_control}: Software and tasks for continuous control.
\newblock \emph{arXiv preprint arXiv:2006.12983}, 2020.
\newblock URL \url{https://arxiv.org/abs/2006.12983}.

\bibitem[Tian(2026)]{tian2026bench}
Tian, Y.
\newblock {Heuristic Bench}: Evaluating {LLM} agents by authoring executable policies.
\newblock Working paper, 2026.
\newblock URL \url{https://alantian.net/pub/tian2026heuristics/paper.pdf}.

\bibitem[Todorov et~al.(2012)Todorov, Erez, and Tassa]{mujoco}
Todorov, E., Erez, T., and Tassa, Y.
\newblock {MuJoCo}: A physics engine for model-based control.
\newblock In \emph{IROS}, pp.\  5026--5033, 2012.
\newblock \doi{10.1109/IROS.2012.6386109}.

\bibitem[{Unitree Robotics}(2026)]{unitree2026dex5s}
{Unitree Robotics}.
\newblock {Unitree Dex5s Pen Spin}.
\newblock Simulation, trained policy and robot deployment software, commit \texttt{c94e1e8}, 28 December 2026.
\newblock URL \url{https://github.com/unitreerobotics/unitree_dex5s_pen_spin/tree/c94e1e8496f743f469d14475475166b14923747c}.

\bibitem[Vaughan(1988)]{vaughan1988sets}
Vaughan, Jr., W.
\newblock Formation of equivalence sets in pigeons.
\newblock \emph{Journal of Experimental Psychology: Animal Behavior Processes}, 14\penalty0 (1):\penalty0 36--42, 1988.
\newblock \doi{10.1037/0097-7403.14.1.36}.

\bibitem[Vinyals et~al.(2016)Vinyals, Blundell, Lillicrap, Kavukcuoglu, and Wierstra]{vinyals2016matching}
Vinyals, O., Blundell, C., Lillicrap, T., Kavukcuoglu, K., and Wierstra, D.
\newblock Matching networks for one shot learning.
\newblock In \emph{Advances in Neural Information Processing Systems}, volume~29, 2016.
\newblock URL \url{https://proceedings.neurips.cc/paper/2016/hash/90e1357833654983612fb05e3ec9148c-Abstract.html}.

\bibitem[Wang et~al.(2024)Wang, Xie, Jiang, Mandlekar, Xiao, Zhu, Fan, and Anandkumar]{wang2024voyager}
Wang, G., Xie, Y., Jiang, Y., Mandlekar, A., Xiao, C., Zhu, Y., Fan, L., and Anandkumar, A.
\newblock {Voyager}: An open-ended embodied agent with large language models.
\newblock \emph{Transactions on Machine Learning Research}, 2024.
\newblock URL \url{https://openreview.net/forum?id=ehfRiF0R3a}.

\bibitem[Wang et~al.(2017)Wang, Wang, and Powell]{wang2017binarykg}
Wang, Y., Wang, C., and Powell, W.
\newblock Optimal learning for sequential decision making for expensive cost functions with stochastic binary feedbacks.
\newblock \emph{arXiv preprint arXiv:1709.05216}, 2017.
\newblock URL \url{https://arxiv.org/abs/1709.05216}.

\bibitem[Wang(2026)]{wang2026pen}
Wang, Y.-J.
\newblock {[Pen spinning under pushes and changes in friction and mass]}.
\newblock {X} post with video by \texttt{@wangyenjen}, December 29, 2026.
\newblock URL \url{https://x.com/wangyenjen/status/2137843913046343695}.
\newblock Simulation results at 0:40 and 0:50.

\bibitem[Wang et~al.(2026{\natexlab{a}})Wang, Jiang, Deng, Xue, Ye, Duan, Haghtalab, Sastry, Abbeel, and Qi]{wang2026rpg}
Wang, Y.-J., Jiang, H., Deng, S., Xue, H., Ye, W., Duan, R., Haghtalab, N., Sastry, S.~S., Abbeel, P., and Qi, H.
\newblock Reconstruct, practice, go real: Guided self-improvement for embodied agents.
\newblock \emph{arXiv preprint arXiv:2610.02204}, 2026{\natexlab{a}}.
\newblock URL \url{https://arxiv.org/abs/2610.02204}.

\bibitem[Wang et~al.(2018)Wang, Kim, and Kaelbling]{wang2018metabo}
Wang, Z., Kim, B., and Kaelbling, L.~P.
\newblock Regret bounds for meta {Bayesian} optimization with an unknown {Gaussian} process prior.
\newblock In \emph{Advances in Neural Information Processing Systems}, volume~31. Curran Associates, Inc., 2018.
\newblock URL \url{https://proceedings.neurips.cc/paper/2018/hash/41f860e3b7f548abc1f8b812059137bf-Abstract.html}.

\bibitem[Wang et~al.(2026{\natexlab{b}})Wang, Song, Zhan, Du, Chen, Li, Yin, Wu, Shen, Zhu, Li, Chen, Wong, Li, Cheng, and Yang]{wang2026evogym}
Wang, Z., Song, H., Zhan, R., Du, J., Chen, J., Li, T., Yin, Q., Wu, Y., Shen, Z., Zhu, T., Li, Y., Chen, G., Wong, D.~F., Li, Y., Cheng, Y., and Yang, Y.
\newblock {EvoPolicyGym}: Evaluating autonomous policy evolution in interactive environments.
\newblock \emph{arXiv preprint arXiv:2607.02440}, 2026{\natexlab{b}}.
\newblock URL \url{https://arxiv.org/abs/2607.02440}.

\bibitem[Weng(2026{\natexlab{a}})]{weng2026pen}
Weng, J.
\newblock Catch a pen and spin it for a minute.
\newblock Policy, simulation scenes and evaluator in {Beating Neural Nets with Code}, commit \texttt{e474aa9}, December 2026{\natexlab{a}}.
\newblock URL \url{https://github.com/Trinkle23897/beating-neural-nets/tree/e474aa969ba603e232554e2f2ac97b1f5824fb5d/unitree}.

\bibitem[Weng(2026{\natexlab{b}})]{wengdec}
Weng, J.
\newblock Beating neural nets with code.
\newblock Blog post, December 2026{\natexlab{b}}.
\newblock URL \url{https://trinkle23897.github.io/beating-neural-nets/}.

\bibitem[Weng(2026{\natexlab{c}})]{wengmay}
Weng, J.
\newblock Learning beyond gradients.
\newblock Blog post, May 2026{\natexlab{c}}.
\newblock URL \url{https://trinkle23897.github.io/learning-beyond-gradients/}.

\bibitem[Weng(2026{\natexlab{d}})]{wengonline}
Weng, J.
\newblock {[Fast online learning and generalization]}.
\newblock {X} reply by \texttt{@Trinkle23897}, December 29, 2026{\natexlab{d}}.
\newblock URL \url{https://x.com/Trinkle23897/status/2137830188813873653}.

\bibitem[Yan et~al.(2021)Yan, Xiong, Kundu, Yang, Deng, Wang, Xia, and Soatto]{yan2021regression}
Yan, S., Xiong, Y., Kundu, K., Yang, S., Deng, S., Wang, M., Xia, W., and Soatto, S.
\newblock Positive-congruent training: Towards regression-free model updates.
\newblock In \emph{Proceedings of the IEEE/CVF Conference on Computer Vision and Pattern Recognition}, pp.\  14294--14303, 2021.
\newblock \doi{10.1109/CVPR46437.2021.01407}.

\bibitem[YaneuraOu(2025)]{yaneura2025balanced}
YaneuraOu.
\newblock {Balanced Shogi Positions 2025}.
\newblock Data release, 24 and 32 plies, 2025.
\newblock URL \url{https://github.com/yaneurao/YaneuraOu/releases/tag/BalancedPositions2025}.

\bibitem[Yang et~al.(2026)Yang, Liu, Wang, Zhao, Li, Zheng, Yang, Yang, Gong, Gao, Zhang, Zhong, Liu, Li, Li, Yan, Zhang, Luo, Wang, Zheng, Zhao, Wang, Gao, Xu, Xie, Han, and Wang]{yang2026aaarena}
Yang, K., Liu, Q., Wang, K., Zhao, Y., Li, J., Zheng, S., Yang, R., Yang, B., Gong, H., Gao, X., Zhang, L., Zhong, K., Liu, Z., Li, S., Li, C., Yan, Y., Zhang, W., Luo, T., Wang, S., Zheng, Y., Zhao, S., Wang, S., Gao, H.-a., Xu, J., Xie, X., Han, W., and Wang, H.
\newblock Can {AI} agents learn their way to the top? {Evaluating} heuristic learning in a long-running game agent competition.
\newblock \emph{arXiv preprint arXiv:2610.12341}, 2026.
\newblock URL \url{https://arxiv.org/abs/2610.12341}.

\bibitem[Ye et~al.(2024)Ye, Wang, Cao, Berto, Hua, Kim, Park, and Song]{ye2024reevo}
Ye, H., Wang, J., Cao, Z., Berto, F., Hua, C., Kim, H., Park, J., and Song, G.
\newblock {ReEvo}: Large language models as hyper-heuristics with reflective evolution.
\newblock In \emph{Advances in Neural Information Processing Systems}, volume~37, pp.\  43571--43608, 2024.
\newblock \doi{10.52202/079017-1381}.
\newblock URL \url{https://proceedings.neurips.cc/paper_files/paper/2024/hash/4ced59d480e07d290b6f29fc8798f195-Abstract.html}.

\bibitem[Yu et~al.(2026)Yu, Xia, Pan, Tang, Liu, Yu, Jiang, Chen, Xue, and Yu]{yu2026sim}
Yu, X., Xia, F., Pan, J., Tang, Y., Liu, C., Yu, A., Jiang, S., Chen, Y., Xue, L., and Yu, T.
\newblock Self-improvement memory enables continual recursive self-improvement.
\newblock \emph{arXiv preprint arXiv:2611.18856}, 2026.
\newblock URL \url{https://arxiv.org/html/2611.18856v2}.

\bibitem[Zintgraf et~al.(2020)Zintgraf, Shiarlis, Igl, Schulze, Gal, Hofmann, and Whiteson]{zintgraf2020varibad}
Zintgraf, L., Shiarlis, K., Igl, M., Schulze, S., Gal, Y., Hofmann, K., and Whiteson, S.
\newblock {VariBAD}: A very good method for {Bayes}-adaptive deep {RL} via meta-learning.
\newblock In \emph{International Conference on Learning Representations}, 2020.
\newblock URL \url{https://openreview.net/forum?id=Hkl9JlBYvr}.

\end{thebibliography}
\appendix

\section{How a program uses a cue}

In the cache task of Section~\ref{sec:cue}, a program chooses between two policies for keeping pages. Its goal is to minimize misses on a batch of 128 requests. Four binary flags describe each batch. We can tell the program which flag once predicted the better policy while leaving it to discover which value now favors which policy. How much is that hint worth to a program whose code is already written?

In each of two rounds, separate GPT-6 sessions produced two new programs. We varied the cue \emph{within} each program, running it with historical totals alone and again with the flag named. In each of four trials the program saw both policies scored on the same batch. We measured misses on the other 12 inputs, averaging over 32 relabelings per stream and weighting the old and reversed directions equally. Naming the flag saved 1.03 misses per batch in the first round (24 streams) and 1.96 in the second (96 streams). When a different flag became relevant in the second round, the cue cost 0.92 misses. The distinction between reversing a choice and shifting attention to a different dimension is familiar from set shifting \citep{owen1991shifting}.

\paragraph{What the receiver contributes.}
The flag helps most when several explanations fit. In 64 additional streams we made two flags agree on all four trials. On seven held-out contexts where they disagreed, naming the useful flag saved 8.00 misses. Separating the flags on just one trial cut this advantage to 2.02. Naming the wrong one cost 12.60. The coding agent also mattered. Programs generated by a local Qwen3-4B model stored the four outcomes by exact input. The cue saved nothing on new inputs. A hand-written vote using the flag reached 62.77 misses in the second main round, compared with 66.22 for the cued programs.

\paragraph{Which comparisons vary the author?}
The six programs in Section~\ref{sec:cue} were written in separate coding contexts. In the first experiment the cue was available while writing the program. The unit of variation for a claim about authors would be the program. Running a program on 96 streams measures its behavior more precisely but still leaves only three programs per condition. The subsequent studies give the same executable different inputs. Their paired estimates describe these executables on fresh streams.

\paragraph{Replaying the failed transfer.}
We used greedy decoding with a 768-token limit for the four-bit quantized Qwen3-4B-Instruct-2507 model. Inspection of its lookup code suggested a specific failure mode. Even if two inputs differed in a single irrelevant bit, their records never met. We therefore set the three other flags to zero both when storing a result and when looking one up. Two inputs with the same value of the named flag now retrieve the same records. We kept the order of records, both counts, the averaging code and its tie rule. The new streams were drawn after this choice. All 32 relabelings of a stream remained together in resampling.

\paragraph{Can the author implement each step?}
After inspecting this program, we asked the same model to write isolated functions. Its comparison of miss counts was correct on all $129^2$ integer pairs. Its implementation of a supplied decision rule passed all 4,096 checks. Asked to write a learner, it counted total wins, ignoring which input produced them. Giving a column index directly led to the same function. These are post hoc checks of individual outputs. They distinguish executing a rule from composing an update that uses it.

\section{What changes when records move?}\label{app:cross}

A record contains the request sequence and the miss counts for two policies. On a miss, A always keeps the fetched page. B keeps it only if it appeared in the preceding 32 requests. To give two copies of the program different histories, we exchanged complete records between sites for selected inputs. This preserved every score at each input while changing which inputs tended to favor the same policy at a site.

\paragraph{Request generator.}
Each batch resets a least-recently-used cache. Pages 15 through 0 start in order from oldest to newest, with initial last access time $-1-j$ for page $j$. Hits refresh recency. On admission, the oldest page leaves. Both policies update last access times even when admission is denied. The cost is the number of misses over 128 requests, with a fresh cache for each policy.

Each of four chunks contains 32 requests. For chunk $b=0,\ldots,3$, draw $n$ uniformly from $\{11,12,13\}$. Request $32-2n$ consecutive pages starting at $100+32b$ just once. Follow these with two shuffled passes over $n$ consecutive pages. They start at page 0 for a persistent batch and at $16(b+1)$ for a changing batch. Rejecting one-time scans protects a resident working set. When each chunk brings new pages, rejecting the first pass forces misses on the second.

\begin{figure*}[t]
\centering
\includegraphics[width=\linewidth]{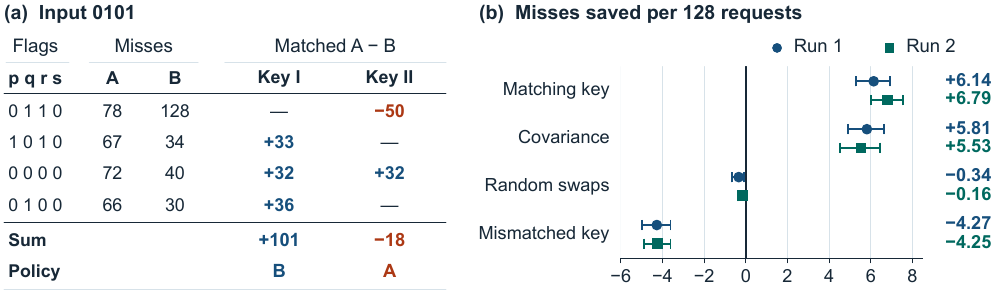}
\caption{The lookup program stays fixed. (a) In run 1, block 1 (zero based), the two archives selected the parity of $p,r$ and of $q,r,s$, respectively. Input 0101 belongs to group 0 under both keys. Each column sums A minus B misses only for trials in that group. Positive sums favor B. The full key has no match and defaults to A. On 16 fresh batches of input 0101, A averaged 62.25 misses and B averaged 30.88. (b) Each run averages both site types within each of 128 blocks. Four paired trials precede evaluation on 12 other inputs with 16 fresh batches each. Points give savings over the full key, with paired 95\% bootstrap intervals over blocks. Covariance uses the matching archive. Random swaps reassign records between paired old sites before key selection.}
\label{fig:keyplot}
\end{figure*}

\paragraph{Paired generation.}
Each run uses 128 independent blocks (seed families 433612 and 904522). Each mask specifies a nonempty subset of the four input flags. We draw two distinct masks uniformly without replacement per block, one for each history. We read input bits from least to most significant. A mask $m$ assigns sign $+1$ when an odd number of selected bits are on, and $-1$ otherwise. The product of the signs for two different masks is the sign of a nonconstant parity function up to a global sign. It takes each value eight times. If the two masks agree at the trial input, their forecasts differ on exactly the eight inputs where their signs differ. If they disagree there, their forecasts differ on the complementary eight.

Within a block, both site types share a direction, a random order of inputs, uniform draws for persistence and request seeds. The site type sets the threshold applied to each uniform draw. Feedback and evaluation use disjoint seeds. We compare learners within a block before resampling blocks. The one-trial analysis, four-trial replay and learning curves reuse these blocks. Tables~\ref{tab:cross} and~\ref{tab:key} give the absolute costs underlying the contrasts.

\begin{table}[t]
\centering
\caption{Misses per 128 requests after one paired trial, evaluated on the 15 untried inputs. Each column uses 128 independently generated histories and new sites. Within a column all learners receive the same trial.}
\label{tab:cross}
\small
\begin{tabular*}{\linewidth}{@{\extracolsep{\fill}}lrrrr@{}}
\toprule
&\multicolumn{2}{c}{Site follows I}&\multicolumn{2}{c}{Site follows II}\\
\cmidrule(lr){2-3}\cmidrule(l){4-5}
History & Run 1 & Run 2 & Run 1 & Run 2\\
\midrule
I & \textbf{65.73} & \textbf{68.30} & 76.41 & 76.63\\
II & 76.73 & 76.48 & \textbf{66.67} & \textbf{67.20}\\
Random swaps & 75.78 & 76.35 & 75.91 & 76.44\\
Uniform prior & 72.09 & 72.04 & 72.02 & 72.05\\
\bottomrule
\end{tabular*}
\end{table}

The program must infer two things. A partition $g$ assigns each input $i$ a group sign $g_i\in\{-1,+1\}$. A direction $z_s$ at site $s$ determines which group tends to favor B. When $z_s g_i=+1$, the batch is persistent with probability 0.85. Otherwise that probability is 0.15. We record a win for B as $+1$ and a win for A as $-1$.

\paragraph{Fitting a partition and inferring its direction.}
Write $a=\tfrac12\log(0.85/0.15)$ and let $y_{si}$ be the winner sign for site $s$ and input $i$. A direction $z_s$ gives each outcome a likelihood proportional to $\exp(a z_s g_i y_{si})$. Averaging over the two directions gives the criterion
\[
 \widehat g=\arg\max_g\ \sum_s\log\cosh\!\left(a\sum_i g_i y_{si}\right).
\]
Complementary rows have identical summands. For each candidate, doubling every summand preserves its rank. At a new site, with prior $w(g)$ and observed inputs $S$, we compute
\[
 p(g,z\mid y_S)\propto w(g)\exp\!\left(a z\sum_{i\in S}g_i y_i\right).
\]
We predict persistence at $j$ with probability $0.5+0.35\,\mathbb{E}[zg_j\mid y_S]$. The fixed learner puts all weight on $\widehat g$. The uniform learner gives each mask $1/15$. The revisable learner puts $0.75$ on $\widehat g$ and $0.25/14$ on each alternative.

\paragraph{Selecting a key by its use.}
A lookup key decides which inputs share a record. We score each key by hiding all but four inputs at an old site and charging the program for its decisions on the rest. For each key $k$, old site $s$ and set $S$ of four inputs, let $a_{k,s,S}(j)$ be the action returned by the original lookup code given only records in $S$. With miss counts $c_{sja}$, we minimize
\[
 \sum_s\sum_{S:\,|S|=4}\ \sum_{j\notin S}c_{sj\,a_{k,s,S}(j)} .
\]
Ties favor the full key, then the lowest mask. The same $1{,}820$ splits are used for every candidate at each site. The procedure sees the old scores of both actions. The receiving program sees only the four new pairs with their transformed inputs. Figure~\ref{fig:keyplot}a shows why even a query with the same encoded value in two programs can retrieve different records.

\begin{table}[ht]
\caption{Misses per 128 requests on the twelve untried inputs after four paired trials. Each run averages 128 blocks. Only the last row replaces the lookup program.}
\label{tab:key}
\centering\small
\begin{tabular}{@{}lrr@{}}
\toprule
Key or predictor & Run 1 & Run 2 \\
\midrule
Full input & 71.99 & 72.04 \\
Key from matching history & \textbf{65.86} & \textbf{65.25} \\
Key from exchanged history & 76.27 & 76.28 \\
Key from random swaps & 72.33 & 72.19 \\
Covariance, matching history & 66.18 & 66.51 \\
\bottomrule
\end{tabular}
\end{table}

\paragraph{Continuous prediction.}
A second predictor uses the strength of the association between each pair of inputs. When the policies differ more than usual on an observed input, it estimates how far to adjust the expected difference on each untested one. Let $d_i$ denote A minus B misses on input $i$. Estimate the mean $m$ and sample covariance $C$ of these vectors across old sites. Set $K=0.75C+0.25\,\mathrm{diag}(C)$, where the second term retains only diagonal entries. On an untested input $j$ the rule chooses B for positive predictions
\[
 \widehat d_j=m_j+K_{jS}(K_{SS}+10^{-6}I)^{-1}(d_S-m_S).
\]
With the matching archive the lookup program saved a further 0.33 $[-0.50,1.16]$ and 1.26 $[0.40,2.14]$ misses relative to this predictor. The exact key comparison uses the same code on both sides. The covariance comparison changes the learner as well as its representation.

\section{Grouping inputs without a list of keys}
\label{app:groups}

Can the program discover which inputs to pool when every candidate key in the preceding experiment gives the wrong groups? We let it compare the gains from choosing B over A across sites. Inputs with similar gains at the same sites are candidates to share a lookup entry.

We generated 128 independent blocks with eight inputs per group, excluding any split representable by a parity mask. In each block the old archive again consisted of eight pairs with complementary winners. Input $i$ becomes a vector $v_i$ of 16 miss differences, one per old site. Ward clustering starts with one input per cluster. At each step we merge the two clusters $U,V$ that minimize the increase in within-cluster squared error,
\[
 \frac{|U||V|}{|U|+|V|}\|\bar v_U-\bar v_V\|_2^2 .
\]
We specify the stopping rule of two clusters. The inferred membership and group sizes come from the scores. We use one bit per input to store the resulting key. The control independently permutes the 16 pairs of old scores at each input before rerunning exactly the same clustering and lookup.

\begin{table}[t]
\centering
\caption{Misses per 128 requests on twelve untried inputs. The same clustering is tested on all three sites in a block. Exact lookup uses A throughout.}
\label{tab:induced}
\small
\begin{tabular*}{\linewidth}{@{\extracolsep{\fill}}lrrr@{}}
\toprule
Learner & Original & Reversal & Regrouped\\
\midrule
Exact lookup & 72.00 & 72.05 & 72.07\\
Clustered & 65.86 & 66.14 & 76.47\\
Shuffled then clustered & 76.07 & 76.00 & 76.17\\
Covariance & 65.63 & 65.92 & 75.75\\
\bottomrule
\end{tabular*}
\end{table}

The first old site defines the reference direction. In the second condition both groups reverse their preferred policy. In the third, four inputs on each side change groups. All three sites share the trial inputs and sources of randomness. We average 16 new batches on each of twelve untried inputs. The primary contrast specified before evaluation was shuffled minus intact clustering in the reference condition (Table~\ref{tab:induced}). It was 10.21 $[8.94,11.49]$ misses. Of that gap, 6.14 came from improving on exact lookup and 4.07 from the cost of erroneous pooling after shuffling.

Clustering recovered the exact groups up to relabeling in 87 blocks. It misplaced one, two or three inputs in 35, four and two blocks. The shuffled control recovered the split in zero blocks. In twelve blocks all four trials landed in one inferred group. We kept these blocks and applied the default to the other group. Over 4,000 paired block resamples, the excess cost over covariance in the reference condition was 0.23 $[-0.79,1.22]$. The interval extends beyond our prespecified one-miss margin. Under regrouping, clustering lost to exact lookup in 78 blocks and tied in 50.

\paragraph{When should the learner trust a cluster?}
We generated two fresh sets of 256 blocks. The learner may have assigned an input to the wrong group, or the groups themselves may have changed. We estimated both uncertainties.

For each input, use the other fifteen to orient the two clusters at each old site. Align the winner signs with that orientation, counting complementary sites as half votes. Multiply the signed vote margin by $\log(0.85/0.15)$ to get a log weight for membership. Normalize the resulting product weights over balanced partitions of the sixteen inputs. This gives one distribution over partitions. A second gives equal weight to every balanced partition, independently of the archive. Both allow either direction. After each new pair we update the weights by the likelihood of the winner and choose B on an untried input if its predicted chance of winning exceeds 0.60.

We selected a prior weight of $1/3$ for the archive model in development to limit the cost of regrouping. Relative to fixed cluster lookup this saved 2.89 misses $[2.42,3.34]$ after regrouping and 1.21 $[0.72,1.69]$ averaged over persistence and reversal. We resampled whole blocks 4,000 times. Relative to exact lookup the remaining penalty after regrouping was 1.39 $[1.15,1.64]$. Giving the archive model its actual test frequency of $2/3$ improved the mean over all three conditions from 68.31 to 67.48 misses but raised misses after regrouping from 73.46 to 75.66.

\paragraph{An upper bound for four trials.}
The observer knows the old groups and must decide whether they survived (prior probability $2/3$) or were rearranged ($1/3$). It can choose each of four distinct inputs after seeing the earlier winners. We compute the best achievable probability of a correct diagnosis by working backwards from the fourth trial. First allow all $\binom{8}{4}^2=4{,}900$ oriented reassignments. Under reuse the two orientations have equal weight. Under reassignment each old group has four inputs of each preference, uniformly placed. Each trial flips the latent winner with probability 0.15. Conditional on the winner, the miss counts add no information about the grouping. A state records the counts of wins and losses seen in each old group.

At a leaf, score the larger of the two prior-weighted sequence likelihoods. For reuse, average the likelihood over the two orientations. For regrouping, average over the 70 assignments in each group independently. At each internal node, sum the two child scores for each available group and take the larger sum. The root gives 0.746714 for four adaptive trials. Excluding the at most 30 oriented affine assignments changes any decision rule's accuracy by at most $(1/3)(30/4900)$ by total variation. This gives the bound in Figure~\ref{fig:diagnosis}. With random input order we average the two sums in proportion to the number of unused inputs, giving an upper bound of 0.737311.

\paragraph{Learning from ordinary work.}
Across 64 consecutive jobs the learner could also infer the likely winner from the miss count of the policy it ran. On regrouped sites, continuing to update yielded 67.16 misses per batch compared with 72.36 for freezing after four jobs, a gain of 5.20 $[4.92,5.48]$. A learner that used only previous results for the current input reached 67.07. Across all three conditions, relying on ordinary work cost 64.41 misses per job. Running the other policy too on the first four jobs raised the average to 69.50 when we included those extra executions.

\section{How noise and cost limit transfer}

After seeing which cache policy won on one input, the program predicts the same winner for inputs in its group and the opposite winner elsewhere. We compare this rule with always using A. The gain depends both on how often the rule switches correctly and on the cost of each mistake.

\begin{figure*}[t]
\centering
\includegraphics[width=\linewidth]{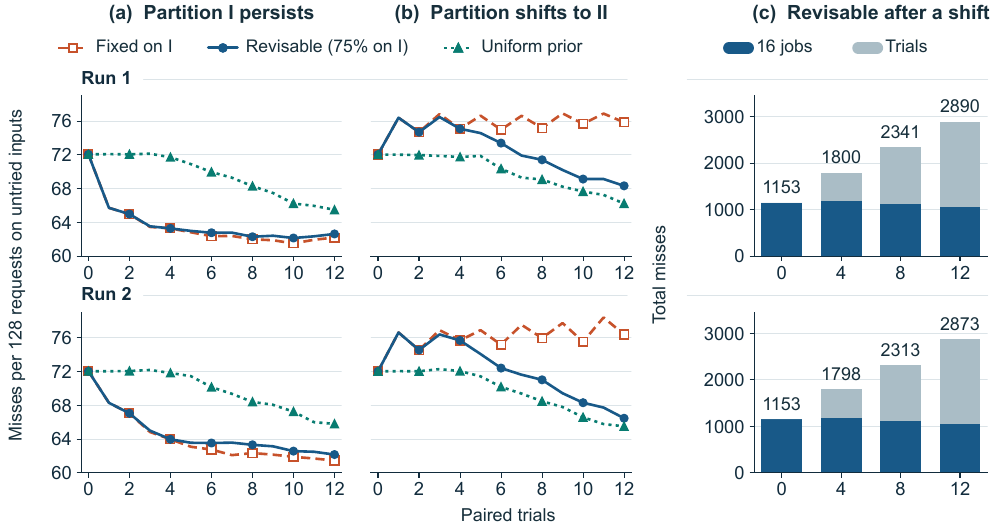}
\caption{The cost of revising a partition. Each run follows 128 independent blocks. (a,b) After $k$ paired trials at distinct inputs, we measure misses per 128 requests on the remaining $16-k$ inputs, with 16 fresh batches each. The fixed learner retains partition I. The revisable learner starts with probability 0.75 on I, while the uniform prior gives equal weight to all 15 partitions. Both can revise the partition as evidence arrives. (c) For the revisable learner after a shift, the total counts both executions of each trial and 16 subsequent jobs, one per input in expectation. Learning improves later decisions, but its cost exceeds the savings on this workload.}
\label{fig:adaptplot}
\end{figure*}

\paragraph{Cost calibration.}
We measured the misses saved by switching from A to B on batches that repeatedly use the same pages and on batches whose pages change. The respective sample means on the 2,048 calibration seeds were $\mu_+=32.277$ and $\mu_-=-47.938$. A switch to B with persistence probability $p$ saves $p\mu_++(1-p)\mu_-$ misses on average. Its break-even probability is $-\mu_-/(\mu_+-\mu_-)=0.598$ to three decimals. This explains the 0.60 threshold used by the probabilistic learners. The lookup program instead compares observed means directly.

\paragraph{When does the first observation help?}
Let $R$ measure agreement about pairs of inputs. For each distinct pair, count $+1$ if the old and new partitions agree on whether the pair belongs together and $-1$ otherwise. Average over pairs. For $n$ inputs let $k$ change sides between the retained and new partitions. The sum of the sign products is $n-2k$. Subtracting the $n$ diagonal terms before averaging over distinct inputs gives
\[
 R=\frac{(n-2k)^2-n}{n(n-1)}.
\]
With $\mu_+>\mu_-$ and $\rho>0$, Eq.~\ref{eq:gain} is positive precisely when
\[
 R>\frac{-(\mu_++\mu_-)}{\rho^2(\mu_+-\mu_-)} .
\]
The right side is 0.398 here. Moving two inputs gives $R=0.533$, moving four gives $R=0.200$, and switching all sixteen gives $R=1$. The same transfer can therefore be profitable after a complete reversal and costly after a smaller change.

For Table~\ref{tab:shift} we sampled a balanced split by permuting the sixteen indices and used the first eight as one group. Each increment moved one more item in each direction. The trial at index zero is uniform by permutation symmetry. We paired both orientations, shared random draws across shift sizes and resampled the resulting 2,000 blocks 4,000 times. The interval describes sampling variation in realized gains conditional on the calibration.

\paragraph{What costs are counted?}
Figure~\ref{fig:adaptplot}a,b evaluates a new request drawn from the inputs left untried. Panel c instead prices a separate calibration phase followed by sixteen ordinary batches spanning all contexts. If the number of paired trials is $k$, calibration consumes $2k$ executions. In run 2 after a shift, eight trials with the revisable prior cost 1,206.60 misses. The later sixteen batches cost another 1,105.92. The resulting 2,312.52 counts a different workload from the 71.03 misses per untried batch in Appendix~\ref{app:cachedata}. When feedback is a by-product of work, the accounting changes.

\begin{table}[t]
\centering
\caption{Savings over always choosing A on untried contexts. Each step exchanges equal numbers across the two groups. The old grouping is given for this test.}
\label{tab:shift}
\small
\begin{tabular*}{\linewidth}{@{\extracolsep{\fill}}rrrr@{}}
\toprule
Moved & Eq.~\ref{eq:gain} & Simulation & 95\% interval\\
\midrule
0 & $5.91$ & $6.10$ & $[5.76,6.43]$\\
2 & $1.33$ & $1.34$ & $[0.99,1.71]$\\
4 & $-1.95$ & $-2.01$ & $[-2.31,-1.72]$\\
6 & $-3.92$ & $-4.01$ & $[-4.22,-3.80]$\\
8 & $-4.57$ & $-4.56$ & $[-4.73,-4.39]$\\
\bottomrule
\end{tabular*}
\end{table}

\paragraph{What if the two archives agree on all pairs?}

Write $+1$ for a win by B and $-1$ for a win by A. Two histories can agree about every pair of winners but disagree about the combinations that occur together across a whole site. The construction in Section~\ref{sec:hidden} extends to $d$ contexts. Put uniform mass on sign vectors with product $+1$ in one history and $-1$ in the other. Every proper subset is uniform because each incomplete assignment admits the same number of completions of either sign. Through $d-2$ distinct observations all next-context predictions coincide. After observing $d-1$ distinct contexts once each, the forecasts for the final one differ by $\rho^d$ under independent sign noise. At $d=5$, the forecasts already lie on the same side of our action threshold. At that price a difference in belief can disappear from view.

\paragraph{Why the third decision depends on the archive.}
Let $u_i$ denote a latent winner sign and write the noisy observation as $y_i=u_i\epsilon_i$, with independent signs $\epsilon_i$ of mean $\rho$. In an archive with $\prod_i u_i=b$, any $d-1$ latent signs are independent and fair. Observing them once gives posterior means $\rho y_i$. Since $u_d=b\prod_{i<d}u_i$, the probability of observing B on the remaining input is
\[
 \Pr(y_d=1\mid y_1,\ldots,y_{d-1},b)
 =\frac{1+b\rho^d\prod_{i<d}y_i}{2}.
\]
With three inputs, equal observed signs give forecasts 0.6715 and 0.3285. Opposite signs reverse the forecasts. At five inputs even the higher forecast, 0.5840, falls below the cost threshold. These statements concern a new, distinct input. Repeated observations of one input supply information about that input's latent winner.

\section{Learning in the course of work}
Sometimes a learner can choose what to learn next simply by changing the order of ordinary work. We returned to the cache task in which one of four flags predicts the better policy. If a job distinguishes two competing explanations of past results, doing it early can help the program choose a policy for later jobs. Both programs saw flags for eight pending jobs and executed the first two in order. One then took jobs in order. For jobs three through six the other chose the pending job on which the eight candidate rules (four flags, two directions each) disagreed most by posterior weight. It then finished the queue in order. Each job ran only one policy. Thresholds fitted on 512 old paired batches let each program infer a likely winner from its own misses.

After six jobs, reordering saved 0.66 and 0.60 misses per batch on eight other contexts in two runs of 768 streams each. Including the six jobs and sixteen subsequent batches, the savings were 5.85 and 5.52 misses in total. Once both programs had completed all eight jobs, the advantage was below 0.01 misses per new batch. Evaluating only the final policy would have missed the interval in which another worker could already use what the first one had learned.

Could the first trial be an ordinary job? We returned to the two histories I and II, which yielded different groupings of the same inputs. In a post hoc replay we used only A's miss count. A threshold fitted on 512 earlier batches predicted a B win for at most 75 misses. This misclassified one of 512 first batches across both runs and site types. The savings of I over II when I persisted were 10.76 and 8.17. Here even the default action carried almost all the information needed to compare the two policies.

\section{How the robot updates its choices}

In FetchPush the robot can push a block directly toward a goal (A) or along one axis at a time (B). We score a push by counting how many of its 50 steps the block spends within 5 cm of the goal. A third controller (C) moves faster along the axes and brakes near the goal. At a new workstation the coordinates used to choose the push are rotated relative to those used to execute it. Can the robot infer from the scores it earns which directions now favor a direct push?

Each candidate boundary divides push directions into two groups. For each group and each executed action, we estimate the density of the observed score from the original 88 jobs. Each old job receives a Gaussian weight based on the difference in push length, with bandwidth 4 cm. We average a Gaussian kernel of bandwidth five steps on the score under these weights. All hypotheses start with equal weights. After each push we multiply each weight by the score density in the group predicted by that hypothesis and normalize across hypotheses. The two groups have mean direct advantages of $-15.09$ and $8.10$ steps. If the next job has probability $p$ of falling in the second group, the expected advantage is $8.10p-15.09(1-p)$. The robot chooses a direct push when this is positive, at $p$ above approximately 0.651.

The restricted learner uses the original partition, its inverse and the two constant assignments. The smooth learner uses the 32 shifts and weights old jobs by both length and angular distance modulo $90^\circ$, with angular bandwidth $7.5^\circ$. It averages predicted scores over these shifts. When C is available, both learners also have C's scores on the 88 old jobs. The learner receives only the score of the action it took on each new job.

The original learner links directions through a shared set of hypotheses about which jobs belong together. In a control we shuffled the identities of these hypotheses separately in each angular interval. Every direction retained its initial votes, but a score on one push could now influence different directions. The original learner chose A more often. We asked how much of its advantage came from \emph{where} it used A.

\paragraph{Where did the difference come from?}
On the initial 20 stations, let $p_i$ indicate a direct push and $d_i$ its advantage over the axis-aligned push on held-out job $i$. Let $\bar p_i$ denote the direct fraction in its matched group. The mean of $(p_i-\bar p_i)d_i$ is the gain over uniform reassignment. Applied separately to the original and shuffled policies, the difference between these two gains was 1.65 steps. The difference between their reassignment scores was $-0.14$. Together these account for the 1.51-step gap. This exploratory decomposition motivated the test at 32 new stations.

\paragraph{What can be changed without moving the first decision?}
Each workstation draws a rotation uniformly from a full turn. The selector sees a job in its original coordinates while the low-level controller sees the hand, block and target in the robot frame. The rotation is fixed within a station. To check first-action agreement for the discrete learner we can enumerate every interval between adjacent angular boundaries of the hypotheses. For the continuous learner we evaluate on held-out jobs.

The 32-station reassignment test uses 128 starts per station. The first 64 form eight disjoint sequences of eight feedback jobs. The last 64 evaluate each of the eight resulting selectors. A group is defined jointly by station, sequence, old group and initial number of votes for the direct push. Of 1,024 groups, eight are singletons. Of 16,384 decisions, 10,492 lie in groups that contain both actions. Constant groups contribute zero to the gain and remain in the denominator.

For a group $G$ of $n$ jobs with $m$ direct pushes, write $A_i$ and $B_i$ for the two measured scores. Under uniform reassignment the group's expected total is
\[
 \sum_{i\in G}\left[B_i+\frac{m}{n}(A_i-B_i)\right].
\]
Linearity gives the result without assuming independent assignments. Resampling a whole station keeps together all uses of each held-out start. This comparison holds constant the number of switches from B within each group. It measures the value of assigning actions to jobs after the same learning phase.

\begin{figure}[t]
\centering
\includegraphics[width=\linewidth]{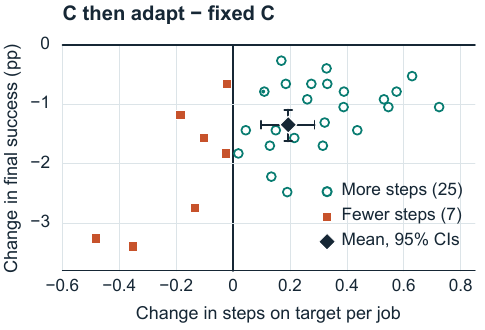}
\caption{Time on target and success at handoff. Both policies use C for eight jobs. For the next 16, one continues with C and one chooses among A, B and C. Over all 24 jobs, adaptation increased time on target at 25 of 32 workstations, yet decreased the probability of finishing on target at all 32. The diamond shows the mean paired changes (+0.19 steps, $-$1.34 percentage points). Bars give separate 95\% bootstrap intervals over workstations. Two nearly coincident stations appear as a dot inside a circle.}
\label{fig:pushdetail}
\end{figure}

\paragraph{How long would recovery take?}
For a frozen selector let $L$ be the advantage of a fixed controller summed over the eight initial jobs and $g$ the expected gain per subsequent job of using the selector. The net gain per job over $8+H$ jobs is $(Hg-L)/(8+H)$. Against B, alternating costs $L=35.67$ steps and subsequently gains $g=1.055$ $[0.827,1.283]$. The ratio of means gives about 34 further jobs. Table~\ref{tab:horizon} charges the observed scores of the first eight jobs and projects later scores from a fixed set of held-out starts. Against C, the learned choice loses 2.240 steps $[1.956,2.531]$ per later job as well as losing initially.

\begin{table}[t]
\centering
\caption{Projected steps gained per job over fixed B, counting the eight alternating pushes. Each interval resamples 32 stations in pairs, 20,000 times.}
\label{tab:horizon}
\small
\begin{tabular*}{\linewidth}{@{\extracolsep{\fill}}rrrr@{}}
\toprule
Later jobs & Total jobs & Gain & 95\% interval\\
\midrule
16 & 24 & $-0.783$ & $[-1.007,-0.551]$\\
32 & 40 & $-0.048$ & $[-0.258,0.165]$\\
48 & 56 & $0.267$ & $[0.058,0.479]$\\
64 & 72 & $0.442$ & $[0.230,0.656]$\\
\bottomrule
\end{tabular*}
\end{table}

\paragraph{Which improvements are feasible?}
How much could perfect selection among the original two pushes gain over C? Across the 2,048 held-out starts, choosing the better of A and B \emph{after} seeing both scores yields 26.046 steps. C alone yields 26.043. Yet on 604 of these starts, A or B outperforms C. The challenge is to recognize those starts in advance.

If an oracle can also retain C whenever it is best, its mean reaches 28.521 steps. Requiring the selected action to finish on target whenever C would have done so leaves this bound unchanged on these starts. With C during the first eight jobs, the maximum gain over 24 jobs is 1.652 steps per job. The estimated selector achieved 0.193 and lost 1.339 percentage points of handoff success $[-1.615,-1.086]$ (Figure~\ref{fig:pushdetail}). The oracle uses counterfactual scores available only to the evaluator.

\section{A prospective test of conservative switching}
\label{app:delay}

A push can bring the block to the goal early and still leave it too far away for the next operation. We therefore evaluate both the time the block spends on target and whether it is still there at the final step. We call the latter a successful handoff. Can the robot improve on the fast, braking push (C) by occasionally switching to a direct push (A) or a slower push along the axes (B) without losing handoffs?

On the preceding panel, many switches to B occurred on short pushes, and switches to A lost handoffs. We used those observations to develop a conservative rule, then fixed it before simulating 32 further stations. After eight jobs with C, the smooth learner predicts scores for A, B and C. It keeps C unless the push spans at least 10 cm and the best predicted alternative leads by at least 2.5 steps. We compare this rule with both unrestricted selection and continued use of C.

Each station has two disjoint sets of eight initial jobs and three sets of sixteen subsequent jobs. Crossing them gives six sequences per station, with equal weight. Both timing conditions use the same starts and rotations. Under delay, the first command is zero and every subsequent step executes the preceding command. This affects both the eight scores used for inference and the execution of later decisions. Across 5,120 matched action sequences the first issued command was identical and the mean separation of hand positions after one step was 34.18 mm.

We required the lower bounds of two paired 95\% intervals against C to exceed zero steps and $-0.5$ percentage points of handoff success respectively. The margin corresponds to one additional failed handoff per 200 jobs. The primary test used normal timing. We applied the same criteria separately under delay. Intervals resample stations 20,000 times with both timing conditions together. Table~\ref{tab:delay} counts the initial jobs. With normal timing the conservative rule switched on 51 of 3,072 later decisions, all to A. Under delay it switched 82 times, again all to A.

\begin{table}[t]
\centering
\caption{Changes from fixed C on 32 additional workstations over 24 jobs. Handoff changes are in percentage points. Each pair of rows shows the mean and its paired 95\% interval.}
\label{tab:delay}
\small
\begin{tabular*}{\linewidth}{@{\extracolsep{\fill}}lrr@{}}
\toprule
Switching rule & Steps on target & Handoff\\
\midrule
Unrestricted & $+0.281$ & $-1.389$\\
 & $[0.136,0.445]$ & $[-1.801,-0.998]$\\
Conservative & $+0.066$ & $-0.195$\\
 & $[0.015,0.134]$ & $[-0.326,-0.087]$\\
Unrestricted, 40 ms & $-0.541$ & $-2.756$\\
 & $[-0.733,-0.361]$ & $[-3.668,-1.845]$\\
Conservative, 40 ms & $-0.025$ & $-0.326$\\
 & $[-0.086,0.025]$ & $[-0.694,0.000]$\\
\bottomrule
\end{tabular*}
\end{table}

The largest change under delay was in C itself. Its mean fell from 25.558 to 13.342 steps and its handoff success from 98.394\% to 64.171\%. Restricting switches reduced the losses relative to unrestricted selection under delay. The two lower bounds for the conservative rule against C nevertheless fell below their respective criteria. These figures evaluate the complete conservative rule. A retrospective comparison isolates feedback for the earlier unrestricted selector at the original 20 stations. Every version used C on the first eight jobs. Across 24 jobs the selector averaged 26.13 steps with correctly matched scores, 25.77 with scores withheld and 24.97 with scores shifted among the eight jobs, averaging all seven nonzero cyclic shifts.

\paragraph{Reading the first movement.}
We next changed the controller itself. Development varied the approach, push speed and braking under normal timing and one step of delay. We selected a fixed controller for both conditions and a controller that estimated queue length on each job. Both see the hand, block and goal positions. The latter tests whether upward motion exceeds 15 mm per unit of the lift command. A weak response predicts one queued command. Two successive weak responses predict two. It projects the state through the pending commands before choosing the next one. The lift is part of the ordinary job. All 50 steps count.

We sampled 20 new rotations and 24 starts per station. We reused these starts across methods and delays. With no delay, C, the tuned fixed controller and the feedback controller ended on target on 470, 471 and 475 of 480 jobs. At 40 ms the counts were 312, 466 and 474. Equally weighting these two conditions, feedback gained 1.90 steps $[1.59,2.20]$ and 1.25 handoff points $[0.73,1.77]$ over the tuned controller (20,000 paired station resamples). A separate controller tracking motion at every step came within 0.11 steps of the initial response rule. At 80 ms, a stress test held out from development, C, the fixed, tracking and initial response rules finished on target on 66, 154, 450 and 475 jobs respectively.

\paragraph{Removing corrections that ordinary pushes rarely use.}
For the deletion test in Section~\ref{sec:inherit}, we sampled a separate set of 32 stations with three starts each. We enabled every subset of four hand-written corrections. The arm could project its position through queued commands, rotate a command back, rescale it or subtract an estimated drift. It estimated errors from the observed motion and the commands it had issued. Each push started with empty memory. We fixed five tests following development on individual errors. We paired delay with rotation, paired gain loss with drift, combined all four, added unequal axis gains and shear with a two-step delay, or reversed the rotation during a push with all four errors.

With ordinary actuation, the full and stripped controllers succeeded on the same 95 of 96 starts. We selected the 93 starts in Section~\ref{sec:inherit} by comparing the issued commands under ordinary actuation across all 16 versions. Across \emph{all} 96 starts and five disturbances, retaining the four corrections increased the mean number of steps on target from 6.92 to 21.61 out of 50. Final success rose from 126 to 401 of 480 runs. In a follow-up we removed a limit on the size of the correction in an existing controller that estimated a matrix mapping commands to motion. It reached 18.43 steps and 368 successes. The four corrections gained 3.18 steps $[2.26,4.15]$ over this alternative. The paired 95\% interval resamples stations, keeping the starts and disturbances together.

\section{Recovering old successes on a new table}
\label{app:endpoint}

\paragraph{Which decisions are at risk?}
Across model versions, even a rise in accuracy can conceal losses on individual inputs \citep{yan2021regression}. In offline policy improvement, one response to uncertainty is to fall back on the original policy \citep{laroche2019baseline}. Two practical questions raised in discussions of heuristic learning concern regressions on unseen inputs \citep{anand2026refactoring} and changes in the test as the code evolves \citep{kim2026drift}. In the puck task a new two-hit stroke can rescue shots that a single strike would miss, yet spoil shots it would have made. We held both strokes and the evaluator fixed and let the learner decide where to retain each stroke.

In FetchSlide-v4 we evaluated the region where the program revision can change a stroke. Initial distance $L$ exceeds 0.665 m and the absolute lateral component $a$ of the corrected direction is below 0.448. Success means finishing step 50 less than 5 cm from the target. The fixed comparison uses the tap followed by a second strike for $a<0.38$ and a single strike otherwise. In this study the selector sees $L,a$ on work shots and two endpoints on the calibration start. Friction, command lag and work outcomes are hidden from the selector.

At a new table we try both strokes from the same starting position. The single strike ($S$) and the tap followed by a strike ($T$) may fall short by different amounts. We use the two stopping points to estimate a separate shift in range for each stroke, then ask which past shots would still have succeeded with those shifts.

\paragraph{How the two endpoints change the grid.}
For 704 reference starts $i$ and strokes $b\in\{S,T\}$, store the signed final errors $(u_{ib},v_{ib})$ along and across the line of aim. For each stroke subtract its reference longitudinal error at the calibration start from the corresponding new error to get $\delta_b$. For an archived start predict
\[
 r_{ib}=\mathbb{1}\{(u_{ib}+\delta_b)^2+v_{ib}^2<0.05^2\}.
\]
The grid has ten direction bins and eight range bins. At each cell center, weight reference starts with a Gaussian kernel in $a,L$ with bandwidths 0.015 and 0.008 m respectively (the former is dimensionless). With normalized weights $w_i$ the cell selects $T$ if
\[
 \sum_i w_i[(1-r_{iS})r_{iT}-2r_{iS}(1-r_{iT})]>0.
\]
Otherwise it uses $S$. This gives a frozen 80-bit action table. The factor of two penalizes losing a single-strike success. The final outcome measure gives each delivered job equal weight.

\paragraph{How much can passing the old tests hide?}
On three of the original 24 tables both strokes succeeded at all four calibration starts. Across 288 new work starts on those tables, switching to the new stroke lost 20 previous successes and gained 103. The calibrated selector recovered all 20 and retained 96 gains. This subset was selected retrospectively. Widening it to eight tables where at least one calibration shot originally succeeded and all such successes survived gave 60 losses, of which the selector recovered 43.

\paragraph{Development and evaluation.}
Eight calibration shots on an earlier panel of 24 tables yielded only six additional successes over the fixed rule once calibration was charged. We used this panel to select a single paired start from 32 candidates. We maximized total successes minus lost single-strike successes, breaking ties by archive order. We fixed the rule before drawing 16 new tables and 96 new work starts per table.

We drew four tables per stratum. With immediate commands, friction was uniform in $[0.088,0.098)$ or $[0.098,0.109)$. With lag, friction was uniform in $[0.088,0.100)$ and the previous command had independent uniform weight in $[0.035,0.100)$ or $[0.100,0.180)$. We kept the first $96-k$ work starts for a rule using $k$ calibration shots. The primary difference divides the difference in total successes by $16\times96$. We drew 20,000 paired bootstrap samples of whole tables within strata. Each reset and stroke pair uses the simulator's ability to restore a start.

\paragraph{What was recovered?}
We separately evaluated the frozen rules on all 96 work starts per table to track individual changes. Of 236 jobs that only $S$ could complete, the calibrated rule saved 203. Of 409 jobs that only $T$ could complete, it retained 375. These exceed the prespecified fractions of one half and three quarters respectively. In a post hoc check on the 94 paid jobs per table, we kept each table's count of single strikes and assigned them to the most oblique shots. This delivered 935 successes versus 984 for calibration. Across the 16 tables, calibration gained 3.19 percentage points $[2.21,4.17]$ on the full budget.

\paragraph{What can be achieved from the two bits?}
How much information would we lose by recording only whether each calibration shot hit the target? We give a program that uses just these two bits every advantage by letting it choose its grid in hindsight. Fix the grid geometry and calibration start. Any deterministic rule that sees only a particular pair of success bits, the common archive and the current cell must select the same stroke in that cell on all tables with those bits. Let $N_{zcb}$ count observed successes of stroke $b$ on work starts in cell $c$ across tables with bit pair $z$. A retrospective upper bound for this class is
\[
 U=\sum_{z}\sum_{c=1}^{80}\max\{N_{zcS},N_{zcT}\}.
\]
We can compute both counts because the evaluator also executed the alternative stroke. For $z=(0,0)$ the sum is 887 against 904 with the calibrated grids. Including the remaining table, $U=971$ against 984. These are bounds on this sample for the specified grid and frozen decisions. A policy that updates during work has additional information.

\paragraph{How specific is the signal to a table?}
On the 15 tables with two misses we reassigned the 15 calibrated grids one to one. Under a uniform permutation they delivered 831.93 successes in expectation. Restricting reassignment to tables in the same stratum gave 895.50. Thus most of the loss from mismatching grids came from exchanges across broad physical conditions. In a secondary check, 5,424 of 82,944 within-stratum assignments reached at least 904. This exact count describes the assignments on these tables. The units here are the 15 tables, which share 1,410 shots.

\begin{figure*}[t]
\centering
\includegraphics[width=\linewidth]{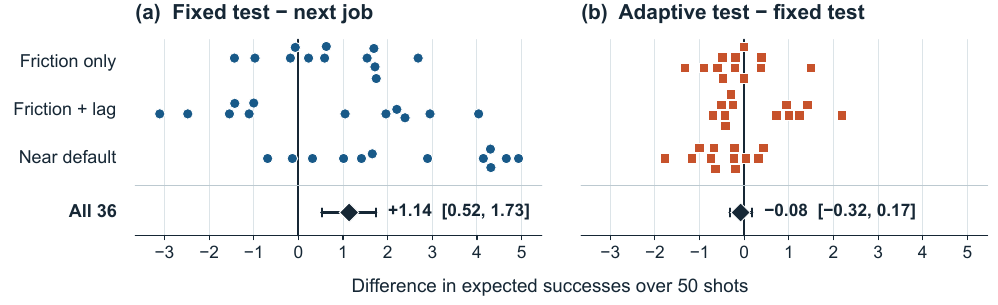}
\caption{A useful test can often be chosen in advance. Each point represents one table, counting the opening shot, the test and 48 later shots. (a) A fixed test improves on taking the next job and choosing its stroke. (b) Waiting for the first outcome has little average benefit over the fixed test. Diamonds show means with paired 95\% intervals, resampling tables within strata.}
\label{fig:slideplot}
\end{figure*}

In the 16-table test, using four calibration pairs instead of one added nine successes when all 96 work shots were available for free. Under the actual budget, it left only 88 work starts per table and delivered 926 successes, 58 fewer than a single pair.

\paragraph{Can a better question fit into the same bit?}
For the next experiment the 24 development and 16 test tables became a single archive. We sampled sixteen fresh tables per stratum. Each probe returned one bit per stroke, with no further feedback. For each stroke the bit recorded whether the final distance was below a threshold. We varied thresholds from 1 to 20 cm in 0.5 cm increments, leaving out one archive table at a time and maximizing successes on later shots. The success criterion was always 5 cm at step 50. The robot received the two bits and the current start geometry.

The chosen radii were 10 cm for the single strike and 8.5 cm for the tap followed by a strike. We pooled the old tables that returned the same two bits, falling back to all tables for an unseen code. In each cell of the same grid we averaged the observed score difference between strokes using a Gaussian kernel on direction and range with bandwidths 0.015 and 0.013 m respectively. We used the tap when its advantage exceeded $10^{-12}$. Pooling all tables was the best fixed rule in development. The robot paid for both calibration shots, leaving 94 work attempts per table.

\begin{table}[t]
\centering
\caption{What can the two trial shots tell us? Total successes in 6,144 slots across 64 new tables. The last column restricts the count to the 58 tables on which both original trials missed. All rows except the first pay for two trials on each table.}
\label{tab:bits}
\small
\begin{tabular*}{\linewidth}{@{\extracolsep{\fill}}lrr@{}}
\toprule
Feedback & All & Both missed\\
\midrule
None, pooled & 4,087 & 3,698\\
Success (5 cm) & 4,113 & 3,629\\
Distance (8.5 cm) & 4,333 & 3,853\\
Distance (10 and 8.5 cm) & 4,363 & 3,888\\
Full endpoint coordinates & 4,439 & 3,955\\
\bottomrule
\end{tabular*}
\end{table}

We required three positive lower bounds. With one threshold per stroke, the gain over success feedback was 4.07 points $[2.83,5.34]$ overall and 4.65 $[3.44,5.90]$ on double misses. The gain over the fixed rule was 4.49 $[3.24,5.76]$ overall (Table~\ref{tab:bits}). We resampled whole tables within strata 25,000 times, selecting double misses again within each draw. On those 58 tables the two success bits were always zero. The new questions split the tables into groups of 13, 15, 17 and 13. Applying the retrospective grid bound above gave 3,660 successes for a shared grid, against 3,888 for the four groups.

\paragraph{What else could the robot change?}
Letting success feedback select its own start among 32 candidates raised its score to 4,280. Relearning thresholds on that start yielded 4,316, a gap of 0.59 points $[-0.81,2.12]$. Recording planar endpoints on the original start yielded 76 more successes than the two learned bits. The gap was 1.24 points $[0.60,1.95]$, exceeding our one-point target in the sample. Trial costs also mattered. With only 16 slots per table the learned bits cost 3.22 points relative to the fixed rule. With 48 slots they gained 2.86.

\paragraph{What if both available strokes fail?}
The preceding comparison fixed the two strokes. In a separate experiment we allowed the robot to change them. We drew 16 new tables in the highest lag stratum, with 96 long shots each. On 848 of the 1,536 starts both old strokes missed. A controller compensated for the preceding command and used a learned local model to translate predicted endpoint errors into two corrections to its final strike. It could observe the hand and puck during the shot. We also tested a version that used two calibration shots to estimate friction and lag. We scored both on the same starts, then charged the latter two slots per table.

On the common starts, the calibrated controller recovered 837 of those 848 misses and lost ten of the other 688, for 1,515 successes. With costs included, fixed compensation delivered 1,409, within-shot adjustment 1,502 and the calibrated version 1,485. On 10 further tables from the same stratum with 96 unfiltered starts each, these counts were 906, 914 and 914. Improving a stroke and finding out when to use it address different sources of error. A useful control for a calibration procedure is the same controller allowed to adapt during ordinary work.

\section{The price of a second shot}
\label{app:slide}

\paragraph{A habit can suggest what to try next.}
In FetchSlide, a robot strikes a puck directly or taps it first and aims again. From 11 old tables with 800 paired starts each, we estimated joint success frequencies for the two actions in nine classes of direction and distance. After a shot we weight each table by the likelihood of the observed success or failure and update the preferred action in each class. The robot sees one bit per shot. We focus on a region where the controllers often disagree, with distance above 0.665 m and absolute lateral direction component in $[0.38,0.448)$. This combines adaptation of a repertoire \citep{cully2015robots} with test selection for a downstream decision \citep{javdani2014decision,ryzhov2012kg}.

Is it worth waiting for the first outcome to choose a second shot? On six simulated tables, waiting gained 1.50 successes per 160 later shots over choosing by the first shot's class alone. A fixed short oblique shot closed much of that gap and succeeded more often on the test itself.

We tested that decision on 36 new tables (Figure~\ref{fig:slideplot}). We counted the opening shot, the test and 48 subsequent shots. A rule that always chose the same short oblique shot for the test earned 29.94 expected successes in 50 attempts. This was 1.14 $[0.52,1.73]$ more than taking the next job in order and choosing its stroke for immediate and future success. In the primary comparison, waiting for the first outcome to choose the test cost 0.12 successes on the test and recovered 0.04 later. The net difference from the fixed test was $-0.08$ $[-0.32,0.17]$. Against a test chosen from the opening class alone, the change was $-0.04$ $[-0.16,0.09]$. We resampled tables within three strata. A test chosen in advance captured most of the gain.

\paragraph{What is learned from the archive?}
A new table initially looks equally likely to behave like any of the old ones. Each shot tells the robot which tables to rely on more heavily. For each of eleven old tables we recorded the outcomes of two strokes on the same 800 starts. We separate starts into nine classes by direction and distance. Each class has four possible joint outcomes of the two strokes. We add half a count to each cell before normalizing. We start with equal table weights. Observing the outcome of a stroke multiplies each weight by that outcome's likelihood under the corresponding table, followed by normalization. On a fresh start we use marginal probabilities. When trying the other stroke on the same start we use its probability conditional on the first outcome.

\paragraph{How is a shot selected?}
There are eighteen combinations of class and stroke on a new start and one option to retry the opening start with the other stroke. For current table weights $w$ let $p_w(c,a)$ be the mixture success probability in class $c$ for stroke $a$, and $f_c$ the archive frequency of that class. Once testing stops, expected success on a new job is
\[
 V(w)=\sum_c f_c\max_a p_w(c,a).
\]
A test is useful if learning its outcome lets the robot pick a more successful stroke on later jobs. Let $w_{q,y}$ be the weights after observing $y$ on test $q$. For $H$ later shots define
\[
 G(q)=\sum_{y=0}^1 \Pr(y\mid w,q)V(w_{q,y})-V(w).
\]
When the test counts toward the total, maximize its own success probability plus $H G(q)$. A rule committed before the opening result averages this objective over that result before maximizing. The fixed rule also averages over opening classes. All three update the subsequent stroke choices using both realized outcomes. We adapt the finite-horizon online knowledge gradient \citep{ryzhov2012kg,wang2017binarykg} to binary outcomes recorded in pairs.

\paragraph{New tables and starts.}
We drew twelve tables per stratum. In the first, friction was uniform on $[0.089,0.105)$ and commands were immediate. The second used the same friction range and independently mixed the previous command with weight uniform on $[0.04,0.20)$. The third used friction in $[0.098,0.102)$ and weight in $[0,0.04)$, independently uniform. Friction changed on both puck and table. The target population gives each stratum equal weight.

We used the first 48 eligible starts in each of two independent streams per table, applying the narrower geometric filter above before observing outcomes. Classes with fewer than two starts were supplemented only for class-specific tests. We enumerated openings and eligible tests in one stream, evaluated later jobs in the other, then reversed roles. We averaged both directions into one estimate per table. For paired intervals we resampled whole tables within strata 20,000 times. All starts, both directions and both counterfactual outcomes remained together.

\begin{table}[t]
\centering
\caption{Expected delivered successes, including the opening shot, one test or ordinary job and $H$ later shots. The last two rows give a dedicated test zero immediate credit.}
\label{tab:slide}
\small
\begin{tabular*}{\linewidth}{@{\extracolsep{\fill}}lrrr@{}}
\toprule
Second shot & $H=16$ & $48$ & $160$\\
\midrule
Next job, choose stroke & 10.26 & 28.80 & 93.82\\
Fixed test & 10.75 & 29.94 & 97.10\\
From opening class & 10.71 & 29.89 & 97.01\\
From class and result & 10.78 & 29.86 & 96.96\\
Require robust gain & 10.80 & 30.04 & 97.30\\
\midrule
Fixed test, no credit & 10.10 & 29.29 & 96.45\\
Test or work, no credit & 10.26 & 29.32 & 96.55\\
\bottomrule
\end{tabular*}
\end{table}

\paragraph{When would the robot choose differently?}
In Table~\ref{tab:slide}, taking the next job permits the robot to optimize the stroke for both immediate success and information. A secondary rule switches away from the fixed test only if its estimated advantage stays positive when each of six groups of old tables sharing a friction setting is omitted in turn. At $H=48$ this rule gained 0.10 $[0.04,0.18]$ successes over the fixed test. The primary comparison in Figure~\ref{fig:slideplot} uses the unrestricted rule. When a dedicated test cannot be delivered, its immediate value falls to zero. At $H=16$ the fixed test then loses to ordinary work. At $H=160$ even an uncredited fixed test earns 2.63 more successes over the run.

\section{Which part of a shot should be remembered?}\label{app:onebit}

On an unfamiliar table a robot can either strike a puck directly or tap it first and aim again. It uses the first shot to decide how much weight to give each old table when choosing strokes for subsequent shots. If two tables give it the same answer, a single result may lead to the same change on both, with sharply different consequences.

Consider a short oblique shot in the archive. Two tables had the same friction, but one mixed in 8.5\% of the preceding command. The robot missed on both. It switched two other classes of short shots to the tap. This gained 21 successes on the first table and lost 21 on the second. We let it choose a second shot by computing which of 19 tests maximized expected subsequent successes. It chose to tap on a medium-length shot. Across the 79 eligible starts it retained 16.22 of the 21 gains on average and cut the loss to 8.51.

\paragraph{What should the robot remember?}
On the two archived tables above, the puck stopped 10.20 cm and 5.24 cm from the target. Both distances counted as failures. We let the learner choose what to remember in a single bit. It selected a distance threshold from 1 to 20 cm in 0.5 cm increments by leaving out each old table in turn and scoring the actions taken after one shot. The selected threshold was 5.5 cm. The task still required 5 cm.

We fixed the two update rules before simulating six further conditions. For each of 128 possible first shots per condition, the programs saw one bit from the same action. On 128 separate starts, keeping the success bit yielded 75.18 successes, compared with 63.83 for the unchanged policy. The learned bit yielded 75.43, a gain of 0.25 over success $[-0.86,1.34]$ with a paired bootstrap over starts. The two programs produced different action tables on 280 of 768 first shots. In 236 of these cases, the bit itself agreed. Changing the cutoff changed how often each old table had produced a one. It therefore changed which past situations a one suggested, even on a shot that landed well inside both circles.

\paragraph{How much detail helps?}
We drew eight new table conditions and two new sets of 128 starts. We compared the success bit with the actual final distance, weighting old tables by kernel density estimates fitted on their distances. The bandwidth (0.5 cm) was chosen by holding out old tables in turn. Distance yielded 80.90 successes versus 78.99 for success alone, a paired gain of 1.91 $[0.57,3.30]$ across starts on this panel. Seven tables improved. Keeping one bit with a separate threshold learned for each of the nine shot classes yielded 80.58. This saves feedback bandwidth when distance can be measured at the source. It also requires storing the thresholds. The 0.32 advantage of the full distance over the class-specific bit had a paired interval of $[-0.78,1.38]$. A sensor can thus ask a different yes-or-no question for each kind of shot. The information that survives in one bit depends on the question the learner has learned to ask.

\section{When should a correction apply to a second object?}
\label{app:cube}

A robot can combine vision and contact to refine an object pose \citep{murali2021touch}. We used a simulated two-arm cube task to isolate one decision. From its joint angles the robot can calculate where its gripper should be. Comparing this position with the observed gripper position as it moves gives a correction for a constant offset. Should it be applied to the cube as well? We generated paired scenes in which the correct answers differ. In one, the reported gripper and cube positions share an offset. In the other, only the gripper reading is biased and we place the physical cube at the first scene's apparent position. Both scenes use the same noise draws (1.5 mm per position axis and $0.9^\circ$ per rotation-vector component). The controller receives simulated pose measurements and joint encoders.

Across 24 independent pairs, the true centers were 26.73--37.55 mm apart. The first 44 observation frames, 43 reaching commands and 59 probe commands matched within each pair. The robot lowered its fingers near an edge where the two predicted positions differed. When the fingertip height inferred from the joints was more than 1.5 mm above the commanded height, the robot applied the correction. Otherwise it used the observed position. The 2.95 s probe counted against the 46 s limit. The robot had to grasp the cube, turn an outer layer by $-90^\circ$, put the cube down flat and withdraw both hands. The final ten frames had to satisfy the task checks.

\begin{table}[ht]
\centering
\caption{Cube turns after the same probe. Each of the first two columns counts successes on 24 starts. The last counts pairs for which both turns succeeded. The replay swaps only the binary resistance signal between paired scenes.}
\label{tab:touch}
\small
\begin{tabular*}{\linewidth}{@{\extracolsep{\fill}}lrrr@{}}
\toprule
Position used & Shared bias & Gripper only & Both\\
\midrule
Corrected & 24 & 0 & 0\\
Observed & 1 & 24 & 1\\
Midpoint & 8 & 11 & 2\\
From contact & 24 & 24 & 24\\
Swapped bit & 1 & 0 & 0\\
\bottomrule
\end{tabular*}
\end{table}

Holding the probe fixed controls for the extra movement (Table~\ref{tab:touch}). For a post hoc replay we used the other scene's resistance bit to select the continuation, using the measured outcomes of both fixed branches. This succeeded once in 48 attempts. When the cube shared half the offset, the midpoint succeeded on all 24 starts and the binary choice on eleven. On a further twenty pairs, the binary choice again succeeded on both endpoints of every pair. The distinction between a shared and a local error is easier to learn here than the exact magnitude of a partial error.

\paragraph{Where between the two positions is the cube?}
We varied the fraction of the bias shared by the cube. Each of 16 fresh panels contained both endpoints, the midpoint and one random fraction from each quarter of the interval. The pose observations before contact matched within each panel. Using the known orientation of a cube resting flat, the robot probed its edge six times in the same 2.95 s window. Each contact reading told it which half of the remaining interval to probe next.

The binary rule completed 80 of 112 turns. Moving its grasp 4 mm inward raised this to 83. Six adaptive contacts completed all seven turns in all 16 panels. Exchanging the final inferred fractions within each panel while keeping the actual probing motions intact gave 50 completions and zero complete panels. Six equally spaced contacts and a continuous sweep also gave 112 completions. Choosing the next contact mattered for precision. Mean horizontal error at grasp fell from 1.41 mm for fixed contacts to 0.45 mm for adaptive contacts. Mean cube displacement during probing rose from 0.07 to 0.16 mm.

\section{What did the hand sense?}
\label{app:pen}

A robotic hand has to keep a pen spinning. If the pen grips the fingers more tightly, a routine that once worked can drop it. We asked whether the hand could detect the change soon enough to choose a different routine, and which contact it actually sensed. Motivated by the friction tests of \citet{wang2026pen}, we ran a separate experiment with the public pen-spinning simulator of \citet{wengdec}. We used the original 35 g, 16 mm diameter pen in the simulator derived from Unitree’s model \citep{unitree2026dex5s,weng2026pen}. We doubled sliding friction on the hand geometries, leaving rolling and torsional coefficients unchanged. At hand--pen contacts, the logged sliding coefficients changed from 0.3 or 0.8 to 0.6 or 1.6. This intervention also affects contacts among fingers.

\paragraph{Finding a second routine.}
All routines use the same noisy initial observation and actions for 180 ms. The original cycles through eight postures at 120 ms each. A timing search on development starts chose 220 ms for a slower control. A separate search changed target joint angles and timing over 23 generations. We evaluated three finalists for 60 s on development starts and froze one with 180 ms per posture and a mean absolute change of 0.059 radians across 176 target angles. The developer knew which intervention to address. The revised routine itself receives only the opening observation.

We paired 128 new releases across all three routines and both friction settings. Success requires contact, a valid 60 s trajectory with no floor contact and at least ten net effective turns at the end. The evaluator accumulates signed cross products of consecutive horizontal projections of the pen axis at 200 Hz and divides the absolute sum by $2\pi$. Under doubled friction the original, slower and revised routines passed on 0, 2 and 24 releases respectively. Of the 43 revised runs reaching ten turns, 19 subsequently dropped the pen. Against the slower control the revised routine gained 24 passes and lost two (two-sided exact McNemar $p=1.05\times10^{-5}$). Against the original it gained 24 and lost none ($p=1.19\times10^{-7}$). Each comparison used a threshold of 0.025. At the original friction the revision lost all 109 original successes.

\paragraph{Choosing between routines.}
An empty hand can reveal changes in friction between fingers. We recorded how the hand moved without the pen under each friction setting. At 180 ms we read 22 joint angles rounded to 0.001 radians and compared them with two empty-hand templates for the current phase. The closer template selected the continuation, with ties favoring the original. Replaying this choice on the matched trajectories retained all 109 successes under original friction and achieved 17 under doubled friction. Every choice preceded the first hand--pen contact.

Separating the two contacts shows why this matters (Figure~\ref{fig:penplot}b). When only hand--pen friction doubled, the original lost sustained rotation on all sixteen development starts, yet the selector always kept it. When only friction between fingers doubled, the original still rotated on fifteen starts and the selector switched on fourteen. A routine that compensates for changed contact and a measurement that identifies that contact solve different parts of the problem. Changing pens while leaving the hand alone would require a measurement after contact.

\paragraph{Can the hand choose after contact?}
We doubled only sliding friction between the fingers and the pen. The robot now kept the original motion for 560 ms. From 200 to 560 ms it sampled 22 joint angles every 20 ms with independent Gaussian noise of standard deviation 0.0015 radians. First contact occurred between 200 and 330 ms. We subtracted an empty-hand trace from the same starting phase, then summarized residuals and their changes in 506 features. A classifier with 32 rectified hidden units trained on 2,304 paired releases to predict the friction condition. An additional 512 pairs served to choose the features, timing and threshold. We fixed both the classifier and a revised routine before testing.

We ran both continuations on 128 new releases per condition. In ordinary and doubled friction respectively, the original passed on 109 and 0 releases. The strongest fixed continuation selected in development passed on 97 and 26. The selector passed on 108 and 23. Weighting conditions equally, selection gained 3.13 percentage points $[0.39,5.86]$ over the strongest fixed routine and 6.45 $[4.49,8.59]$ over randomly allocating the same number of switches within each release pair. We resampled complete release pairs 20,000 times. An observer given the friction setting could choose the original for ordinary friction and the revised routine for doubled friction, passing on 135 of 256. The selector passed on 131. Most remaining failures at high friction were shared by both routines.

\paragraph{When is a reading before contact useful?}
A command delay affects an empty hand as well as one holding a pen. In a separate test we queued commands for 0, 60 or 120 ms and reused 24 release seeds across all three conditions. A controller compared noisy joint motion with issued commands and advanced subsequent commands to restore the original rhythm. It estimated the delay by 140 ms, before first contact at 220--325 ms. Under 120 ms delay it passed on 22 of 24 starts, against eleven for the original and fifteen for the best fixed advance selected in development. At zero delay it retained the original success count of twenty.

Over the three equally weighted delays, the original, fixed 60 ms advance and online correction passed on 49, 54 and 62 of 72 runs. Measuring delay with an extra empty-hand motion and reset yielded 63. The online gain over fixed timing was 11.11 percentage points $[0.00,20.83]$, resampling entire release seeds 50,000 times. This test concerns constant delays in whole command periods. The hand can identify its own timing before it touches the pen. The friction comparison asks about a property of a contact yet to occur.

\section{What changes when we correct a shogi score?}
\label{app:shogi}

A shogi program can choose a move by scoring the board position that would follow it. Suppose we correct the score of one position. Which other scores will change in the process, and when will that change the move the program prefers?

\citet{hellohazime2026shogicode} released a static position evaluator. It expands a 136-byte string into 637 weights. We kept the scoring function and gave two copies of the table different update rules. Both copies start with the same entry at every index and add them in the same order. They therefore agree on every initial score.

We chose the position after the opening move 7g7f, in which a pawn advances one square. Our target score for that position could be reached either by changing the table directly or by editing the string from which it is built. Replacing W by X at offset 91 in the string raises the score from 36.43 to 37.62. Given the exact target, one copy adds the score difference to the entry for the pawn's destination. The other searches the printable alternatives at this offset for a match. X is the unique match among the 81 alternatives we tested. We excluded the original character, spaces, digits, double quotes and backslashes to preserve the literal and its run lengths.

The first update also affects the symmetric pawn push on file 3. The second changes five entries, affecting all nine pawn pushes. The two copies now disagree on seven of the remaining 29 opening scores. Writing the same five entries directly into the table restores exact agreement. The coupling comes from the update rule we chose.

We next chose a move by scoring every legal successor once. In all 900 positions after one move by each side, the two sets of best moves were identical. We then checked two samples from \citet{yaneura2025balanced}. In the files labeled ply24 and ply32, the best moves had no overlap in 4 and 14 positions out of 1,024, respectively. We deduplicated the first three SFEN fields and took the lowest SHA-256 digests within each file. We treated scores within $10^{-8}$ of the best as tied. The counts describe changes in one-ply decisions after a synthetic correction. Playing strength requires a separate test.

\paragraph{Can the pattern of changes help on other positions?}
In a separate experiment, we used a new teacher, Fairy-Stockfish at depth four with classical evaluation \citep{fairy2026engine}. We drew one position per game after 20 to 59 plies of uniform or capture- and promotion-biased play. We checked for duplicates at plies four and eight and at the endpoint, ignoring turn and move count and including reflections and color reversals. Paths can still meet at other plies. After selecting settings on 32 development batches, we froze the procedure. Each of 128 fresh batches gave both predictors 24 scored positions and tested them on the same 64 other positions. We clipped teacher scores at $\pm 3000$, mapping mates to the corresponding endpoint.

Both predictors initially returned the released score. Given feedback, both fit the teacher scores directly by robust regression on side to move and material balance after a possible capture or promotion and an immediate recapture. The second predictor also used the score changes induced by replacing each of the 97 literal tokens in the encoded string with each of its 36 symbols, keeping repeat counts fixed. It could combine these changes with real coefficients. The number of labels was matched. The extra features and fitting code add to the original 618 bytes.

Across 8,192 test positions, these features reduced mean absolute error from 232.27 to 230.97 engine units, a reduction of 0.56\% (95\% paired bootstrap interval across batches, 0.34 to 0.78\%, 20,000 draws). Ordinary piece-square features gave 231.75. Permuting the associations within piece types while preserving each coordinate's sensitivity gave 231.94. The gain is small relative to the 1\% reference set before testing. Fitting two coefficients once on all 2,816 development labels from the same teacher gave 224.64 without new labels. In a separate replication we excluded every position from ply four onward that matched any earlier game. With the same fitting procedure and 64 new batches the mean absolute error fell from 238.59 to 236.89, a reduction of 0.71\% (95\% interval 0.39 to 1.03\%).

The first panel met all five prespecified comparisons. The stricter replication met four. Against a calibration using piece counts by type, the reduction in error there was 0.91 engine units $[-0.05,1.84]$. A post hoc summary of material on five files obtained by folding the board along its center recovered 83\% and 80\% of the gains over tactical calibration in the two panels.

\section{Reading the same first flight}\label{app:flying}

We gave each selection rule the same first flight and asked it to choose a controller for the remaining launches. The rules differed in which measurements they kept from that flight. We used the Level 2 simulator from \citet{lsydrone}. A drone traverses gates in the order 1, 2, 3, 4, 2. Horizontal offsets of gate centers become visible within 0.70 m. We evaluated normal operation, reversal of the reported offsets, and five extra 20 ms steps of command delay. The condition stayed fixed across launches. We changed two gate coordinates and one obstacle coordinate for the second panel and drew new starts. These panels test two layouts of one course family.

\paragraph{A fixed menu of repairs.}
The ordinary controller uses the reported gate offset. A second program reverses its sign. A third advances the state estimate by five steps and runs the trajectory clock at 0.96 times its usual rate. We specified the fault models and measures during development. For the range measure, compare the absolute deviation from 0.70 m at first sight using the reported and reversed offsets and average their difference over gates seen. For timing, subtract the correlation at lag three from that at lag seven between thrust and changes in vertical velocity, using frames 9 through 30. Figure~\ref{fig:flight} illustrates one flight in each condition requiring repair.

\paragraph{Estimating finishes over repeated launches.}
For each of 24 first-flight seeds per condition, find the three most similar flights made by the ordinary controller during development. We pool six development seeds from each of the three conditions and measure standardized Euclidean distance using only the measurements the rule retains. Select the controller that finished most often on these three cases, breaking ties in the order given above. The estimate for 16 launches adds the observed first completion to 15 times the selected controller's success rate on 32 independent evaluation seeds. Each panel has its own seeds. We resampled first-flight and evaluation seeds separately in pairs 10,000 times, weighting conditions equally and holding development data fixed.

The prespecified comparison against all nine measures tied on both panels. Against gate count and time, the two measures gained 2.00 completions $[0.95,3.13]$ and 1.47 $[0.67,2.38]$. The within-flight alternative could reverse offsets on seeing the gates and use timing evidence after 31 frames. That comparison gives it a chance to save the first flight itself.

\section{Checks during ordinary work}\label{app:checks}

A recommender shows one of three options and learns only whether the user clicked on the one shown. An option that used to attract few clicks can become the best choice while it is out of sight. We first require both programs to try an alternative every 24th display. This lets us vary which option they check while keeping the occasions for checking identical.

\paragraph{Simulation and update.}
For each of 512 seeds we permuted the option labels, observed 512 outcomes per option, and formed initial click rates with one added success and one added failure. Starting from this common history, each program made 3,072 displays. The environment either stayed fixed, raised one alternative's rate from 0.30 to 0.70, or lowered the old favorite from 0.50 to 0.10. The time, when applicable, was uniform over displays 769 to 1,792. Methods shared a potential outcome for each time and option. A program observed only the result of its own choice.

The periodic rules track four possibilities. Rates stay as estimated or a single rate changes by 0.40 in the specified direction, clipped to $[0.02,0.98]$. Before a choice, $1/4096$ of the weight still on stability moves equally to the three changes. Each observation updates the weights by its Bernoulli likelihood. The default maximizes the weighted mean click rate. For a check, compare each alternative with the default in each possibility, take the positive part of the improvement, and average with the current weights. The guided check takes the larger of the two values. The random control samples one of the two alternatives with equal probability.

\paragraph{Two clocks.}
Figure~\ref{fig:check} counts from the first display with a changed rate. Contact is the first display of the improved option. Recovery is the end of the first 32-display window in which at least 28 displays show that option. When recovery never occurs, we use the remaining horizon plus one (two random-check streams, zero guided). The first 1,200 displays are available for every stream. In the two earlier panels the mean times to recovery were 557 versus 404 and 545 versus 387 displays, respectively. Our paired replay isolates a delayed response to a click by conditioning on equal intervening choices and observations. This is a descriptive subset. Before imposing that condition, the guided rule returned to the option after 504 of 512 clicks and 206 of 512 misses in the paired replays.

\paragraph{What the schedule controls.}
Across the three conditions, weighted equally, the feedback-guided check saved 12.86 expected clicks $[10.97,14.78]$ against random targeting at the same times. Its mean loss relative to always choosing a current best option was 50.46, versus 34.41 for posterior sampling. The primary question in this final panel concerned timing. With eight checks per 192 displays, allowing early use of the quota saved $-0.95$ clicks $[-2.88,0.91]$ against even spacing and $0.73$ $[-1.28,2.77]$ against random spacing when both comparators checked the alternative with greatest predictive disagreement. The choice of target at a fixed interval is a separate comparison.

\section{Discovering a warning in planning traces}\label{app:planning}

Several vehicles must reach their destinations without colliding. The planner reserves a route for one vehicle at a time. A route that gets one vehicle home can leave a later vehicle with no way through. We tested whether the planner could recognize which vehicles needed to go first.

\paragraph{Where the initial order came from.}
Before developing the ordering rule, we recorded a difficulty we had met in pushing boxes, moving tiles and retrieving keys. Completing one part of a task could cut off access to the next. In one Boxoban position, even keeping two of the four targets occupied would have made the puzzle impossible to finish (Figure~\ref{fig:boxroute}). In a routing problem, a vehicle stays at its goal. To check access, we temporarily treated goal cells as walls and tested whether each vehicle could still reach a neighbor of its own goal. We restored the map, planned first for the vehicles at risk in decreasing order of route length, and then for the rest in increasing order.

We tested this order on 12 jobs from each of eight new Moving AI maps \citep{movingai2021,stern2019mapf}. Each method could promote the first vehicle that failed and retry, with a limit of four attempts and 240,000 node expansions per job. The access check, shortest routes first and promoting the same number of vehicles with the longest routes solved 89, 76 and 73 jobs on the first attempt. After retries the counts were 90, 88 and 82. The check took 100 planning attempts in total, compared with 129 for shortest routes first. Its net gain of two jobs came from one map.

\paragraph{Can a failed plan improve the next order?}

In a separate study, we gave two coding agents the same development traces from a prioritized path planner on Moving AI maps. Each vehicle reserves its route before the next one plans. The planner stops at the first failure. We set different questions for the two authors. One used traffic on two earlier jobs to propose a new initial order. The other examined the vehicles still waiting when planning stopped. Each proposed one rule. The horizon for a new job was four rounds and 240,000 node expansions in total.

On 300 jobs from held-out maps the traffic rule solved 52, versus 50 using average traffic and 198 for the existing ordering. The second rule could change the order only on a retry. It had no opportunity to act. All 102 failures of the existing order exhausted the budget. In a supplementary panel of 216 new jobs on familiar maps, 61 first failures left room to retry.

The second rule flagged a vehicle if it lacked an exit or had only a temporary one. Of 7,910 waiting vehicles, 69 were flagged. Holding earlier reservations fixed, we enumerated which vehicles could move or wait for four steps. Five of the six unable to do so were among the 69. Selecting the same number at random within strata matched on job, time of first intrusion and neighbor count would find 3.5 in expectation. Moving the flagged vehicles up the queue solved 138 jobs in four rounds. Shuffling the additional promotions solved the same 138. Promoting only the vehicle that had failed solved 137. The extra vehicle movements change other vehicles' constraints. Predicting a local blockage and choosing a repair have different tests.

\section{Reconstructing and repeating a controller edit}
\label{app:author}

In the two-hit stroke in Section~\ref{sec:author}, the robot first taps a puck, observes its motion and then aims the final strike. On long oblique shots the robot often tried to turn as far as the controller allowed and still missed. We compared giving the final strike more room to turn with easing the earlier tap. A separate experiment varied how much a coding agent could see of a shot when revising this controller.

\paragraph{Development sequence.}
Four corrections used the same motion data with different access to calibration. All succeeded on 193 of 200 starts. We compared repairs on archived shots longer than 76 cm with absolute corrected lateral direction between 0.38 and 0.448. Sixteen of these 89 starts also belonged to the 200, including all seven common failures. With the original tap, 57 of 62 misses reached the lateral limit. Increasing the longitudinal and lateral limits from 0.05 and 0.08 to 0.10 and 0.22 yielded three extra successes on net. Scaling both horizontal components of the tap by 0.88, 0.84 or 0.80 yielded 89 successes apiece with the original limits. Among these, 0.88 minimized mean terminal error (22.4 mm).

\paragraph{Which change mattered?}
Matching by table, seed and initial observation, we recovered the original tap paired with a fixed strike for 44 of the 89 starts after removing five duplicates. On these 44, reducing the tap raised successes from 11 to 43 with a fixed strike and from 18 to 44 with the learned correction. Both used 14\% command compensation and a 2\% increase in strike amplitude. This retrospective comparison isolates the tap on matched development starts. Fresh tables evaluate complete programs.

\paragraph{Independent submissions.}
Each submission consisted of two edits by a coding agent. The agent received outcomes alone, outcomes with trajectories, or both together with a description of the actuator. We randomly permuted the three conditions within each of six blocks of three independent submissions. We used Codex CLI 0.180.0 with its default model (reported as GPT-6.3-Astra) and medium reasoning effort. The second call received the original material, the first function and its execution results in a fresh context. Authors saw the relevant code of the version 8 controller. Everyone knew the original friction, its new range and the possibility of a change in actuation. The logs showed commands as sent. Only the simulator saw those actually applied. All 36 calls returned executable functions on the first attempt.

At each step the controller calls a Python function written by the coding agent. The function takes scalar inputs for phase, time, initial distance and direction, current and preceding commands, and positions of hand, puck and goal. It returns three commands clipped to $[-1,1]$. Functions use arithmetic, comparisons, conditionals and elementary operations with a limit of 700 syntax tree nodes. No state carries across shots. Trajectory feedback includes tap and strike steps, the first step after each, the last pre-action observation and signed endpoint errors. The second packet depends on the author's first edit. The comparison therefore covers both rounds.

Fresh tables independently draw friction uniformly in $[0.088,0.100]$ and command carryover uniformly in $[0.10,0.18]$. We use the first 24 qualifying starts on each of ten tables. Qualification requires distance above 66.5 cm and absolute corrected lateral component below 0.448. The original setting uses friction 0.100 and zero carryover, with 72 other qualifying starts. Both versions face the same hidden starts. The tuned reference uses 14\% compensation, a strike multiplier of 1.02 and a tap multiplier of 0.88 on the long oblique subset and 0.97 elsewhere. It had access to the earlier development study.

\paragraph{Comparison and diagnosis.}
Before collecting code we specified two contrasts of final scores, trajectories versus outcomes and adding a mechanism description to trajectories. For each contrast, conditional on the third assignment in each block, we enumerated all $2^6$ swaps and compared absolute mean differences. With six blocks the smallest possible two-sided probability is $2/64$, so even the most extreme outcome cannot cross 0.05 after Holm adjustment for two tests. This pilot estimates magnitudes on a common panel. Each condition has six independent submissions.

After inspecting the edits, we replayed the unmodified controller on the twelve development starts. At the first step of its final strike, we gave every function the same state and previous command. We compared the length of the clipped horizontal command vector to the length of the original. This query isolates what each function asks for at a common state. An edit to an earlier movement can change which state the robot actually reaches. The held-out scores come from executing each entire program. The shared-state comparison and the following reading of the edits are exploratory. In submission w08 the first edit scales the final strike using the angle and remaining distance. The second estimates travel from the reduction in distance to the goal. It clips the ratio $r$ of observed to predicted travel to $[0.78,1.32]$. On the first strike tick the edit multiplies the computed strike magnitude by $1+0.32(1-r)$ before limiting it. The comparison gives the robot a new use for a measurement it was already making.

We coded a progress check only if the edit estimated progress from the decrease in distance to the goal, compared it with expected progress and used the comparison to adjust the strike. Using the remaining distance alone did not qualify. A separate AI reader applied this criterion to all 36 functions in random order with file names replaced and assignments and scores withheld. It identified the same six edits, all second revisions in the outcome-only condition. The criterion was developed after we read the code.

\section{Scope of the comparison}

\begin{table}[t]
\centering
\caption{Which comparisons share observations? Rows with the same letter use the same evaluation panel. Sample sizes count independent units within each run. The two cache runs in B use separate blocks.}
\label{tab:units}
\small
\begin{tabular*}{\linewidth}{@{\extracolsep{\fill}}lll@{}}
\toprule
Panel & Comparison & Units\\
\midrule
Z & Controller edits & 18 submissions\\
A & Projected lookup, vote & 64 streams\\
B & One trial, four trials & 128 blocks\\
B & Updating the prior & 128 blocks\\
C & Known grouping, swaps & 2,000 blocks\\
D & Inferred clusters & 128 blocks\\
E & Erasure, shuffled links & 20 stations\\
F & Reassigning pushes & 32 stations\\
F & Payback, handoff & 32 stations\\
G & Switching under delay & 32 stations\\
H & Choosing a second shot & 36 tables\\
I & Pen routines, selector & 128 releases\\
J & Endpoint calibration & 16 tables\\
K & Contact localization & 24 pairs\\
L & Command timing & 24 releases\\
M & Updating clusters & 512 blocks\\
N & Shogi scores & 128 batches\\
O & Trial questions & 64 tables\\
P & Shogi replication & 64 batches\\
Q & Push response & 20 stations\\
R & Partial offsets & 16 panels\\
S & Post-contact choice & 128 releases\\
T & Changing strokes & 16 + 10 tables\\
U & Drone flights & 2 layouts, 24 + 32 seeds\\
V & Active checks & 512 streams per condition\\
W & Earlier stroke repair & 24 tables\\
X & Single-bit feedback & 6 conditions, 128 starts\\
Y & Path planning & 300 + 216 jobs\\
\bottomrule
\end{tabular*}
\end{table}

The \href{https://github.com/koriyoshi2041/heuristic-learning-experiments/blob/main/DATA.md}{data guide} links each row of Table~\ref{tab:units} to the corresponding records. The \href{https://github.com/koriyoshi2041/heuristic-learning-experiments/blob/main/EXPERIMENTS.md}{experiment index} lists the programs and analyses by research question.

Several questions can be answered by replaying the same decisions. To identify the independent evidence for each comparison, Table~\ref{tab:units} groups results by the jobs, sites or submissions on which they were measured. A new calculation on the same jobs keeps the original panel letter.

RPG uses simulated practice to revise a robot's skill library and system prompt \citep{wang2026rpg}. SimEX uses physical trials to correct its simulator and then tests candidate repairs in simulation \citep{hu2026simex}. EvoPolicyGym evaluates repeated edits to executable policies under a fixed interaction budget \citep{wang2026evogym}. Here the controllers and their old records are inputs to the comparison. We vary the information a selector extracts from those records and the new observations it receives. Exploration budgets count new executions. They exclude the work of writing the original controllers, obtaining the old archive and fitting the selector. Comparing the end-to-end cost of discovering these controllers would require charging those steps as well.

Our paired comparisons require an evaluator that can run the unchosen action on the same start. In these simulations that lets us attribute a gain to the assignment of actions while holding the action counts fixed. A physical robot would need repeated resets or a randomized choice across comparable jobs. The independent unit remains the site, workstation or table whenever its conditions are reused. Intervals over starts on a fixed panel, as in the distance study above, answer a narrower question about those conditions.

\paragraph{Which results use fresh evidence?}
Table~\ref{tab:units} identifies the evaluation panels behind the main contrasts. Selecting a key by replay and estimating how long it takes to recover the cost of exploratory pushes both use existing outcomes. The experiment outside the parity family uses newly generated histories. The conservative switch was designed after examining handoff losses on panel F and evaluated on G. The same 88 old jobs inform both. Their comparison asks how a particular archive and set of controllers perform on new workstations. Variation across training archives would require repeating the construction of the controllers and the collection of old jobs.

\paragraph{Reading the intervals.}
The bootstrap intervals summarize paired variation under the stated sampling designs. Horizons share observations, as do the three conditions in the clustering study. We report these intervals pointwise. In particular, the robust second-shot rule was a secondary comparison. Its positive interval and the primary comparison close to zero answer different questions about how the test is chosen.

\section{Decisions the author put into the program}
\label{app:edits}

In Section~\ref{sec:author}, a lighter tap left the robot room to aim again. A similar question guided our work on search, navigation and packing. After taking a promising step, what will still be possible? We selected successful edits that turned a question from development into a test the program can run for itself. Each comparison evaluates versions of our own programs on common inputs. The history experiments in the main text ask the further question of how a program uses its next observation.

\subsection{When a box should leave its target}

In Boxoban the player has to place every box on a target. The player can push a box but cannot pull it back. A push to the right requires room to stand on the left. Our first estimate of the work left matched boxes to distinct targets by Manhattan distance. We then computed distances by working backwards from each target, allowing a push only where the player would have room to stand. The estimate still assumed the player could always get from one side of a box to the other between pushes.

We added the player's reachable side to the reverse search for each box. We developed the estimates on 1,000 medium validation levels and ran weighted A* on all 3,332 hard levels \citep{guez2018levels}. At most 300 states could be expanded per level. Manhattan distance gave 789 solutions, reverse distances 2,161 and adding a check for deadlocks in two-by-two squares gave 2,304. Accounting for the reachable side raised the count to 2,713, gaining 430 levels and losing 21. The search charged one unit per push and weighted the distance estimate by three. Precomputation and time per expansion varied across versions.

We also tested a tempting restriction. Once a box reaches a target, should it stay there? Figure~\ref{fig:boxroute} shows a position from which every solution must move boxes off targets. We reran the final solver with a larger limit of 120,000 expansions per level. Locking each box as soon as it occupied a target allowed 805 solutions. Allowing the player to move it again gave all 3,332. Both runs used the same distance estimate. We introduced the lock for this comparison.

\subsection{Where to put down a key}

An agent in MiniGrid can carry one object at a time \citep{chevalier2023minigrid}. To move a ball away from a locked door it may have to put down the very key it needs to open the door. Our controller marked a key it had just put down as used. This stopped a loop in which it immediately picked the key up again. When the ball was out of the way, the mark still kept the agent from retrieving the key.

We kept the mark but let the controller reconsider a key when it could reach a matching lock. Before setting an object down, it also checked that it could still reach a square beside it. We changed the priority of key retrieval and allowed the empty-handed agent to clear a passage when it ran out of plans. The earlier controller already checked that placing an object preserved connections between open cells. The first three rows of Table~\ref{tab:keys} compare the earlier controller with the full revision.

\begin{table}[t]
\centering
\caption{Episodes completed out of 100 per task. The first three rows compare two MiniGrid controllers. In BabyAI the middle column adds planning for delivery and clearing obstacles. The final column also changes where objects are put down.}
\label{tab:keys}
\small
\setlength{\tabcolsep}{3pt}
\begin{tabular*}{\linewidth}{@{\extracolsep{\fill}}lrrr@{}}
\toprule
Task & Initial & Intermediate & Final\\
\midrule
MiniGrid & & & \\
ObstructedMaze-Full & 84 & --- & 100\\
BlockedUnlockPickup & 58 & --- & 100\\
KeyCorridorS6R3 & 100 & --- & 100\\
\midrule
BabyAI & & & \\
BossLevel & 82 & 99 & 100\\
BlockedUnlockPickup & 0 & 99 & 100\\
UnlockToUnlock & 92 & 98 & 100\\
GoToSeq & 100 & 100 & 100\\
KeyCorridorS6R3 & 100 & 100 & 100\\
PutNextLocal & 100 & 100 & 100\\
\bottomrule
\end{tabular*}
\end{table}

In BabyAI \citep{chevalier2019babyai} we kept the same parser for the task grammar. Before collecting an object, the second version looked for a delivery site and could clear obstacles. The third discouraged placements that blocked a door, undid the last move or closed the last approach to another object. The three versions completed 474, 596 and 600 of 600 episodes. Of the first 122 gains, 99 came from BlockedUnlockPickup. Every instruction in those 100 episodes was “pick up the box.” What changed was how the agent made its way to the box.

Both suites used MiniGrid 3.3.0. The program received a local $7\times7$ symbolic view, orientation and mission text. It built its own map. Each suite used 100 fresh seeds shared across its tasks and versions. The 600 BabyAI episodes contained 273 distinct instruction strings. We counted a positive environment reward as success. Both suites test the ability to clear a doorway.

\subsection{Which item has the fewest partners?}

The goal is to fit all items into as few bins as possible without exceeding the capacity of any bin. Our first program tried to fill each bin as tightly as it could, usually starting with a large item. In one development run, an item of size 34.7 ended up alone in a bin of capacity 100. Its potential partners had gone into earlier bins. We asked which items would be hardest to place if we used up their partners now.

Let $L$ be the total size divided by capacity, rounded up. The revised program looked for instances with exactly $3L$ items, total size equal to $L$ full bins and all item sizes at least a quarter and less than half a bin. Two items cannot fill a bin because each is smaller than half its capacity. With exactly $3L$ items, filling all $L$ bins therefore requires a triple summing to the capacity in every bin. The program enumerated triples, counted feasible triples per remaining copy of each size and tried the most constrained size first. Otherwise it reopened bins, favoring those with more space left, and repacked the items together.

\begin{table}[t]
\centering
\caption{Bin packing on 64 held-out instances per family. The bound is the sum of the individual volume bounds. The last column counts instances that attained their own bound.}
\label{tab:bins}
\small
\begin{tabular*}{\linewidth}{@{\extracolsep{\fill}}llrrr@{}}
\toprule
Family & Search & Bound & Bins & At $L$\\
\midrule
Uniform & Pairing & 12,022 & 12,105 & 21\\
Uniform & Repacking & 12,022 & 12,032 & 54\\
Triplet & Pairing & 4,960 & 5,000 & 24\\
Triplet & Triples & 4,960 & 4,960 & 64\\
\bottomrule
\end{tabular*}
\end{table}

We used the eight Falkenauer files in OR-Library \citep{falkenauer1996packing}, developing on the first four instances per file and testing on the remaining sixteen. We shuffled items within each instance. Both programs started with the same best-fit decreasing packing and targeted 85 ms of single-core search per instance, stopping early at $L$. The comparison program repeatedly tried new pairings. The two families exercised different branches of our program (Table~\ref{tab:bins}). Repacking used fewer bins on 39 uniform instances. Searching for triples did so on 40 triplet instances. The other 49 instances tied. The revision saved 113 bins out of 17,105.

\subsection{When to resume a full stride}

After a fall, a recovery routine helped our simulated quadruped stand up. It sometimes fell again as soon as it resumed its usual stride. On eight earlier runs we compared waiting longer with taking smaller steps. We scaled the gait commands by 0.65 for the first 15 updates and restored full amplitude over the next 25. The programmer set this schedule. The controller decided when to start walking from the orientation and angular velocity of the torso.

In the Control Suite quadruped run task \citep{tassa2020control}, we chose a fixed disturbance during development that readily overturned the robot. On 40 fresh starts we overrode all twelve motor commands for 0.8 s starting at 10 s. The three runs per start had identical poses through release. During the last two seconds, the mean upward component of the vertical torso axis had to exceed 0.8 and mean forward speed had to exceed 0.5 m/s. The original gait succeeded once. The recovery routine raised this to 38, and gentler first steps after recovery brought it to 40.

\section{Local tests of a learned rule}\label{app:audit}

\begin{table*}[t]
\centering
\caption{Comparisons used in the experiments. The last column gives a competing explanation for each result.}
\label{tab:test}
\small
\begin{tabularx}{\textwidth}{@{}p{.195\textwidth}XXX@{}}
\toprule
Decision under study & What we hold fixed & What we vary & Alternative explanation \\
\midrule
Repair a stroke & Same code, shots and two edits & What the programmer sees of each shot & More chances to edit \\
Group requests & Each input's scores and initial choice & Which scores come from the same source & Better scores for some inputs \\
Reuse a skill & Same new evidence and actions & Access to the old groups or to the old actions & Repeating or reversing the old actions \\
Change a push & Number of changes within each group & Which jobs get the new push & Using a better push more often \\
Measure a miss & Same shots, bits and scoring rule & Which distances the robot checks & More practice or an easier target \\
Test a solution & Same route, start and goal & What appears halfway along the route & Rejecting every altered picture \\
Check a recommendation & Number and timing of checks & Which option to try next & Checking more often \\
\bottomrule
\end{tabularx}
\end{table*}

Let $\pi_H(x)$ be the action a program chooses on input $x$ after history $H$. First verify that two histories $H_1,H_2$ give identical choices on every input in the test domain. Give both programs the same sequence of observations $e$ on inputs $S$. Record the untried inputs on which their choices now differ,
\[
 D(e)=\{x\notin S:\pi_{H_1,e}(x)\ne\pi_{H_2,e}(x)\}.
\]
Two programs can change the same number of choices and still have a large $D(e)$. To measure the consequences, execute both actions from the same starts.

We enumerate all inputs for the cache and check all initial directions in one pushing experiment. Other robot comparisons use samples of fresh starts. For each contrast, Table~\ref{tab:test} identifies the decision under study and the competing explanation the control addresses. Table~\ref{tab:units} gives the independent units. Where practice displaces work, we report both the score on fresh work after practice and the total delivered within a fixed budget.

\section{Developing and testing a stroke}\label{app:codes}

\paragraph{Motion model.}
In FetchSlide \citep{fetch,mujoco} a puck must finish less than 5 cm from the target at step 50. With command lag, the actuator applies a weighted average of the current and previous commands. We tried a direct strike and a tap followed by a strike from each of 384 long starts. At least one stroke hit the target on 130 starts. The programmer knew that the previous command had weight 0.10 to 0.18. A fixed correction at 0.14 hit 52 of 60 development targets. We used 1,600 runs to fit the effect of small changes in the last strike on the landing point. After the tap, the robot could use forward progress and lateral drift to adjust aim and force.

\paragraph{Choosing an edit.}
Four corrections missed the same seven of 200 development shots. All seven were long, oblique shots at the turning limit. On 89 archived starts of this kind, widening the limits raised hits from 27 to 30. Keeping the limits and reducing the tap by 12\% raised hits to 89 with the motion model and 81 with a fixed strike (Figure~\ref{fig:tappaths}). Appendix~\ref{app:author} gives the selection criteria, the overlap between panels and a matched comparison on 44 starts.

\paragraph{Complete controllers.}
On 16 fresh tables with different friction and lag, we used 96 long starts per table. Fixed compensation hit 1,409 of 1,536 targets. Adapting the strike during the shot hit 1,502. Estimating friction and lag with two extra shots per table gave 1,515 hits on the same starts, or 1,485 with 94 work shots per table. The calibrated controller recovered 837 of the 848 starts that defeated both old strokes and lost 10 starts that at least one old stroke could handle. These programs differ in several settings (Appendix~\ref{app:endpoint}).

\subsection{Feedback to the programmer}

Following work on feedback to coding agents in online text classification \citep{lee2026harness}, we varied the evidence given to the programmer. Codex CLI 0.180.0 reported GPT-6.3-Astra as its default model. We used medium reasoning effort. The original controller hit one of twelve long shots on three tables. All eleven misses fell short. Each of six randomized blocks contained one independent submission per condition. The programmer received starts and outcomes, those records plus trajectories and signed errors, or both plus the actuator description. We reran the first edit on the twelve starts, returned feedback of the assigned kind and requested a second edit. Appendix~\ref{app:author} specifies the model, inputs, code restrictions and randomization test.

We evaluated each edit from scratch on 240 long starts across ten new tables (Figure~\ref{fig:authors}). The original controller hit 47 targets. Mean success after the first and second edits was 1.6\% and 52.9\% with outcomes alone, 82.6\% and 95.1\% with trajectories, and 73.0\% and 89.3\% with the additional description. The weakest first edit with trajectories hit 156, compared with 150 for the best second edit with outcomes alone. Trajectories alone led in all six blocks after two edits. The two planned contrasts were $+42.2$ and $-5.8$ percentage points, each with Holm-adjusted $p=0.0625$.

At the original controller's twelve pre-strike states, all six first edits based on outcomes alone reduced the horizontal command at every state. All twelve with trajectories increased it. The former missed all twelve development shots. Their second edits all compared observed and expected progress to adjust the strike. None of the twelve second edits with trajectories did so. We identified this check after reading the code. On 72 other starts at the original table setting, the original scored 84.7\% and the three groups of final programs averaged 84.3\%, 84.5\% and 72.0\%, respectively. The 84.5\% hides 49 gains and 50 losses across six submissions.

\section{How a trial changes cache decisions}\label{app:cachedata}

\begin{figure*}[t]
\centering
\includegraphics[width=\linewidth]{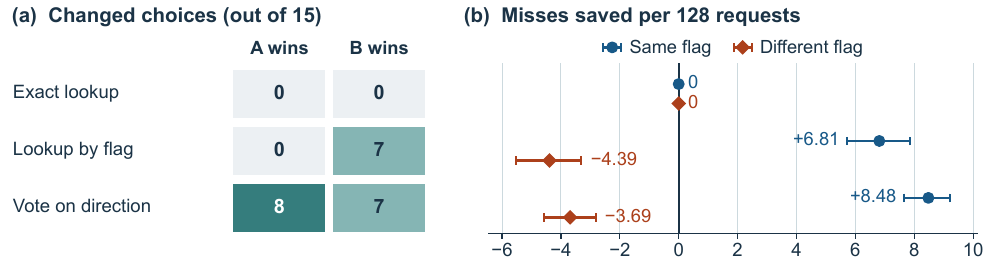}
\caption{A win for A and a win for B distinguish three ways of learning. (a) The cells count changes on the other 15 inputs after one trial. (b) After four trials we score the twelve untried inputs. Exact lookup defaults to A on every one of them. Points show savings against A with paired 95\% intervals over 64 streams. Blue pools the two directions of a still useful flag. Orange shows what happens when a different flag matters.}
\label{fig:reach}
\end{figure*}

\paragraph{The first trial.}
A cache holding 16 pages chooses one admission policy for each batch of 128 requests. A admits every fetched page. B admits a page only if it appeared among the preceding 32 requests. The learner sees four binary flags $(p,q,r,s)$ before choosing. In a paired trial both policies face the same batch and the learner sees both miss counts. Appendix~\ref{app:cross} gives the generator.

We ran six independent coding sessions. In three, the coding agent saw historical totals alone. For the other three the coding agent also knew that $r$ once predicted the winner. All six programs initially chose A on all 16 inputs. At $(0,1,0,0)$, A incurred 80 misses and B incurred 128. One program written with the cue kept A there and switched to B on every input with $r=1$.

We replayed 96 possible first trials for each program, resetting it before each replay. All six chose the observed winner on the tested input. The remaining choices revealed what the authors had done with the clue. On the 54 trials that A won, the three programs written from totals alone left every choice intact. The other three changed an average of 8.00, 7.00 and 1.83 choices respectively, all on inputs with the opposite value of $r$.

On the 42 trials that B won, the first three programs also switched to B on 10, 4 and 10 untried inputs, respectively. They counted how many bits differed from the tested input. All three programs written with the clue switched on the seven other inputs with the same value of $r$. One switched on an additional input. The replays describe the behavior of three programs per condition.

\paragraph{A single change to storage.}
A program written by Qwen3-4B used a separate entry for each input. It chose A for an empty entry and otherwise minimized mean misses, breaking ties in favor of B. After four paired trials it recalled all four winners and defaulted to A on all twelve untried inputs. We zeroed the other three flags on both storage and retrieval. We averaged 32 relabelings per stream, weighted the two orientations equally and resampled 64 independent streams.

When the flag still predicted the winner, this edit reduced misses on untried inputs from 72.03 to 65.21 per 128 requests. The paired saving was 6.81 with a 95\% interval of $[5.72,7.85]$. When a different flag predicted the winner, the program shared scores between the wrong inputs. The same edit then cost 4.39 misses $[3.30,5.52]$.

A third rule treated a vote for one policy in one group as a vote for the other policy in the other group. It averaged 63.55 misses when the flag remained relevant. After a first win for A, exact lookup, lookup by flag and voting changed 0, 0 and 8 of the remaining 15 choices. After B won, they changed 0, 7 and 7 (Figure~\ref{fig:reach}).

\subsection{Changing the history while preserving every score}

\begin{figure*}[t]
\centering
\includegraphics[width=\linewidth]{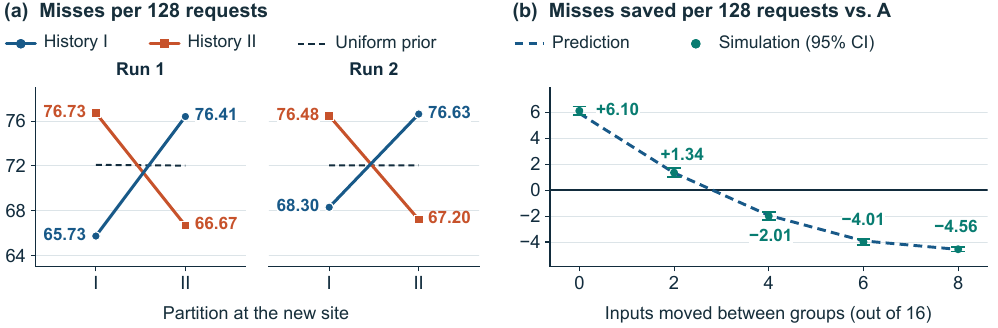}
\caption{Which history helps depends on the grouping at the new site. (a) Each history does better where its partition holds. The grey line gives equal prior weight to all 15 partitions. Each run averages 128 blocks. (b) We supply the old partition and exchange inputs between groups. Dashes connect predictions from Eq.~\ref{eq:gain}. Points show means and 95\% intervals from 2,000 independent blocks.}
\label{fig:cacheplot}
\end{figure*}

Each site supplies requests for all 16 inputs. A persistent batch reuses a working set of pages across the batch, whereas a changing batch replaces it every 32 requests. Each history contains eight pairs of sites. At each input within a pair, one site supplies a persistent batch and the other a changing batch, using independent request seeds. Each policy wins eight times per input. In history I, one group receives persistent batches with probability 0.85 and the other with probability 0.15 at a given site. Its partner has complementary outcomes. For history II we exchange the two records wherever a second partition changes the input's group (Figure~\ref{fig:thread}). The control makes each exchange by an independent fair coin flip. We fit a partition by likelihood over 15 nonempty subsets of the flags. Each subset divides inputs by whether an odd or even number of selected flags are on. Four bits identify the retained subset.

At a fresh site either group is equally likely to favor B. Every candidate partition therefore gives the same likelihood to the first result. The trial informs the learner about direction while preserving its odds on the partitions. Choosing B saves about 32 misses on a persistent batch and costs about 48 on a changing one. Both copies initially choose A everywhere because persistence has probability 0.50, below the break-even level of about 0.60. After a trial each predicts the observed winner in the tested group and the other winner outside it. When A wins, each switches eight choices to B. Four switches coincide, leaving eight disagreements. Both partitions were recovered in every block of two runs of 128 independent blocks. Each block includes both archives and both types of test site (Table~\ref{tab:cross}).

We scored each choice on 16 fresh batches per untried input (Figure~\ref{fig:cacheplot}a). Where the grouping from I held, using I in place of II saved 10.99 $[9.11,12.64]$ and 8.17 $[5.90,10.26]$ misses per batch in the two runs. Where the grouping from II held, the same change cost 9.74 and 9.43 misses. We obtained 95\% intervals by resampling whole paired blocks 4,000 times.

Against a uniform prior on sites following I, history I saved 6.36 and 3.73 misses and II cost 4.63 and 4.44. A second comparison used the joint variation of scores across tasks \citep{kemp2010causal,lin2026empirical} to predict outcomes at untried inputs \citep{kim2017scorespace,wang2018metabo}. We fitted a covariance predictor to the differences in misses across 16 independent sites, shrinking the covariance 25\% toward its diagonal. Relative to shuffling each input's column independently, preserving the rows saved 6.35 and 5.65 misses when the grouping persisted and cost 1.51 and 1.35 after a change.

\paragraph{Selecting the lookup key.}
At each of 16 old sites we evaluated the full key and the 15 one-bit keys on all 1,820 splits into four trials and twelve untried inputs. We fixed the lowest-cost key before testing it at a new site. The two archives always selected their respective partitions. Random swaps favored the full key in 117 of 128 blocks in the first run and 122 in the second.

We then tested each key at new sites of both kinds, reusing the blocks from the one-trial experiment. We marked whether a key matched the site only when analyzing the results. For each of the twelve untried inputs we scored 16 fresh batches, giving the two site types equal weight within a block (Figure~\ref{fig:keyplot}). Compared with exact lookup, a matching key saved 6.14 $[5.29,6.94]$ and 6.79 $[5.99,7.53]$ misses in the two runs. A mismatch cost 4.27 and 4.25. With one archive of 16 independent sites and equal weight on persistence and change, savings were 0.91 and 1.19.

In 128 fresh blocks excluding all 15 parity partitions, clustering saved 6.14 misses relative to exact lookup when groups persisted, and 5.92 when their preferred actions reversed. Exchanging half the membership cost 4.40. Table~\ref{tab:induced} compares clustering with covariance prediction on these same sites.

\subsection{The value of a single observation}

Draw distinct inputs $i,j$ uniformly. Let $g,h$ denote the old and new partitions, assigning each input a sign in $\{-1,+1\}$. After observing the winner $y_i$, the learner chooses B at $j$ if $y_i g_i g_j=+1$. Let $R$ be the mean of $g_i g_j h_i h_j$ over distinct pairs. This product is positive when both partitions agree on whether the two inputs belong together.

At a new site, a random sign $z$ determines which group tends to favor B. Either sign is equally likely. For the observed winner $y_i$ ($+1$ for B, $-1$ for A), $\mathbb{E}[y_i\mid z]=\rho z h_i$, where $\rho=0.70$ is the difference between the two probabilities of a persistent batch, $0.85-0.15$. Let $\mu_+$ and $\mu_-$ be the mean savings from choosing B over A, measured in misses, for persistent and changing workloads respectively. Relative to always choosing A, the expected saving at $j$ is
\begin{align}
G &= \frac{\mu_+ + \mu_-}{4}
 + \frac{\mu_+ - \mu_-}{4}\,\rho^2 R ,\label{eq:gain}\\
R &= \frac{(\sum_{i=1}^{16}g_i h_i)^2-16}{16\cdot15} .\nonumber
\end{align}

The first term is what we would save by switching to B half the time at random. It is negative here because a mistaken switch costs more than a correct switch saves. The second term is the benefit of directing those switches using the trial at $i$. Its sign depends on $R$. Even when the groups are right, the batch we see at $i$ can be atypical and so can the batch we must serve at $j$. Each source of noise contributes a factor of $\rho$, hence $\rho^2$. With symmetric payoffs ($\mu_+=-\mu_-$), the first term vanishes and any positive $R$ helps for $\mu_+>0$.

To derive the expression, multiply the indicator $(1+y_i g_i g_j)/2$ for choosing B by the realized saving from B on a fresh batch at $j$. The batches are independent given $z$. Averaging over the two signs cancels the terms linear in $z$. In the remaining interaction, $g_i h_i g_j h_j$ is $+1$ when the two groupings agree about the pair and $-1$ when they disagree. Its average over distinct pairs gives $R$.

Reversing all signs of $h$ leaves both terms intact. With the costs in this simulator, moving four of the sixteen inputs makes the expected saving negative. We estimated $\mu_+$ and $\mu_-$ on 2,048 separate request seeds and tested the prediction in 2,000 new blocks, pairing both directions within each block (Figure~\ref{fig:cacheplot}b). When 14 inputs stayed in their old groups, one trial saved 1.34 misses per untried batch. When 12 stayed, it cost 2.01. The crossover depends on the cost of a wrong decision and how much a single trial reveals.

\begin{figure*}[t]
\centering
\includegraphics[width=\linewidth]{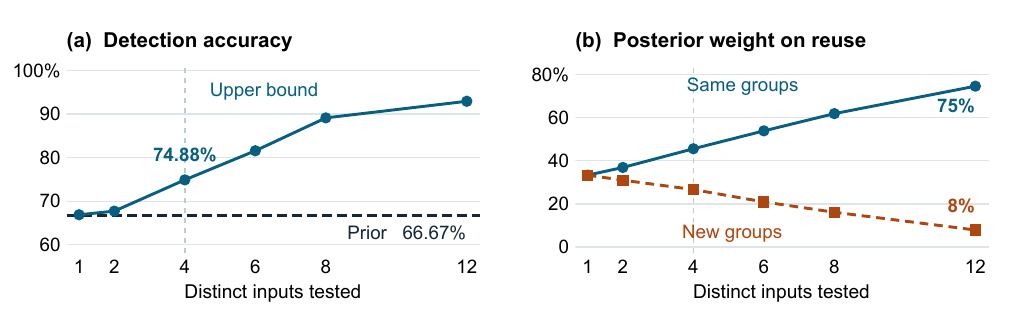}
\caption{How soon can a learner tell whether to share evidence? (a) An upper bound on identifying whether the old grouping holds, given the true old groups, the correct prior of $2/3$ and a free choice of distinct test inputs. (b) Mean posterior weight on reuse for a learner that infers the old groups and starts at $1/3$. Each of 512 histories supplies both conditions. Preservation averages the original and reversed directions. The panels measure different quantities.}
\label{fig:diagnosis}
\end{figure*}

\paragraph{Updating the partition.}
With 15 candidates, the revisable learner put 0.75 on I and split the rest equally. After eight paired trials in the second run, keeping I fixed, updating these weights and updating from a uniform prior gave 75.98, 71.03 and 68.49 misses per untried batch on sites following II. On sites following I the costs were 62.35, 63.33 and 68.41 (Figure~\ref{fig:adaptplot}).

For groups learned by clustering, an observer given the true old groups, a reuse probability of $2/3$ and the reassignment procedure can diagnose reuse with at most 74.88\% accuracy after choosing four distinct trials adaptively (Figure~\ref{fig:diagnosis}a, Appendix~\ref{app:groups}). Always predicting reuse gives 66.67\%.

We tested the consequences for action on 512 fresh history blocks. Two judgments could go wrong. The program might have assigned an input to the wrong group in the first place, or the groups might have changed at the new site. After four paired trials on sites where the groups survived, looking up scores in fixed clusters cost 66.94 misses per batch. A program that estimated how likely each input was to belong to each group reduced this to 63.35. Also allowing the grouping to change at its true frequency gave 63.38. On sites where the groups changed, the latter two programs averaged 75.67 and 75.66 misses. With four trials, allowing for a change at the true rate had little effect in either condition.

A more cautious starting point changed the tradeoff. Lowering the prior probability of reuse from $2/3$ to $1/3$ reduced misses on regrouped sites to 73.46 and raised them on the other sites to 65.73. With more trials this conservative learner began to distinguish the two cases. By trial twelve its mean posterior probability of reuse reached 75\% where the groups held and 8\% where they broke (Figure~\ref{fig:diagnosis}b).

\begin{table*}[t]
\centering
\small
\caption{Learning during ordinary work. Mean misses per batch of 128 requests over all 64 jobs at a new site, including early mistakes. Lower is better. Each of 512 history blocks contributes to each condition. The final column weights the three conditions equally. Extra executions in the last row are charged to the same 64 jobs.}
\label{tab:ordinary}
\begin{tabular*}{\textwidth}{@{\extracolsep{\fill}}lrrrr@{}}
\toprule
Method & Same & Reversed & Regrouped & Mean \\
\midrule
Always A & 72.04 & 72.04 & 72.06 & 72.05 \\
Use only this input's results & 67.00 & 67.02 & 67.07 & 67.03 \\
Keep the old clusters & 63.68 & 63.65 & 74.10 & 67.14 \\
Learn new groups from scratch & 66.74 & 66.87 & 66.89 & 66.83 \\
Update a covariance estimate & 64.55 & 64.62 & 68.19 & 65.79 \\
Revise sharing, prior matched to the mixture & 62.61 & 62.70 & 67.51 & 64.27 \\
Revise sharing, conservative prior & 62.98 & 63.09 & 67.16 & 64.41 \\
Freeze the conservative rule after four jobs & 65.99 & 66.21 & 72.36 & 68.19 \\
Run both policies on the first four jobs & 68.26 & 68.15 & 72.07 & 69.50 \\
\bottomrule
\end{tabular*}
\end{table*}

\paragraph{Feedback during work.}
We learned a threshold for each policy from old batches with both scores. It let the cache infer the winner from the miss count of the policy it used. At each site, we randomly reordered all 16 inputs on each of four passes. The two batch types had well separated miss counts. The conservative learner inferred the wrong winner on 0.31\% of jobs.

Keeping separate records for each input saved 5.02 misses per job relative to always choosing A (Table~\ref{tab:ordinary}). The conservative learner saved a further 2.62 $[2.56,2.68]$. To isolate the value of the old grouping, we gave both programs in a separate comparison the same thresholds for reading feedback and the ability to learn a new split into groups of eight. One began with uniform weights over splits. The conservative learner reserved one third of its initial weight for the old grouping, divided equally between its two orientations.

Giving the old grouping this weight saved 2.42 misses per job $[2.37,2.48]$ across the three equally weighted conditions. It saved 3.77 $[3.69,3.85]$ when the groups survived, averaging over both orientations, and cost 0.27 $[0.21,0.33]$ after regrouping. These additional contrasts use paired 95\% bootstrap intervals over 512 history blocks (4,000 draws). On regrouped sites, the conservative learner averaged 67.16 misses if it kept updating and 72.36 if it stopped after four jobs.

\subsection{Histories with identical pairwise counts}

\begin{table}[t]
\centering
\caption{Two archives of winners. Each row represents one site. A wins twice in each column. Any two columns contain all four pairs of outcomes. Matching the rows on $X$ and $Y$ reveals opposite winners at $Z$.}
\label{tab:xyz}
\begin{tabular*}{.92\linewidth}{@{\extracolsep{\fill}}cccccc@{}}
\toprule
\multicolumn{3}{c}{Archive I} & \multicolumn{3}{c}{Archive II} \\
$X$ & $Y$ & $Z$ & $X$ & $Y$ & $Z$ \\
\midrule
A & A & \textbf{B} & A & A & \textbf{A}\\
A & B & \textbf{A} & A & B & \textbf{B}\\
B & A & \textbf{A} & B & A & \textbf{B}\\
B & B & \textbf{B} & B & B & \textbf{A}\\
\bottomrule
\end{tabular*}
\end{table}

In Table~\ref{tab:xyz} the winner signs at $X,Y,Z$ satisfy $z=xy$ in archive I and $z=-xy$ in II. Each input has two request traces, one for each winner, each used twice. Every pair of inputs thus has the same joint distribution of full traces in both archives. At a new site, draw one row uniformly and flip each outcome independently with probability 0.15. The two models agree before feedback and after every first observation. If A wins at both $X$ and $Y$, the probability of a B win at $Z$ is 0.6715 under I and 0.3285 under II. Only the former exceeds 0.60 (Figure~\ref{fig:secondlesson}). All orders give opposite choices on the third input.

We ran two independent sets of 6,144 new sites, balancing the underlying rows, the two relations and all six orders. Our comparison was a maximum-entropy model that retained all pairwise counts. It saw the same counts in both archives and averaged 72.00 and 72.14 misses per batch on the third input. Using the full archive brought the two means down to 69.26 and 69.16 when the relation held and raised them to 82.52 and 83.53 when it reversed.

\section{Reusing a rule for pushing}\label{app:stationdata}

\begin{figure*}[t]
\centering
\includegraphics[width=\linewidth]{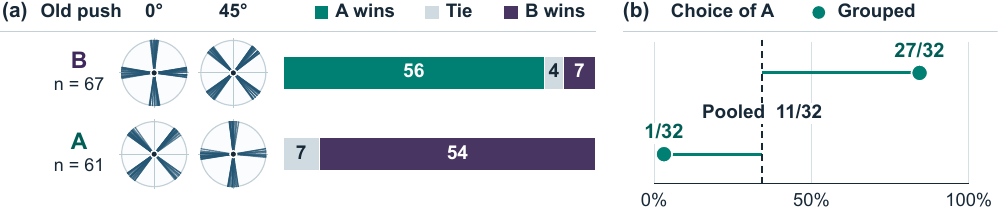}
\caption{(a) The same 128 held-out jobs as in Figure~\ref{fig:formation}b, grouped by the old controller's choice of direct (A) or axis-aligned (B) push. Spokes show goal directions before and after rotation. Bars give win and tie counts at $45^\circ$. (b) Each of 32 feedback sets compares both pushes on four jobs. Learners choose A if it earns more steps on target. The dots give the frequency of choosing A after summing scores within each old group. Pooling all four jobs gives a common frequency (dashed line). Mean steps on target out of 50 were 15.14 with the old controller, 22.70 with pooling and 27.97 with grouping.}
\label{fig:reusepush}
\end{figure*}

In FetchPush \citep{fetch,mujoco} a robot has 50 steps to push a block to a goal. It earns one point for each step the block spends within 5 cm of the goal. Reaching the goal early leaves more time to score, provided the block stays there. The robot can push straight toward the goal (A) or move the block along one axis at a time (B). For B, a change of axis means lifting the gripper and approaching another face of the block.

\paragraph{Learning a split.}
Before seeing scores, a coding agent proposed features describing position, push length, the two components of the push and their relative lengths. For each feature we split at a threshold and predicted the mean difference between A and B on each side. In eight-fold cross-validation on 88 archived pairs, two features tied for the smallest error. The smaller absolute component of the unit direction vector gave a threshold of 0.521585, or $31.44^\circ$ from the nearest axis. The ratio of shorter to longer leg gave an equivalent split.

The rule fitted on the 88 jobs chose B near an axis and A nearer a diagonal. On the 64 held-out jobs, B gained 16.53 steps over A near an axis, while A gained 9.38 over B on the diagonal side (Figure~\ref{fig:formation}).

In a retrospective check, either feature won in 254 of 256 draws of 66 pairs from the 88. After random reassignment of all 88 outcomes, either won in 16 of 256 draws. An expression search recovered an equivalent split when allowed the absolute value of a product.

\paragraph{Keeping the groups.}
We rotated physical starts and goals together by $45^\circ$ while leaving the block orientation, job descriptions and controllers unchanged. Both selectors initially chose B everywhere. Each received 32 separate sets of feedback, each set giving both scores on four jobs. They switched to A if its summed advantage was positive, either pooling all four jobs or summing separately by the old choice. On 128 held-out jobs concentrated near eight directions, the old controller, pooling and grouping gave 15.14, 22.70 and 27.97 steps (Figure~\ref{fig:reusepush}). Grouping gained 5.28 $[3.92,6.68]$ over pooling. Grouping by the old action and using the angle test gave identical choices.

A rule restricted to following or reversing every old choice reached 28.60 steps. At $22.5^\circ$ both groups favored B and the same rule reached 14.37, versus 22.11 for grouping and 22.38 for pooling. On random starts with reported coordinates rotated by $45^\circ$, grouping gained 0.26 over pooling and the interval included zero.

The four paired trials cost eight executions. Alternating the two pushes across eight distinct jobs and calibrating with old scores gave 28.10 steps after learning. A faster axis-aligned push that brakes near the goal (C) scored 27.35 without trials. Following the practice of including learning costs \citep{zintgraf2020varibad}, we added the eight actual scores to sixteen times the held-out mean and divided by 24. The paired and alternating programs then scored 26.24 and 26.49.

\subsection{Inferring a new boundary}

At 20 workstations we drew one rotation per station uniformly over a full turn and used ordinary simulator resets. The selector saw the original job description and the score of its chosen push. The controller saw physical coordinates. A periodic regression on the 88 pairs chose four cycles per turn among frequencies one through eight by leaving out one pair at a time. A had positive fitted advantage within $14.4^\circ$ of $44.95^\circ$ modulo $90^\circ$. We gave equal weight to 32 rotations of this split, its inverse and two constant assignments. After updating weights from past scores, we chose A when the weight favoring A exceeded $15.09/(15.09+8.10)$, about 0.651.

At each station the robot completed eight independent sequences of eight jobs, alternating B and A in that order. After each sequence we evaluated its choices on the same 64 held-out starts at that station. Our primary comparison included the eight jobs and used the held-out mean to estimate the next sixteen.

We let the boundary move in two stages. A program restricted to the original split, its inverse and the two constant assignments averaged 20.32 steps per job. We first let it use all 35 hypotheses to interpret the scores, while still requiring it to choose one action for each old group. Its mean rose to 21.15. We then let it choose separately for jobs within an old group. The mean rose to 21.67, a further 0.52 steps $[0.26,0.77]$. The total gain over the restricted rule was 1.35 $[0.86,1.84]$. A program that predicted scores directly from nearby directions and lengths, smoothing continuously across jobs, gained another 0.30 $[0.14,0.46]$ with the same feedback.

\paragraph{Erasing a result.}
After the initial push with B, the program still chose B at every angle in 153 of 160 sequences. In these sequences we erased that score in one copy and gave both copies the same second result from A. They then disagreed in 33 sequences, on 122 of 9,792 decisions. Retaining the first score gained 0.021 steps per job $[-0.032,0.071]$.

\paragraph{Reassigning actions.}
Within each arc between candidate boundaries we independently permuted the 35 hypothesis labels. This preserved initial votes and the local response to one score. Replaying eight jobs and averaging 16 shuffles before resampling stations gave a disagreement rate of 21.45\%. Preserving the links gained 1.51 steps per later job $[1.20,1.79]$ and raised use of A from 7.94\% to 19.36\%.

At 32 new stations we grouped each sequence's 64 held-out starts by old choice and initial votes for A. Within each group we preserved the number of direct pushes. Assigning them uniformly gave 21.98 steps against the learner's 23.80. The paired gain was positive at all 32 stations, averaging 1.83 $[1.54,2.13]$ over 20,000 station resamples (Figure~\ref{fig:pushplot}a). Reflecting the boundary shift about its old angular center preserved angular coverage and cost 3.06 steps $[2.40,3.73]$.

Over a 24-job horizon, we used C for the first eight jobs and estimated scores continuously from past jobs with nearby directions and lengths. The program weighted possible rotations by how well they predicted the eight scores from C, then chose among all three pushes. Relative to continuing with C, the robot gained 0.19 steps on target per job $[0.10,0.29]$. But a block can reach the goal early and slide away before the next operation. We therefore also counted successful handoffs, which require the block to be on target at the final step. Handoff success fell from 98.86\% to 97.52\%, declining at all 32 stations (Figure~\ref{fig:pushdetail}).

We then allowed the program to switch away from C only on pushes of at least 10 cm with a predicted gain of at least 2.5 steps. At 32 further stations the gain shrank to 0.066 steps. Handoff success fell by 0.195 percentage points, within a prespecified tolerance of 0.5 points. Delaying every command by 40 ms erased the mean gain and put the lower confidence limit for handoff below tolerance (Appendix~\ref{app:delay}).

We then used the initial lift of the hand to detect delay on each job at 20 new stations. Weighting ordinary timing and 40 ms delay equally, the robot compensated on 480 of 960 jobs and completed 949 handoffs. Reversing which response triggered compensation kept the count fixed and reduced handoffs to 281. The tuned fixed controller completed 937 (Appendix~\ref{app:delay}).

\section{What the learner can observe}\label{app:sensingdata}

\paragraph{Separating two contacts.}
In the pen simulator \citep{wang2026pen,weng2026pen}, doubling hand friction altered contact with the pen and between fingers. We separated these changes on sixteen development releases. With only pen friction doubled, a selector reading joint angles at 180 ms kept the original routine on all sixteen and lost sustained rotation on every release. Changing only finger friction prompted fourteen switches, even though the original routine sustained rotation on fifteen releases (Figure~\ref{fig:penplot}).

We then held finger friction fixed and chose the continuation at 560 ms from the difference between joint motion with and without the pen. With ordinary and doubled pen friction, the original routine passed the full minute on 109 and 0 of 128 releases, the revised one on 97 and 26, and the selector on 108 and 23. At high friction only three more releases could be saved by changing the choice. Both routines failed on 102 (Appendix~\ref{app:pen}).

\paragraph{Learning from flight.}
A gate sensor could reverse the sign of its offset, or a command could arrive 100 ms late. The fault persisted across launches. With delay, slowing down gave zero finishes on six development starts. A linear model fitted on 32 normal flights predicted the state five steps ahead. Using that state at reduced speed gave four finishes on the six starts and 17 and 16 on two further sets of 32 starts. Slowing down alone gave zero on both sets.

We retained two measurements from the first flight. One compared the reported and reversed offsets at first sight against the 70 cm detection radius. The other compared thrust correlations with changes in vertical velocity at lags of three and seven frames (Figure~\ref{fig:flight}). We selected the controller with the most finishes on the three nearest archived flights. Over 16 launches, replacing gate count and time by these two measurements raised expected finishes from 10.99 to 12.99 and, on a modified course, from 10.72 to 12.19. All nine measurements gave the same choices. Repair during flight yielded 13.67 and 12.17 (Appendix~\ref{app:flying}).

\paragraph{Seeking contact.}
In 24 paired scenes the gripper's position error either extended to the cube or affected only the gripper. The first 44 observation frames matched within each pair. After a 2.95 s probe, resistance at the edge told the robot where to grasp the cube. It completed both turns in all 24 pairs. Using the corrected position, the reported position or the midpoint after the same probe completed both turns in zero, one and two pairs, respectively (Table~\ref{tab:touch}, Appendix~\ref{app:cube}).

\paragraph{Checking an intermediate observation.}
In a public ARC puzzle \citep{chollet2019,chollet2025arc}, demonstrations recorded an arrow after every two, one or five visits to dots. A collaborator identified the intervals. The revised solver reconstructed each intermediate picture at that interval. Reversing the arrow in the second picture left the original solver's answer intact. The revised solver detected an inconsistency with the route (Figure~\ref{fig:arrow}).

\begin{figure*}[t]
\centering
\includegraphics[width=\linewidth]{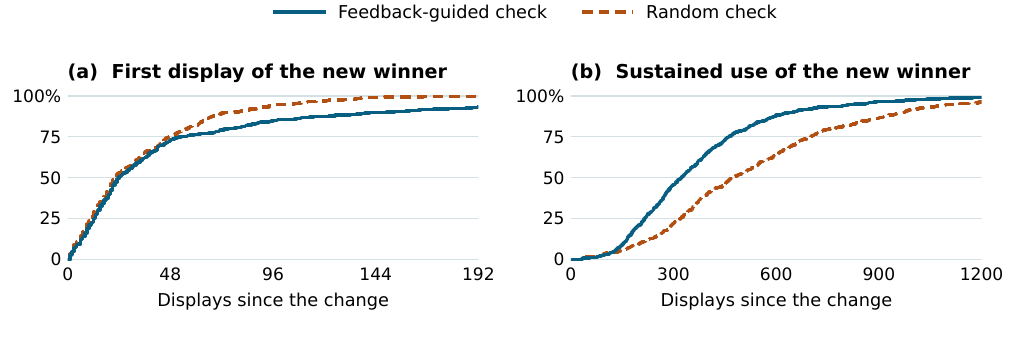}
\caption{An earlier first encounter can coexist with a later recovery. Each curve gives the fraction of 512 simulated streams reaching a milestone by the indicated display. Both policies check an alternative every 24 displays. (a) A random check reaches the new winner earlier on average. (b) Choosing whom to check from past clicks leads to earlier sustained use, defined as 28 or more displays of the winner in a window of 32. The time scales differ. All streams were observed through both plotted horizons.}
\label{fig:check}
\end{figure*}

\subsection{Questions a practice shot can answer}

We tried both strokes from a common start and estimated a separate shift in range for each. On 16 tables, including both practice shots in the 96 slots per table, this gave 984 hits against 917 for the fixed rule, a gain of 4.36 percentage points $[2.93,5.73]$. Both trials missed on 15 tables. Calibration beat the fixed rule on 14 of those 15 (Figure~\ref{fig:endpoint}).

Using these tables and 24 earlier ones, we selected two radii for recording one bit per practice shot. The direct strike used 10 cm and the two-hit stroke 8.5 cm. The scoring radius stayed at 5 cm. Among 64 new tables, both shots missed on 58. A single map on the 80-cell grid, chosen in hindsight for those 58 tables, could hit at most 3,660 of $58\times94$ work targets. Recording only success gave 3,629. The learned bits separated four groups of tables and gave 3,888 (Figure~\ref{fig:questions}).

Across all 64 tables, counting practice against the budget, the robot scored 4,363 times in 6,144 slots with the learned radii and 4,113 times with success alone. The gain was 4.07 percentage points $[2.83,5.34]$. A fixed map trained on all 40 past tables and given all 96 slots for work scored 4,087. Recording whether each stroke traveled farther or less far than on the reference table gave 4,089.

Letting the success rule select its practice start from 32 candidates raised its total to 4,280. Relearning the radii at this start yielded 4,316. The advantage of the learned radii fell by 3.48 points $[1.71,5.31]$ to 0.59 $[-0.81,2.12]$. Keeping both endpoint coordinates at the original start yielded 4,439. Table~\ref{tab:bits} gives the comparisons on the original start. Appendix~\ref{app:onebit} analyzes a separate single-shot experiment.

\subsection{Which option to check next}

In a bandit with local changes \citep{alami2023change}, one option improved from 0.30 to 0.70 while the favorite stayed at 0.50. Both programs showed their current favorite 23 times out of 24. On the remaining display they chose another option uniformly or by expected positive advantage (Appendix~\ref{app:checks}). Each stream was replayed with and without the improvement using shared random numbers. We selected pairs in which the first difference in feedback occurred at a scheduled check and the next 23 choices and outcomes matched.

For the program guided by feedback, 491 pairs qualified. The copy that received a click returned to the same option in 490 pairs. The copy that received no click returned in 190. In 300 pairs only the copy that saw a click returned (Figure~\ref{fig:nextcheck}). With random checks, both copies returned in exactly the same 230 of 479 eligible pairs. The first visible consequence of the click was which question the program asked next.

On all 512 streams with a hidden improvement, random and guided checks first encountered the new winner after 34 and 55 displays on average. Reaching 28 displays of the winner in a window of 32 took 540 and 372 displays, respectively (Figure~\ref{fig:check}). When the favorite deteriorated instead, guided checks lost 6.27 more expected clicks than random checks.

\begin{figure*}[t]
\centering
\includegraphics[width=\linewidth]{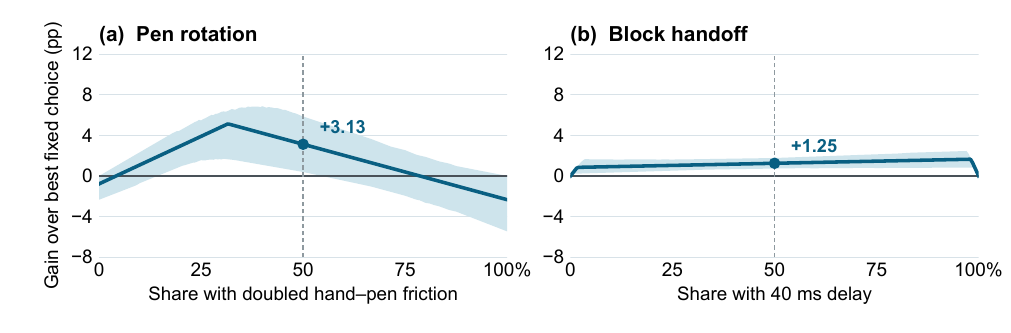}
\caption{Which mixtures favor a choice based on feedback? We reweight the observed conditions, keeping each policy frozen. For each mix, the reference is the best fixed choice on that mix. (a) The two continuations for the pen. (b) No compensation, one-step compensation or a separately tuned fixed push. Dots mark equal weighting. Shading gives pointwise 95\% bootstrap intervals, resampling the 128 releases or the 20 stations in pairs across methods and conditions and reselecting the best fixed choice in each of 20,000 draws.}
\label{fig:mix}
\end{figure*}

\subsection{Time, frequency and available actions}

With $H$ opportunities, $k$ uncredited trials and constant success rates $p$ after practice and $q$ under the fixed rule, practice gains $(H-k)p-Hq$ expected successes. On the same 64 tables we scored success over progressively longer prefixes against the best fixed map from development. At 16, 32, 48 and 96 slots the gains were $-3.22$, $0.78$ $[-0.78,2.39]$, $2.86$ $[1.56,4.20]$ and $4.49$ $[3.24,5.76]$ percentage points, respectively. These comparisons charge two trials per table.

\paragraph{How often a change occurs.}
The value of choosing by feedback also depends on how often the conditions favor each action. Suppose a revision gains $g$ in one condition and loses $\ell$ in another relative to a fixed rule. It pays on average when the first condition occurs with frequency greater than $\ell/(g+\ell)$. If we can choose the fixed rule for each mix of conditions, the revision must beat every available fixed choice.

For the pen, choosing after contact lost one success at ordinary friction and gained 23 at high friction against the original routine. Against the revised routine it gained eleven and lost three. At the observed rates, the classifier beat both when the share of high friction lay between $1/24$ and $11/14$ (Figure~\ref{fig:mix}). We estimated these crossovers from the same releases. Near either extreme a single routine already suited most releases.

\begin{table*}[t]
\centering
\caption{What could a better choice still recover? Each row replays both available actions on the same starts. We count a missed opportunity if the other action would have succeeded. The final column counts starts that require a different action to succeed. These are outcomes on common starts, before charging for calibration.}
\label{tab:options}
\small
\begin{tabular*}{\textwidth}{@{\extracolsep{\fill}}lrrrr@{}}
\toprule
Choice & Starts & Succeeded & Missed opportunity & Both actions failed \\
\midrule
Puck, learned questions on 64 tables & 6,144 & 4,452 & 220 & 1,472 \\
Puck, two old strokes on 16 high-lag tables & 1,536 & 605 & 83 & 848 \\
Puck, two old strokes on 10 tables with natural starts & 960 & 831 & 4 & 125 \\
Pen, two continuations at two friction levels & 256 & 131 & 5 & 120 \\
\bottomrule
\end{tabular*}
\end{table*}

\begin{figure*}[t]
\centering
\includegraphics[width=\linewidth]{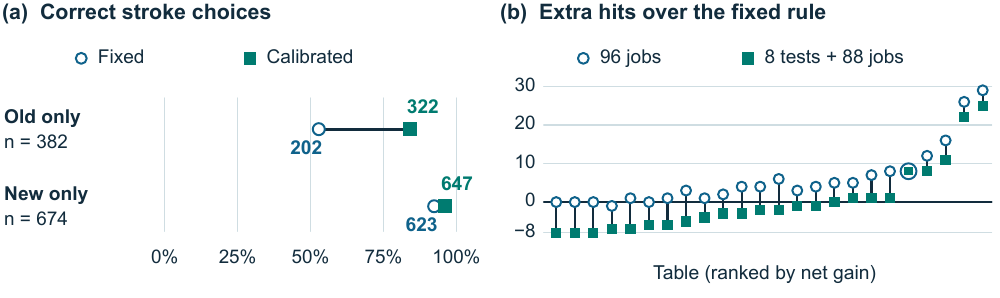}
\caption{Calibration recovered more old successes, but took eight shots per table. (a) We replayed both strokes from 2,304 starts on 24 tables. Among starts where only one stroke succeeded, points give the fraction of correct choices and labels give the count. (b) Each line joins two scores for the same table, ordered by net gain. The fixed rule plays 96 jobs. Reducing the selector's workload from 96 to 88 jobs to allow for calibration cuts its mean advantage from 6.00 to 0.25 hits per table (paired 95\% intervals $[4.33,7.79]$ and $[-1.58,2.13]$, resampling tables within strata).}
\label{fig:recoveries}
\end{figure*}

Table~\ref{tab:options} counts all common starts before charging for calibration. On 64 tables the robot missed 1,692 times with the learned radii. Switching strokes could recover 220 of those misses. For comparison, on the ten high-lag tables with unrestricted starts, the controller adjusting its strike during each shot and the version that also paid for two calibration shots each scored 914 hits in 960 slots (Appendix~\ref{app:endpoint}).

\section{Testing a controller after an edit}\label{app:edittest}

\paragraph{Deleting corrections.}
One way to check a repair is to test the entry conditions of the next action and replay earlier successes \citep{scalpel}. We held the scoring rule fixed across edits \citep{anand2026refactoring,kim2026drift}. A simulated arm could correct for delay, rotation, gain changes and drift. On 93 of 96 ordinary starts, all 16 subsets of these corrections produced the same 50 commands. On those 93 starts under five combinations of actuator errors, keeping all four corrections gave 387 successful handoffs in 465 runs. Removing all four gave 123. Appendix~\ref{app:delay} reports the corresponding results on all 96 starts.

\paragraph{Recovering old successes.}
On 24 earlier tables we tried both the original single strike and its two-hit replacement from each of 2,304 starts. Always replacing the old stroke gained 674 hits and lost 382. Choosing the stroke from practice endpoints recovered 322 of these 382 losses while keeping 647 of the 674 gains. Another 713 starts succeeded with either stroke, giving $322+647+713=1{,}682$ hits with calibration supplied separately (Figure~\ref{fig:recoveries}).

Charging eight practice shots against each table's 96 slots left 1,544 hits on 88 work starts per table. The fixed rule selected by direction and scored 1,538 on 96 work starts per table. The mean difference fell from 6.00 to 0.25 hits per table. We used these same 24 tables to select a single start for both trials, then evaluated that shorter procedure on 16 fresh tables (Appendix~\ref{app:sensingdata}).

\section{Details of the figures}\label{app:readfigs}

\paragraph{Where the puck was when the robot took aim again (Figure~\ref{fig:tappaths}).}
Panel (a) replays the first of the seven shots that all four earlier controllers missed. The puck still had 51.4 cm to travel with either set of limits on the final strike. A lighter tap left 55.6 cm. Across the 89 shots in (b), the median increase in distance at that point was 5.27 cm, calculated from paired differences. Widening the limits alone recovered five hits and lost two.

\paragraph{Which jobs rotate together (Figure~\ref{fig:formation}b).}
The 67 jobs near an axis and the 61 near a diagonal kept their original coordinates in the instructions. We rotated the physical start and goal together, leaving the block's orientation fixed. We chose the $45^\circ$ rotation on development jobs.

\paragraph{Two tests of a spin (Figure~\ref{fig:penplot}).}
In (a), the selector gets the 60 s score of the recorded trajectory it chose at 180 ms. In (b), we run the original routine even when the selector would switch. We count a sustained spin if the hand has not dropped the pen by 8 s and the pen makes more than 0.3 forward turns in the final 2 s.

\paragraph{Intervals for the practice shots (Figure~\ref{fig:questions}b).}
We resampled tables within strata, keeping both programs together on each table. Each interval covers one visit length. The two practice shots use two of the attempts on the horizontal axis.

\paragraph{The cost of practice (Figure~\ref{fig:endpoint}b).}
The first two columns count trials and scoring attempts per table. The third sums hits across all 16 tables. The random pair row averages four runs, which accounts for the fractional hit count. The last column subtracts each success rate from the first row's rate in percentage points. We resampled tables within each stratum, keeping all scores from the same table together.

\paragraph{Why two targets must be vacated (Figure~\ref{fig:boxroute}).}
We replayed our solution to level 236 in file 000 of Boxoban Hard. From move 36, we enumerated every position reachable while keeping at least two targets occupied. None placed all four boxes on targets.

\end{document}